\pdfoutput=1
\RequirePackage{fix-cm}
\documentclass{style/arxiv_preprint}

\usepackage{amsmath,amssymb,amsthm}
\usepackage{array}
\usepackage{tabularx}
\usepackage{colortbl}
\usepackage{algorithm}
\usepackage{algorithmic}
\usepackage{dsfont}
\usepackage{float}
\usepackage{afterpage}

\newtheorem{proposition}{Proposition}
\newtheorem{corollary}{Corollary}[proposition]

\hypersetup{
  pdftitle={DyWAM: World Action Models with Imagination Dynamics for Efficient Robotic Manipulation},
  pdfauthor={Haotian Zheng, Evan Zhang, Haoyuan Chen, Yue Su, Weidong Tang, Bin Xu, Pengfei Zhou, Zhenglin Wan, Wei Wang, Wangbo Zhao}
}

\title{DyWAM: World Action Models with\\Imagination Dynamics for Efficient Robotic Manipulation}

\author[1,*]{Haotian Zheng}
\author[1,*]{Evan Zhang}
\author[3]{Haoyuan Chen}
\author[4]{Yue Su}
\author[1]{Weidong Tang}
\let\dywamAuthorRowOne\authorlist
\renewcommand{\authorlist}{}
\author[5,6]{Bin Xu}
\author[2,5]{Pengfei Zhou}
\author[2]{Zhenglin Wan}
\author[1]{Wei Wang}
\author[1,\dagger]{Wangbo Zhao}
\let\dywamAuthorRowTwo\authorlist
\renewcommand{\authorlist}{%
  \dywamAuthorRowOne\\[2pt]
  \dywamAuthorRowTwo}

\affiliation[1]{The Hong Kong University of Science and Technology}
\affiliation[2]{National University of Singapore}
\let\dywamAffilRowOne\affiliationlist
\renewcommand{\affiliationlist}{}
\affiliation[3]{University of Chinese Academy of Sciences}
\affiliation[4]{MMLab@HKU}
\let\dywamAffilRowTwo\affiliationlist
\renewcommand{\affiliationlist}{}
\affiliation[5]{InfRec}
\affiliation[6]{The Chinese University of Hong Kong, Shenzhen}
\let\dywamAffilRowThree\affiliationlist
\renewcommand{\affiliationlist}{%
  \dywamAffilRowOne\\[1.5pt]
  \dywamAffilRowTwo\\[1.5pt]
  \dywamAffilRowThree}

\abstract{%
World Action Models (WAMs) have demonstrated strong generalization in robotic manipulation by imagining how scenes will evolve and using these imagined futures to guide their actions. However, their limited inference efficiency has been a barrier to real-world applications. To address this limitation, we systematically analyze WAM inference at three levels, the denoising steps, the world and action branches, and the world tokens, and find that they contribute unevenly to accurate action generation. This reveals substantial imagination redundancy, computation that the action does not need, in the static inference paradigm used by standard WAMs. Existing accelerators each reduce the redundancy at only one of these levels, with a hand-crafted rule. However, redundancy spans all three levels and varies with the scene. We therefore propose the \textbf{Dy}namic \textbf{W}orld \textbf{A}ction \textbf{M}odel (\textbf{DyWAM}), which replaces static inference with dynamic computation at all three levels, decided hierarchically from the whole step down to single tokens. These decisions are learned by lightweight routers trained jointly with the model under a shared objective that balances action error and computation cost. Experiments across diverse WAMs and benchmarks demonstrate that DyWAM reduces per-episode FLOPs by 3.2--11.1$\times$ and is cheaper than all five compared accelerators at comparable success. Notably, with OpenWAM on LIBERO, DyWAM uses 11.1$\times$ fewer FLOPs per episode and has 4.9$\times$ lower latency per action chunk than its base model, while maintaining a competitive success rate of 98.85\%.
}

\begin{document}
\maketitle

\begingroup
  \renewcommand{\thefootnote}{}
  \begin{NoHyper}
    \footnotetext{\fontsize{8}{10}\selectfont $^{*}$\ Equal contribution.\quad $^{\dagger}$\ Corresponding author.}
  \end{NoHyper}
\endgroup

\afterpage{\begin{figure}[!t]
    \centering
    \includegraphics[width=\textwidth]{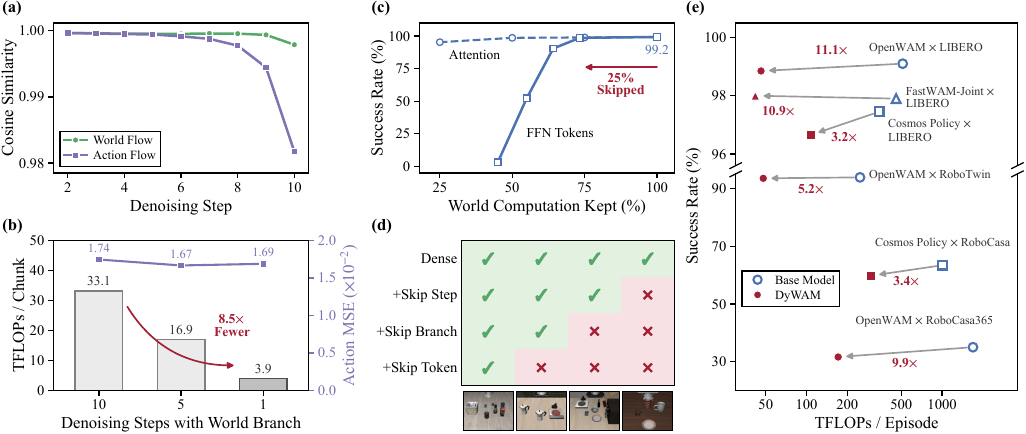}
    \caption{%
    \textbf{Imagination redundancy of OpenWAM~\cite{wang2026openwam} on LIBERO (a--c), its dependence on
    the task (d), and DyWAM across WAMs (e).}
    \textbf{(a)} Cosine similarity of the flows predicted at adjacent denoising
    steps, indicating the potential for skipping steps to reduce step-level redundancy.
    \textbf{(b)} FLOPs (bars) and action error (line) when the world branch is
    computed at fewer denoising steps, demonstrating branch-level redundancy. \textbf{(c)} Success rate when only part of the world tokens passes through the
    FFN or part of the key blocks through attention, showing token-level redundancy. \textbf{(d)} Success and failure across four tasks as step skipping, branch skipping, and token skipping are introduced sequentially, showing that redundancy varies across scenes. \textbf{(e)} Comparison of three WAMs with and without the proposed DyWAM approach across four benchmarks, with FLOPs reductions highlighted in red.}
    \label{fig:teaser}
\end{figure}
}

\section{Introduction}
\label{sec:intro}

World Action Models (WAMs)~\cite{kim2026cosmospolicy,bi2025motus,
li2026lingbotva,ye2026dreamzero,wang2026openwam,su2026onewm,huang2026longwam} are robot policies that
imagine how the scene will evolve and use this imagination to choose their
actions, which gives them strong generalization in manipulation.
Their computation has two branches, a \emph{world} branch that generates the
imagined future frames, usually with a video diffusion model, and an
\emph{action} branch that predicts the actions.
However, almost all of the computation goes to the world branch, since the
future frames contain far more tokens than the actions
(Appendix~\ref{sec:p05-branch}).
Every time the robot requests its next action chunk~\cite{zhao2023act}, i.e.,
the next few actions, it has to wait for imagined frames that it will never
execute, which limits the control frequency.

Judged by the action, much of the computation of a WAM is unnecessary.
The computation that the action does not need, which we call
\emph{imagination redundancy}, appears at three levels (Appendix~\ref{sec:p05}).
Along the denoising steps, the flows~\cite{lipman2023flow} that update the
noisy frames and actions barely change, so most steps can reuse the previous
flows (\emph{step redundancy}, \cref{fig:teaser}a).
Between the branches, the world needs far fewer updates than the action.
Computing it only at the first step does not increase the action error and
uses 8.5$\times$ fewer FLOPs (\emph{branch redundancy}, \cref{fig:teaser}b).
Among the world tokens, 25\% can be skipped without lowering the
success rate (\emph{token redundancy}, \cref{fig:teaser}c).
Imagination redundancy is therefore the natural target for accelerating WAMs.

Existing accelerators remove only part of this redundancy.
Some methods cut the cost of the denoising steps.
Fast samplers~\cite{song2021ddim,lu2022dpmsolver} and
distillation~\cite{salimans2022progressive,song2023consistency,dai2024motionlcm} run fewer
steps.
Feature caching~\cite{ma2024deepcache,liu2025teacache} and
C$^3$ache~\cite{zhao2026c3ache} reuse the results of earlier steps or action
chunks.
Other methods compute fewer tokens by merging~\cite{bolya2023tomesd},
caching~\cite{zou2025toca} or selecting~\cite{xie2026sparsewam} them, and
Fast-WAM~\cite{yuan2026fastwam} removes the imagination at test time.
Each of them removes the redundancy at a single level with a hand-crafted
rule or threshold. However, the redundancy spans all three levels, and the
skips that one task tolerates can make another fail (\cref{fig:teaser}d).
Exploiting it is thus a dynamic problem across the levels, which have to be
optimized jointly.

\begin{figure}[t]
\centering
\includegraphics[width=\textwidth]{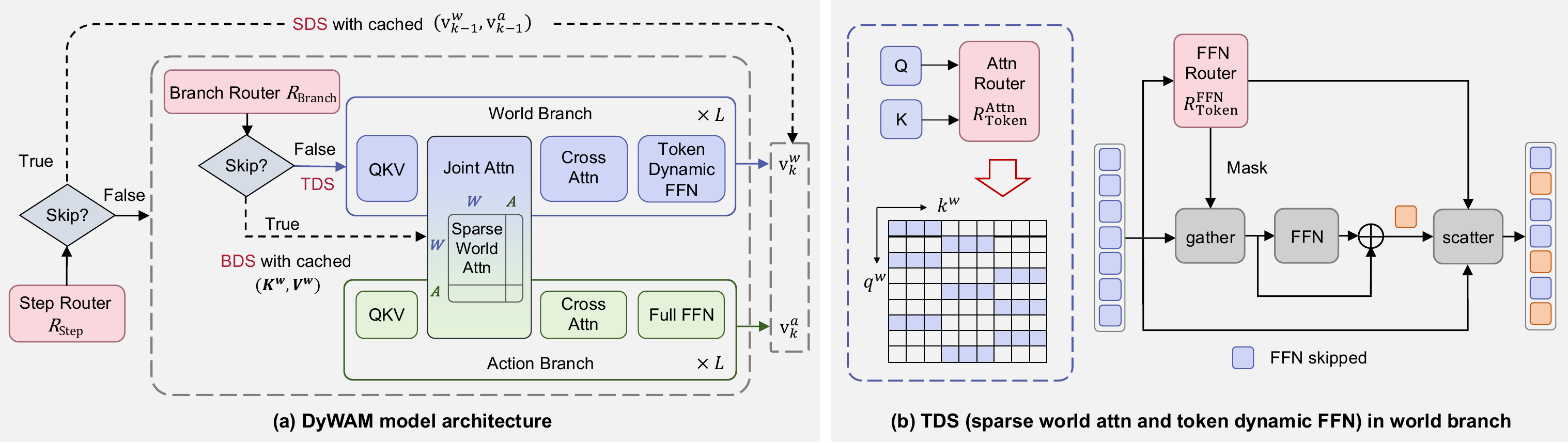}
\caption{\textbf{Overview of DyWAM.}
\textbf{(a)} At each denoising step, the step router $R_{\mathrm{Step}}$ and the branch
router $R_{\mathrm{Branch}}$ decide whether DyWAM skips the whole step (SDS,
\cref{sec:sfr}), skips only the world branch (BDS, \cref{sec:bwr}), or
computes both branches (TDS, \cref{sec:tsw}).
\textbf{(b)} Under TDS, the attention router $R^{\mathrm{Attn}}_{\mathrm{Token}}$ selects
the key blocks that each query block attends to, and the FFN router $R^{\mathrm{FFN}}_{\mathrm{Token}}$
selects the world tokens that pass through the FFN. The routers are trained
with the model (\cref{sec:training}).}
\label{fig:overview}
\end{figure}

To tackle this problem, we propose the \textbf{Dy}namic \textbf{W}orld \textbf{A}ction \textbf{M}odel (DyWAM), which addresses this
problem with dynamic computation~\cite{han2021dynamic,zhao2025dydit} that is
optimized jointly across the step, branch and token levels
(\cref{fig:overview}).
DyWAM decides its computation hierarchically, from the whole step down to
single tokens.
Step-wise Dynamic Skipping (SDS) skips the computation of whole steps, Branch-wise Dynamic Skipping (BDS) skips the
world branch at the steps that are computed, and Token-wise Dynamic Skipping (TDS) skips part of
the tokens of the remaining world branch (\cref{sec:sfr,sec:bwr,sec:tsw}).
Four lightweight routers, i.e., the step, branch, attention and FFN routers,
learn these decisions from the input.
They are trained together with LoRA adapters~\cite{hu2022lora} on the model to
trade error against FLOPs, so the model adapts to the savings that the routers
choose (\cref{sec:training}).

Our contributions are:
\begin{itemize}
\item We identify \emph{imagination redundancy}, the computation that the
  action of a WAM does not need, and show that it appears at the step, branch
  and token levels.
\item We propose DyWAM, which decides its computation hierarchically across
  the three levels and learns by itself which computation to skip, under one
  trade-off between action error and FLOPs.
\item Across three WAMs and four benchmarks, DyWAM reduces the FLOPs per
  episode by 3.2--11.1$\times$ and the latency per action chunk
  by 1.5--5.0$\times$, and is cheaper than all five
  compared accelerators at comparable success.
\end{itemize}

\section{Related Work}
\label{sec:related}

\paragraph{World Action Models.}
WAMs build robot policies on video generation~\cite{hu2026simulating}. Early works generate a future
video and then infer the actions from it~\cite{du2023unipi}, or predict future
frames together with actions~\cite{wu2024gr1,cheang2024gr2,li2025uva}.
Recent WAMs adapt large pre-trained video diffusion models into
policies~\cite{kim2026cosmospolicy,ye2026dreamzero,liu2026mobiagent,liu2026roboevo2,li2026refocus,wong2026wiserrl}, model video and actions
causally~\cite{li2026lingbotva,su2026onewm,huang2026longwam}, unify latent actions with world
modeling~\cite{bi2025motus}, or study the design space of WAM
pre-training~\cite{wang2026openwam}.
These works improve the capability of WAMs, and DyWAM is complementary to
them.
Specifically, it reduces the inference cost of a pre-trained WAM by making its computation dynamic.

\paragraph{Efficient WAMs and Robot Policies.}
WAMs and other robot policies are accelerated at the same three levels. Distillation~\cite{akbari2026flashwam,dai2024motionlcm} reduces the denoising
steps, caches~\cite{wang2026openwam,ye2026dreamzero,zhao2026c3ache,ji2026bac}
reuse the results of earlier steps or chunks, partial
denoising~\cite{li2026lingbotva,su2026worldguidance} and Fast-WAM~\cite{yuan2026fastwam} cut the
imagination, and token selection, caching and
pruning~\cite{xie2026sparsewam,feng2026worldcache,xu2025vlacache,wang2026specprune}
cut the world or visual tokens.
Many of these techniques build on the acceleration of image and video
diffusion, such as feature caching~\cite{ma2024deepcache,lv2024fastercache,
liu2025teacache}, token merging~\cite{bolya2023tomesd} and sparse
attention~\cite{xi2025sparsevideogen,li2025radial}.
Each of these methods cuts the computation at a single level via hand-crafted rules, whereas DyWAM
decides it at all three levels hierarchically.

\paragraph{Dynamic Neural Networks.}
Dynamic networks adapt their computation to the input~\cite{han2021dynamic,tang2026efficient}.
Early-exit models stop at intermediate layers~\cite{
teerapittayanon2016branchynet,huang2018msdnet}, and
DeeR-VLA~\cite{yue2024deervla} brings early exit to robot policies.
SkipNet~\cite{wang2018skipnet} skips layers for each input,
Mixture-of-Depths~\cite{raposo2024mod} routes tokens around transformer
blocks, and DynamicViT~\cite{rao2021dynamicvit}, A-ViT~\cite{yin2022avit} and
AdaViT~\cite{meng2022adavit} drop or halt tokens in vision transformers.
DyDiT~\cite{zhao2025dydit} further makes diffusion transformers dynamic along
the timesteps and spatial tokens while preserving the image quality.
However, a WAM only needs its executed actions to be accurate, so DyWAM
balances action accuracy against computation cost.

\section{Dynamic World Action Model}
\label{sec:method}
In this section, we first review the WAM that DyWAM builds on in
\cref{sec:prelim}. We then present the three levels of dynamic skipping in
\cref{sec:sfr,sec:bwr,sec:tsw}. Finally, we describe how the routers are
trained with the model in \cref{sec:training}.

\subsection{Preliminary}
\label{sec:prelim}
A standard WAM policy takes the current observation $o_t$, i.e., camera images,
proprioception and a language instruction.
Then, it generates an action chunk $\mathbf{a}$ together with future visual
latents $\mathbf{z}$. The robot executes the chunk before the next chunk is generated.
The computation on the $N_w$ tokens of $\mathbf{z}$ forms the \emph{world branch}, and the computation on the $N_a$ action tokens the \emph{action branch}.
The two branches have separate or shared weights~\cite{wang2026openwam,kim2026cosmospolicy} and exchange information through joint attention in each of the $L$ layers.
At denoising step $k$, the network predicts the flow of each branch\footnote{For samplers not based on flow matching, such as the EDM-style sampler of Cosmos Policy~\cite{kim2026cosmospolicy}, $\mathbf{v}_k$ denotes the network output at step $k$, and $\mathcal{L}_{\mathrm{flow}}$ (\cref{sec:training}) its native denoising loss.},
\begin{equation}
(\mathbf{v}^w_k,\ \mathbf{v}^a_k)=f_\theta(\mathbf{z}_k,\mathbf{a}_k,k;\,o_t),
\end{equation}
and the sampler advances both states~\cite{lipman2023flow},
\begin{equation}
\mathbf{z}_{k+1}=\mathbf{z}_k+\Delta_k\mathbf{v}^w_k,\qquad
\mathbf{a}_{k+1}=\mathbf{a}_k+\Delta_k\mathbf{v}^a_k,
\label{eq:sampler}
\end{equation}
for $k=1,\dots,K$. A static WAM evaluates $f_\theta$ in full at every step,
so a chunk costs $K(C^w+C^a)$, where $C^w$ and $C^a$ are the costs of the
world and action branches.

DyWAM makes this computation dynamic at the three levels of imagination
redundancy: the denoising steps, the two branches and the world tokens. The
levels form a hierarchy, in which each level acts only where the level above
computes (\cref{fig:overview}a). At the first level, Step-wise Dynamic Skipping (SDS) decides
whether to skip a whole denoising step, with the step router $R_{\mathrm{Step}}$. At the
second level, for a computed step, Branch-wise Dynamic Skipping (BDS) decides whether to skip the
world branch and compute only the action branch, with the branch router
$R_{\mathrm{Branch}}$. At the third level, for a computed world branch, Token-wise Dynamic Skipping (TDS)
skips the less relevant key blocks in its attention and part of its tokens in
the FFN, with the attention router $R^{\mathrm{Attn}}_{\mathrm{Token}}$ and the FFN router $R^{\mathrm{FFN}}_{\mathrm{Token}}$.

\subsection{Step-wise Dynamic Skipping}
\label{sec:sfr}
SDS targets step redundancy: it decides whether a denoising step needs to
be computed. The flows predicted at adjacent steps are often highly similar
(\cref{fig:teaser}a), so computing such a step again changes little.
Therefore, SDS skips it and keeps the flows of the previous step.

At a skipped step $k$, the flows of the previous step are used again,
\begin{equation}
(\mathbf{v}^w_k,\ \mathbf{v}^a_k)=(\mathbf{v}^w_{k-1},\ \mathbf{v}^a_{k-1}).
\end{equation}
The sampler still applies these flows in \cref{eq:sampler}, so a skipped
step costs no network computation.
SDS skips step $k$ if $s_k=1$,
\begin{equation}
s_k=\mathds{1}[\delta_k>\tau],
\label{eq:reuse}
\end{equation}
where $\delta_k$ is the cosine similarity between the two most recently
computed world flows.
$\tau$ is the threshold of the similarity, which is learned by the step router $R_{\mathrm{Step}}$.
A lower threshold $\tau$ skips more steps.

\subsection{Branch-wise Dynamic Skipping}
\label{sec:bwr}
BDS targets branch redundancy: at a computed step, it decides whether the
world branch needs to be computed. The action rarely needs a fresh
imagination at every step, for example, computing the world branch only at the early step
barely changes the action error (\cref{fig:teaser}b). BDS therefore skips the world branch at some computed
steps and computes only the action branch.

At such a step $k$, the world flow of the previous step is kept, and only
the action branch is evaluated, i.e.,
\begin{equation}
\mathbf{v}^a_k=f^a_\theta(\mathbf{a}_k,k;\,\mathbf{K}^w,\mathbf{V}^w,o_t),
\qquad
\mathbf{v}^w_k=\mathbf{v}^w_{k-1}.
\label{eq:bds}
\end{equation}
In every layer, the action queries attend to the world keys and values
$\mathbf{K}^w,\mathbf{V}^w$. These are cached at the last step that computed
the world branch.
In this case, the action can still be conditioned on the imagined future, while the step costs only
$C^a \ll C^w$.

The branch router $R_{\mathrm{Branch}}$ chooses a world mask
$\mathbf{b}=(b_1,\dots,b_K)\in\{0,1\}^K$. BDS skips the world branch at step $k$ if
\begin{equation}
(1-s_k)\,b_k=1,
\label{eq:bskip}
\end{equation}
i.e., if step $k$ is not skipped by SDS and $b_k=1$.

\subsection{Token-wise Dynamic Skipping}
\label{sec:tsw}
TDS targets token redundancy: when the world branch is computed, it
decides which parts of the world computation to skip. Many world tokens and
key blocks contribute little. For instance, when part of them skip the FFN or attention, the
success rate stays close to that of the full model (\cref{fig:teaser}c).
TDS therefore skips computation in the two dominant
costs of the world branch, attention and FFN.

\paragraph{Sparse World Attention.}
We split the world tokens into blocks. Each query block $i$ attends to a fine
subset $\mathcal{S}_i$ of key blocks and to a coarse summary of all blocks,
\begin{equation}
\begin{aligned}
\mathcal{S}_i&=\operatorname{top}_r\big\{\bar{\mathbf{q}}_i^{\top}\bar{\mathbf{k}}_j\big\}_j,\\
\mathbf{o}_i&=\mathrm{Attn}\big(\mathbf{Q}_i,\mathbf{K}_{\mathcal{S}_i},\mathbf{V}_{\mathcal{S}_i}\big)
+\gamma_i\,\mathrm{Attn}\big(\bar{\mathbf{q}}_i,\bar{\mathbf{K}},\bar{\mathbf{V}}\big),
\end{aligned}
\label{eq:sparseattn}
\end{equation}
where bars denote average pooling over a block, and $\operatorname{top}_r$ keeps
the fraction $r$ of blocks with the highest scores.
The attention router
$R^{\mathrm{Attn}}_{\mathrm{Token}}$ makes this selection, choosing the compression ratio $r$.
Additionally, the learned scale $\gamma_i$ is a linear layer followed by $\tanh$ on
$\bar{\mathbf{q}}_i$.

\paragraph{Token Dynamic FFN.}
In each layer $l$, the FFN router $R^{\mathrm{FFN}}_{\mathrm{Token}}$ scores every world token from its
hidden state $\mathbf{x}_i$ with a function $g_l$. Only the tokens with a
positive score pass through the FFN,
\begin{equation}
\mathbf{y}_i=\mathbf{x}_i+m_{l,i}\,\mathrm{FFN}_l(\mathbf{x}_i),
\qquad m_{l,i}=\mathds{1}[g_l(\mathbf{x}_i)>0],
\end{equation}
where $m_{l,i}$ is the token mask. A skipped token thus costs no FFN
computation.

\subsection{Learning with Routers}
\label{sec:training}
Starting from a pre-trained WAM, we freeze the backbone and train the four
routers together with the model.
For the routers, which determine both the action quality and the generation
cost, we train them to trade the action error against the FLOPs during
generation.
For the model, which determines the output of the WAM, we train it to stay
accurate under the computation that the routers select.

\paragraph{Routers.}
The four routers decide the computation of a chunk level by level, delivering
the decision $\omega=(\tau,\mathbf{b},r,\mathbf{m})$. The step,
branch and attention routers decide from a feature $\phi(o_t)$
of the camera image, the robot state and the instruction.
The FFN router decides last, per token, inside the world branch.
Specifically, the joint decision of the four routers is given by
\begin{equation}
\begin{split}
p_\psi(\omega\mid o_t)={}&R_{\mathrm{Step}}(\tau\mid o_t)\,R_{\mathrm{Branch}}(\mathbf{b}\mid\tau,o_t)\cdot \\
&R^{\mathrm{Attn}}_{\mathrm{Token}}(r\mid\tau,\mathbf{b},o_t)\,R^{\mathrm{FFN}}_{\mathrm{Token}}(\mathbf{m}\mid\tau,\mathbf{b},r,o_t),
\end{split}
\label{eq:alloc}
\end{equation}
where $\psi$ denotes the parameters of all four routers. Each choice is
conditioned on the preceding ones, since it only acts where they compute:
$\mathbf{b}$ at the steps that SDS does not skip, and $r$ and $\mathbf{m}$
only where the world branch is computed.

\paragraph{Cost.}
Together, the decision $\omega$ sets the executed transformer FLOPs of step $k$,
\begin{equation}
C_k=\begin{cases}
0 & \text{if } s_k=1 \quad \text{(SDS)},\\
C^a & \text{else if } b_k=1 \quad \text{(BDS)},\\
C^a+C^w(r,\mathbf{m}) & \text{otherwise} \quad \text{(TDS)},
\end{cases}
\label{eq:levels}
\end{equation}
where $s_k$ is the skip indicator of \cref{eq:reuse}, $\mathbf{b}$ is the world
mask of \cref{eq:bskip}, and $C^w(r,\mathbf{m})$ is the cost
of the world branch after skipping, set by the attention ratio $r$ and the
token masks $\mathbf{m}$ of all layers.
Generating one chunk thus costs $C(o_t,\omega)=\sum_{k=1}^{K}C_k$.

\paragraph{Objective.}
The routers are trained on one loss,
\begin{equation}
\mathcal{L}(o_t,\omega) = \frac{D(o_t,\omega)}{D_{\mathrm{norm}}}
+\lambda\,\frac{C(o_t,\omega)}{C_{\mathrm{norm}}},
\label{eq:chunkloss}
\end{equation}
where
\begin{equation}
D(o_t,\omega)=\frac{1}{n}\sum_{j=1}^{n}\big\|\hat{\mathbf{a}}_j-\mathbf{a}^\star_j\big\|^2
\end{equation}
is the \emph{action deviation} of the $n$ executed actions $\hat{\mathbf{a}}_j$
from the expert actions $\mathbf{a}^\star_j$, $D_{\mathrm{norm}}$ and
$C_{\mathrm{norm}}$ are fixed normalizers from the training set, and the
single price $\lambda$ sets the trade-off.

\paragraph{Optimization.}
We optimize each router according to how it decides, since the decisions are
discrete and $D$ is measured only after all $K$ steps. The step, branch and
attention routers choose the \emph{allocation} $\xi=(\tau,\mathbf{b},r)$ once
per chunk. During training, $\xi$ is sampled from $p_\psi$, and the three
routers are updated with the score-function
estimator~\cite{williams1992reinforce},
\begin{equation}
\nabla_\psi\mathbb{E}[\mathcal{L}]=\mathbb{E}_{\xi\sim p_\psi}\big[\mathcal{L}(o_t,\omega)\,
\nabla_\psi\log p_\psi(\xi\mid o_t)\big],
\label{eq:router}
\end{equation}
where $\log p_\psi(\xi\mid o_t)$ sums the log-probabilities of the three
routers. Each of them thus learns from the action deviation of the full
generation, and at inference takes the most probable allocation once per
chunk.

The FFN router, in contrast, makes thousands of token decisions in every
world forward, which a single $D$ per chunk cannot credit. We therefore train
it with the flow-matching loss of the same forward
pass~\cite{lipman2023flow}, which reflects each mask directly,
\begin{equation}
\mathcal{L}_{\mathrm{flow}}=\big\|\mathbf{v}^w-\mathbf{u}^w\big\|^2
+\big\|\mathbf{v}^a-\mathbf{u}^a\big\|^2,
\label{eq:flowloss}
\end{equation}
where $\mathbf{v}$ and $\mathbf{u}$ are the outputs and expert targets of the
two branches. For the FFN router, $\mathcal{L}_{\mathrm{flow}}/\mathcal{L}_{\mathrm{norm}}$
thus replaces $D/D_{\mathrm{norm}}$ in $\mathcal{L}$, with a fixed normalizer
$\mathcal{L}_{\mathrm{norm}}$, and its gradient reaches the masks through a
straight-through estimator~\cite{bengio2013ste}.

\paragraph{Model Adaptation.}
The model is adapted to the skipped computation with LoRA. Skipping changes
the inputs of the remaining computation.
For example, the action branch attends to cached
world keys and values, the world attention sees only the kept key blocks, and
the skipped tokens bypass the FFN. We thus add LoRA adapters
$\Delta\theta$~\cite{hu2022lora} to the attention and FFN layers of both
branches.
We train them on $\mathcal{L}_{\mathrm{flow}}$ under the selected computation decisions. After training, $\Delta\theta$ is merged into the
backbone, so the model stays accurate under the selected computation at no
extra inference cost. The routers and the model are updated together at every
training step (\cref{alg:train}).

\begin{algorithm}[t]
\caption{DyWAM training step}
\label{alg:train}
\begin{algorithmic}[1]
\small
\REQUIRE observations $\{o_t\}$ with expert actions, price $\lambda$
\FOR{each $o_t$}
  \STATE Sample an allocation $\xi\sim p_\psi(\cdot\mid o_t)$
  \STATE Generate the chunk under $\xi$, compute $\mathcal{L}$
         (\cref{eq:chunkloss})
  \STATE Predict the flows of the noised expert trajectory under $\xi$,
         compute $\mathcal{L}_{\mathrm{flow}}$ (\cref{eq:flowloss})
\ENDFOR
\STATE Update the routers and the model with AdamW (\cref{sec:training})
\end{algorithmic}
\end{algorithm}

\section{Experiments}
\label{sec:exp}

\subsection{Setup}
\label{sec:setup}
\begin{table}[t]
\centering
\footnotesize
\setlength{\tabcolsep}{3.2pt}
\resizebox{\linewidth}{!}{%
\begin{tabular}{l cc cc cc cc cc cc}
\toprule
 & \multicolumn{6}{c}{OpenWAM~\cite{wang2026openwam}} &
\multicolumn{4}{c}{Cosmos Policy~\cite{kim2026cosmospolicy}} &
\multicolumn{2}{c}{FastWAM-Joint~\cite{yuan2026fastwam}} \\
\cmidrule(lr){2-7}\cmidrule(lr){8-11}\cmidrule(lr){12-13}
 & \multicolumn{2}{c}{LIBERO} & \multicolumn{2}{c}{RoboTwin} &
\multicolumn{2}{c}{RoboCasa365} & \multicolumn{2}{c}{LIBERO} &
\multicolumn{2}{c}{RoboCasa} &
\multicolumn{2}{c}{LIBERO} \\
\cmidrule(lr){2-3}\cmidrule(lr){4-5}\cmidrule(lr){6-7}
\cmidrule(lr){8-9}\cmidrule(lr){10-11}\cmidrule(lr){12-13}
Method & SR$\uparrow$ & TF$\downarrow$ & SR$\uparrow$ & TF$\downarrow$ &
SR$\uparrow$ & TF$\downarrow$ & SR$\uparrow$ & TF$\downarrow$ &
SR$\uparrow$ & TF$\downarrow$ &
SR$\uparrow$ & TF$\downarrow$ \\
\midrule
Base &
  99.25 & 512.4 &
  93.98 & 248.0 &
  35.00 & 1690.6 &
  97.90 & 343.2 &
  64.50 & 1012.1 &
  98.90 & 458.2 \\
\midrule
Official cache~\cite{wang2026openwam} &
  99.25 & 204.0 &
  92.31 & 103.3 &
  \underline{34.60} & 693.1 &
  -- & -- & -- & -- & -- & -- \\
TeaCache~\cite{liu2025teacache} &
  99.00 & \underline{154.6} &
  92.64 & \underline{75.8} & 34.40 & \underline{636.5} &
  96.90 & \underline{137.7} &
  \underline{63.75} & \underline{409.2} &
  \textbf{98.00} & \underline{95.4} \\
ToCa~\cite{zou2025toca} &
  \textbf{99.25} & 273.5 &
  \textbf{93.98} & 135.4 & 33.20 & 1451.9 &
  \textbf{97.80} & 255.2 &
  \underline{63.75} & 694.5 &
  \underline{98.65} & 259.4 \\
C$^3$ache~\cite{zhao2026c3ache} &
  98.65 & 175.6 & 77.59 & 122.4 & 24.40 & 1681.6 &
  \underline{97.70} & 277.1 &
  \textbf{64.58} & 816.9 &
  97.10 & 404.7 \\
Sparse-WAM~\cite{xie2026sparsewam} &
  97.30 & 333.0 &
  87.63 & 172.6 & 21.90 & 1504.7 &
  97.50 & 309.8 &
  \underline{63.75} & 912.7 &
  95.70 & 321.2 \\
VLA-Cache~\cite{xu2025vlacache} &
  \underline{99.05} & 498.9 & 91.97 & 255.0 &
  \underline{35.40} & 1660.8 &
  97.25 & 329.2 &
  59.17 & 1019.6 &
  97.05 & 462.9 \\
\midrule
\rowcolor{gray!12}
DyWAM (ours) &
  98.85 & \textbf{46.1} &
  \underline{93.65} & \textbf{47.9} &
  31.60 & \textbf{171.1} &
  96.65 & \textbf{107.2} &
  62.50 & \textbf{299.8} &
  98.00 & \textbf{41.9} \\
\footnotesize\quad vs.\ Base &
  \footnotesize$-0.40$ & \footnotesize$\downarrow$11.1$\times$ &
  \footnotesize$-0.33$ & \footnotesize$\downarrow$5.2$\times$ &
  \footnotesize$-3.40$ & \footnotesize$\downarrow$9.9$\times$ &
  \footnotesize$-1.25$ & \footnotesize$\downarrow$3.2$\times$ &
  \footnotesize$-2.00$ & \footnotesize$\downarrow$3.4$\times$ &
  \footnotesize$-0.90$ & \footnotesize$\downarrow$10.9$\times$ \\
\bottomrule
\end{tabular}%
}
\caption{\textbf{Comparison with baselines
across three WAMs and four benchmarks.}
DyWAM uses the fewest FLOPs per episode among the accelerated methods reported in
each setting.
SR denotes task success rate (\%) and TF denotes
Transformer TFLOPs per episode. Bold and underlined entries indicate
the best and second-best results, respectively, among accelerated
methods.}
\label{tab:main}
\end{table}
\paragraph{Benchmarks.}
We evaluate DyWAM on four benchmarks covering both single-arm and dual-arm manipulation.
LIBERO~\cite{liu2023libero} has four suites of ten single-arm tasks that
vary the spatial layout, the objects, the goal and the horizon.
RoboTwin~2.0~\cite{chen2025robotwin2} has 50 dual-arm tasks, which we test
in clean and domain-randomized scenes. RoboCasa365~\cite{nasiriany2026robocasa365}
and RoboCasa~\cite{nasiriany2024robocasa} are kitchen benchmarks, evaluated on
their standard sets of 50 target tasks and 24 tasks.

\paragraph{Backbones.}
We apply DyWAM to three WAMs.
OpenWAM~\cite{wang2026openwam} denoises world and action tokens jointly with
flow matching. Cosmos Policy~\cite{kim2026cosmospolicy} denoises images,
actions and proprioception as latent frames of one video.
FastWAM-Joint~\cite{yuan2026fastwam} denoises video and actions
jointly. Each keeps its released checkpoint, sampler and evaluation protocol.
Base denotes each WAM without acceleration.

\paragraph{Baselines.}
We compare with acceleration methods that cache denoising
steps (TeaCache~\cite{liu2025teacache}), cache features
(ToCa~\cite{zou2025toca}, C$^3$ache~\cite{zhao2026c3ache}) or reduce tokens
(Sparse-WAM~\cite{xie2026sparsewam}, VLA-Cache~\cite{xu2025vlacache}), on
the same checkpoints (Appendix~\ref{sec:baselines}). For OpenWAM, we also compare
with its official cache~\cite{wang2026openwam}, which skips a denoising step
and reuses the previous flows.  On
FastWAM-Joint, we also compare with the Fast-WAM variant that acts without
imagining the future~\cite{yuan2026fastwam}.

\paragraph{Implementation.}
DyWAM trains the four routers and rank-16 LoRA adapters with AdamW on
windows of the training demonstrations, for 128 updates at batch
size 4 (1,024 on RoboCasa365 and for Cosmos Policy).
In every setting, $\lambda$ is selected on a
validation set (Appendix~\ref{sec:lambda}).
Appendix~\ref{sec:impl} gives the allocations and hyperparameters.

\paragraph{Metrics.}
We report the success rate (SR) and the transformer FLOPs per episode, which
count both branches and the routers and exclude the VAE and the text encoder
(Appendix~\ref{sec:flops}). DyWAM computes the text keys and values once per
episode, so we charge them once per episode for every method. Latency is the
wall-clock time per action chunk on one
A100 at batch size 1 (Appendix~\ref{sec:latency}).

\subsection{Main Results}
\label{sec:main}

\begin{figure}[!htb]
\centering
\includegraphics[width=\textwidth]{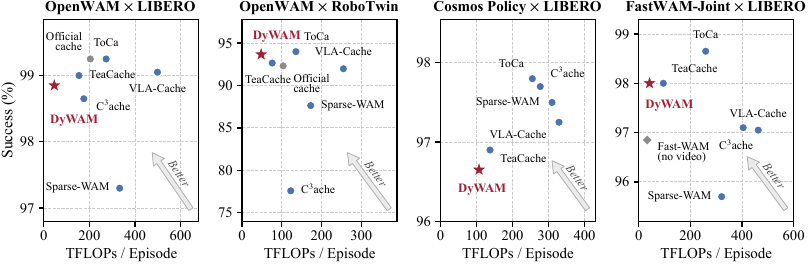}
\caption{\textbf{Task success versus cost.}
The panels plot task success rate against TFLOPs per
episode (left to right): OpenWAM on LIBERO, OpenWAM on RoboTwin, Cosmos Policy on LIBERO, and FastWAM-Joint on LIBERO. Gray marks the official cache of OpenWAM and the action-only
Fast-WAM.}
\label{fig:pareto}
\end{figure}

\paragraph{Comparison with Baselines.}
DyWAM achieves a favorable trade-off between task success and inference
cost, using substantially fewer FLOPs per episode than other
acceleration baselines with comparable success rates
(\cref{tab:main,fig:pareto}).

On LIBERO with OpenWAM, DyWAM achieves 98.85\% success, compared with
99.25\% for the official cache.
The official cache uses 4.4$\times$ as many FLOPs as
DyWAM, and dense inference uses 11.1$\times$ as many.
TeaCache, the lowest-cost baseline in this setting,
achieves 99.00\% success but requires 3.4$\times$ as many FLOPs as DyWAM.

On RoboTwin with OpenWAM, DyWAM uses fewer FLOPs than
C$^3$ache and achieves a higher success rate
(93.65\% vs.\ 77.59\%).
VLA-Cache achieves 91.97\% success but uses 5.3$\times$
as many FLOPs as DyWAM.
On LIBERO with FastWAM-Joint, the action-only Fast-WAM variant uses 8.8 fewer TFLOPs per
episode than DyWAM, but its success rate is 1.15
percentage points lower (\cref{fig:pareto}) and the action-only variant is specific to that backbone.

\paragraph{Generality across WAMs and Benchmarks.}
DyWAM reduces inference cost across diverse WAM architectures and
manipulation benchmarks. In the evaluated settings, FLOPs per episode
fall by factors of 3.2--11.1, with task success changing
by $-3.40$ to $-0.33$ percentage points
(\cref{tab:main} and \cref{fig:teaser}e).
These results suggest that the learned routing in DyWAM can be
integrated into pretrained WAMs to exploit computational redundancy
shared across architectures.

\paragraph{Dynamic Computation.}
\label{sec:vis}
DyWAM achieves this efficiency with dynamic routing. Its routers learn
to allocate computation across three levels
by trading action error against FLOPs. The resulting allocation changes both across the chunks and within a chunk.

\begin{figure}[!htb]
\centering
\includegraphics[width=\textwidth]{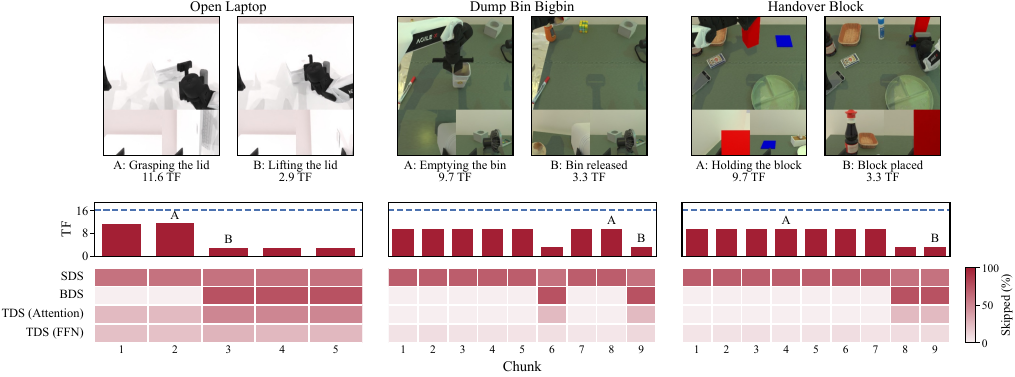}
\caption{\textbf{Compute allocation across action chunks in DyWAM.}
Each group demonstrates on RoboTwin testset with OpenWAM, and each column
represents an action chunk.
The images show the observations
for the chunks with the highest (A) and lowest (B) FLOPs. The bars show TFLOPs per chunk, and the dashed
line marks the mean for OpenWAM with its official cache.
Darker heatmap cells indicate larger skipped fractions for the
corresponding skipping levels.}
\label{fig:alloc}
\end{figure}

Across chunks, the amount of computation varies over the course of tasks. In the laptop-opening replay, the
chunks for grasping and then lifting the lid cost 11.6~TFLOPs and
2.9~TFLOPs, respectively (\cref{fig:alloc}).
The harder manipulation tasks require more computation.
On RoboTwin, DyWAM switches compute allocations within
55\% of testsets. Based on our observation, it tends to update
the world prediction more often at the episode start.

\begin{figure}[!htb]
\centering
\includegraphics[width=\textwidth]{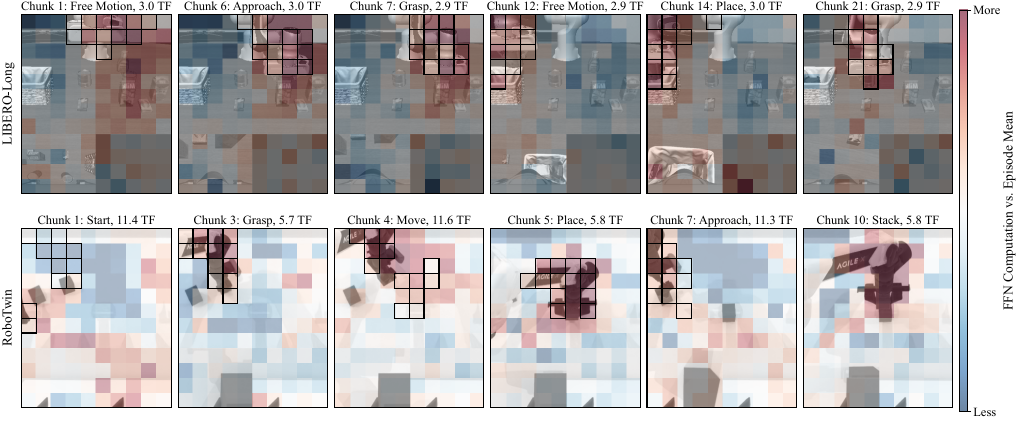}
\caption{\textbf{Spatial allocation of TDS in DyWAM.}
Each row shows six action chunks from one episode (LIBERO-Long
on top and RoboTwin below). Red and blue indicate where world tokens
pass through the FFN in more and fewer layers, respectively, than the
episode average at that location. Black boxes mark the cells with the
largest RGB changes between the current and next observations in the
third-person view (LIBERO-Long) or the head-camera view
(RoboTwin).}
\label{fig:vis}
\end{figure}

Within a chunk, the FFN router tends to allocate more computation to
regions that change by the next observation, like the areas around the
moving arms (\cref{fig:vis}). Across the LIBERO and RoboTwin replays, the regions
where the FFN router computes more are consistently those that change more
by the next observation (Appendix~\ref{sec:tokens}).

\paragraph{Inference Latency.}
The FLOP savings of DyWAM also lead to faster inference.
Across the evaluated settings,
DyWAM reduces median latency per action chunk by factors of
1.5--5.0 relative to the unaccelerated backbones
(\cref{tab:latency}). On LIBERO, the median latency of OpenWAM drops from
788.1~ms to 159.6~ms (4.9$\times$).

\begin{table}[!htb]
\centering
\small
\setlength{\tabcolsep}{0pt}
\begin{tabular*}{\linewidth}{@{\hspace{6pt}\extracolsep{\fill}}ll ccc@{\hspace{6pt}}}
\toprule
Backbone & Benchmark & Base (ms) & DyWAM (ms) & Speedup \\
\midrule
OpenWAM & LIBERO & 788.1 & 159.6 & 4.9$\times$ \\
 & RoboTwin~2.0 & 810.1 & 287.9 & 2.8$\times$ \\
 & RoboCasa365 & 788.2 & 158.0 & 5.0$\times$ \\
\midrule
Cosmos Policy & LIBERO & 433.9 & 282.5 & 1.5$\times$ \\
 & RoboCasa & 479.1 & 315.6 & 1.5$\times$ \\
\midrule
FastWAM-Joint & LIBERO & 743.2 & 258.4 & 2.9$\times$ \\
\bottomrule
\end{tabular*}
\caption{\textbf{Inference latency per action chunk.} Median wall-clock latency (ms) is measured in eager PyTorch.}
\label{tab:latency}
\end{table}

\FloatBarrier
\subsection{Ablation Study}
\label{sec:ablation}
\begin{table}[!htb]
\centering
\small
\setlength{\tabcolsep}{8pt}
\begin{tabularx}{\linewidth}{X >{\centering\arraybackslash}p{2.4cm} >{\centering\arraybackslash}p{2.4cm} >{\centering\arraybackslash}p{2.4cm}}
\toprule
Setting & SR (\%) & TF/ep. & TF/chunk \\
\midrule
\rowcolor{gray!12}
DyWAM ($\lambda{=}3$) & 98.85 & 46.1 & 2.89 \\
\midrule
\multicolumn{4}{l}{\emph{(a) Levels disabled at inference}} \\
\quad w/o SDS (no step skipping)  & 99.05 & 56.2 & 3.53 \\
\quad w/o BDS (world every step)  & 98.90 & 89.1 & 5.65 \\
\quad w/o TDS (no token skipping) & 98.75 & 53.1 & 3.40 \\
\midrule
\multicolumn{4}{l}{\emph{(b) Token selection, 64\% kept}} \\
\quad learned FFN router             & 97.45 & 46.0 & 2.71 \\
\quad random                         & 90.65  & 57.8  & 2.69 \\
\quad fixed positions                & 95.20   & 49.1   & 2.71 \\
\quad layer skip                     & 80.15 & 67.6 & 2.69 \\
\midrule
\multicolumn{4}{l}{\emph{(c) Training}} \\
\quad w/o LoRA                       & 98.15  & 47.9  & 2.85 \\
\quad staged (model, then routers)   & 98.55  & 49.8  & 3.04 \\
\bottomrule
\end{tabularx}
\caption{\textbf{Ablation study on LIBERO.}
The table compares (a) skipping levels disabled at inference,
(b) FFN token selection at comparable compute budgets, and
(c) training variants. In (b), fixed-position selection and
whole-layer skipping retain the step, branch, and attention routers.}
\label{tab:ablation}
\end{table}

\paragraph{Contribution of Each Level.}
On LIBERO with OpenWAM, all three skipping levels contribute to the
reduction in FLOPs per episode (\cref{tab:ablation}a).
Without BDS, the world branch runs at every executed denoising step,
nearly doubling the per-episode cost. FLOPs per episode rise by 22\%
when SDS is disabled and by 15\% when TDS is disabled.
On the other WAMs, these levels also consistently reduce
FLOPs per chunk (Appendix~\ref{sec:ablx}).

\begin{figure}[!htb]
\centering
\begin{minipage}[t]{0.485\linewidth}
  \centering
  \includegraphics[width=\linewidth]{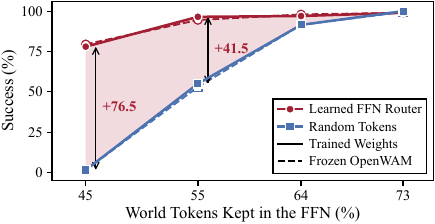}
  \captionof{figure}{\textbf{The advantage of learned token selection grows as the FFN budget shrinks.}
  The curves show task success on LIBERO under the most frequently used allocation. At each layer, the FFN processes $k$ of the 360 world tokens.}
  \label{fig:budget}
\end{minipage}%
\hfill
\begin{minipage}[t]{0.485\linewidth}
  \centering
  \includegraphics[width=\linewidth]{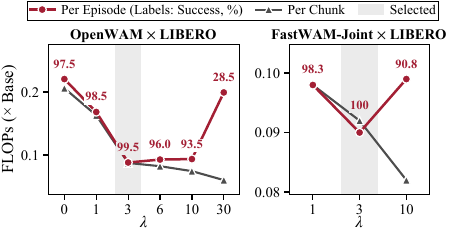}
  \captionof{figure}{\textbf{Per-chunk and per-episode FLOPs across different $\lambda$.}
  Each curve is normalized by the corresponding FLOP count of the base. Gray shading marks the $\lambda$ used for the results in \cref{tab:main}.}
  \label{fig:lambda}
\end{minipage}
\end{figure}

\paragraph{Importance of Learned Token Selection.}
Learned token selection improves task success at comparable FLOPs per
action chunk (\cref{tab:ablation}b). With roughly 64\% of the world tokens
processed by the FFN, the learned router achieves 97.45\% success,
compared with 95.20\% for fixed positions, 90.65\% for random
selection, and 80.15\% for whole-layer skipping.
On LIBERO, the success gap between learned and random
selection widens as fewer tokens are kept (\cref{fig:budget}).
At a 55\%
keep rate, success is 96.5\% with the learned router and
55.0\% with random selection. The same trend holds with
frozen OpenWAM weights.

\paragraph{Training Design.}
The training design in \cref{sec:training} yields the lowest FLOPs per
episode among the tested variants at comparable task success
(\cref{tab:ablation}c). Training without LoRA lowers success to
98.15\%. Together with the frozen-backbone comparison, this result
suggests that LoRA helps the routers learn during training. Training
LoRA and the FFN router before the remaining routers also lowers success
and increases FLOPs per episode by 8\%.

\paragraph{Sensitivity to the Compute Price.}
Increasing the compute price $\lambda$ lowers FLOPs per action chunk,
while a large $\lambda$ can make the policy generate more chunks per
episode. This trade-off can favor an intermediate $\lambda$ for
minimizing FLOPs per episode (\cref{fig:lambda}).
On LIBERO with
OpenWAM, $\lambda{=}3$ gives the lowest observed episode cost. Increasing
$\lambda$ to 30 raises the mean chunk count from 15.3 to
50.9 and more than doubles FLOPs per episode.

\FloatBarrier
\section{Conclusion}
\label{sec:conclusion}
We presented DyWAM, a world action model that skips imagination
redundancy by learning which computation its actions need. It has three
properties.
\textbf{Dynamic.} DyWAM decides its computation hierarchically and adaptively. Its routers learn these decisions from
the real-time input, so the computation changes
over an episode and concentrates on the most dynamic scene parts.
\textbf{Efficient.} The routers and the model are trained together to trade
action error against FLOPs. DyWAM therefore uses the fewest FLOPs among the
compared accelerators at comparable success, and it also substantially lowers latency.
\textbf{Generalizable.} The same routers and training objective apply to
three WAMs with different architectures and to four benchmarks.

\paragraph{Limitations and Future Work.}
DyWAM starts from pretrained WAMs. It fine-tunes lightweight routers
and LoRAs on backbones that were pretrained for dense
computation. These backbones never see skipped steps, branches or tokens
during pretraining. Their representations are built for dense computation,
which may limit dynamic robot decision. We see DyWAM as a first step towards WAMs that autonomously decide their own
computation. A natural next step is to pretrain dynamic WAM foundation
models that learn when, where and what to imagine, scaling imagination to
more capable robots at the control frequency that real-world manipulation
requires.

\clearpage
\bibliographystyle{unsrtnat}
\bibliography{main}

\begin{thebibliography}{59}
\providecommand{\natexlab}[1]{#1}
\providecommand{\url}[1]{\texttt{#1}}
\expandafter\ifx\csname urlstyle\endcsname\relax
  \providecommand{\doi}[1]{doi: #1}\else
  \providecommand{\doi}{doi: \begingroup \urlstyle{rm}\Url}\fi

\bibitem[Kim et~al.(2026)Kim, Gao, Lin, et~al.]{kim2026cosmospolicy}
Moo~Jin Kim, Yihuai Gao, Tsung-Yi Lin, et~al.
\newblock {Cosmos Policy}: Fine-tuning video models for visuomotor control and
  planning.
\newblock \emph{arXiv preprint arXiv:2601.16163}, 2026.

\bibitem[Bi et~al.(2025)Bi, Tan, Xie, et~al.]{bi2025motus}
Hongzhe Bi, Hengkai Tan, Shenghao Xie, et~al.
\newblock {Motus}: A unified latent action world model.
\newblock \emph{arXiv preprint arXiv:2512.13030}, 2025.

\bibitem[Li et~al.(2026{\natexlab{a}})Li, Zhang, Luo, et~al.]{li2026lingbotva}
Lin Li, Qihang Zhang, Yiming Luo, et~al.
\newblock Causal world modeling for robot control.
\newblock \emph{arXiv preprint arXiv:2601.21998}, 2026{\natexlab{a}}.

\bibitem[Ye et~al.(2026)Ye, Ge, Zheng, et~al.]{ye2026dreamzero}
Seonghyeon Ye, Yunhao Ge, Kaiyuan Zheng, et~al.
\newblock World action models are zero-shot policies.
\newblock \emph{arXiv preprint arXiv:2602.15922}, 2026.

\bibitem[Wang et~al.(2026{\natexlab{a}})Wang, Huang, Li,
  et~al.]{wang2026openwam}
Yuran Wang, Siqiao Huang, Mingleyang Li, et~al.
\newblock {OpenWAM}: An open, modular exploration towards systematic
  world-action model pretraining.
\newblock \emph{arXiv preprint arXiv:2609.07398}, 2026{\natexlab{a}}.

\bibitem[Su et~al.(2026{\natexlab{a}})Su, Lin, Wang, Zhang, Wu, Zhang, Jin, Yu,
  Li, Lu, Yang, and Liu]{su2026onewm}
Yue Su, Bokai Lin, Xinkai Wang, Chubin Zhang, Xiangnan Wu, Kuan Zhang, Weiyang
  Jin, Jiwen Yu, Yiming Li, Cewu Lu, Lixin Yang, and Xihui Liu.
\newblock Can world and action modeling benefit each other under unified causal
  training?
\newblock \emph{arXiv preprint arXiv:2610.21095}, 2026{\natexlab{a}}.

\bibitem[Huang et~al.(2026)Huang, Zhang, Liu, Liu, Yang, Mao, Wang, Xiao, Lin,
  Hu, Chu, Liu, Fan, Qi, Han, and Chen]{huang2026longwam}
Wei Huang, Bohan Zhang, Chenzhi Liu, Isabella Liu, Shuai Yang, Weian Mao,
  Luozhou Wang, Yicheng Xiao, Weifeng Lin, Qixin Hu, Bryan Chu, Sifei Liu,
  Linxi Fan, Xiaojuan Qi, Song Han, and Yukang Chen.
\newblock {Long-WAM}: Scaling the context of world-action models.
\newblock \emph{arXiv preprint arXiv:2610.10528}, 2026.

\bibitem[Zhao et~al.(2023)Zhao, Kumar, Levine, and Finn]{zhao2023act}
Tony~Z. Zhao, Vikash Kumar, Sergey Levine, and Chelsea Finn.
\newblock Learning fine-grained bimanual manipulation with low-cost hardware.
\newblock In \emph{Robotics: Science and Systems (RSS)}, 2023.

\bibitem[Lipman et~al.(2023)Lipman, Chen, Ben-Hamu, Nickel, and
  Le]{lipman2023flow}
Yaron Lipman, Ricky T.~Q. Chen, Heli Ben-Hamu, Maximilian Nickel, and Matt Le.
\newblock Flow matching for generative modeling.
\newblock In \emph{International Conference on Learning Representations
  (ICLR)}, 2023.

\bibitem[Song et~al.(2021)Song, Meng, and Ermon]{song2021ddim}
Jiaming Song, Chenlin Meng, and Stefano Ermon.
\newblock Denoising diffusion implicit models.
\newblock In \emph{International Conference on Learning Representations
  (ICLR)}, 2021.

\bibitem[Lu et~al.(2022)Lu, Zhou, Bao, Chen, Li, and Zhu]{lu2022dpmsolver}
Cheng Lu, Yuhao Zhou, Fan Bao, Jianfei Chen, Chongxuan Li, and Jun Zhu.
\newblock {DPM-Solver}: A fast {ODE} solver for diffusion probabilistic model
  sampling in around 10 steps.
\newblock In \emph{Advances in Neural Information Processing Systems
  (NeurIPS)}, 2022.

\bibitem[Salimans and Ho(2022)]{salimans2022progressive}
Tim Salimans and Jonathan Ho.
\newblock Progressive distillation for fast sampling of diffusion models.
\newblock In \emph{International Conference on Learning Representations
  (ICLR)}, 2022.

\bibitem[Song et~al.(2023)Song, Dhariwal, Chen, and
  Sutskever]{song2023consistency}
Yang Song, Prafulla Dhariwal, Mark Chen, and Ilya Sutskever.
\newblock Consistency models.
\newblock In \emph{International Conference on Machine Learning (ICML)}, 2023.

\bibitem[Dai et~al.(2024)Dai, Chen, Wang, Liu, Dai, and Tang]{dai2024motionlcm}
Wenxun Dai, Ling-Hao Chen, Jingbo Wang, Jinpeng Liu, Bo~Dai, and Yansong Tang.
\newblock {MotionLCM}: Real-time controllable motion generation via latent
  consistency model.
\newblock In \emph{European Conference on Computer Vision (ECCV)}, pages
  390--408, 2024.

\bibitem[Ma et~al.(2024)Ma, Fang, and Wang]{ma2024deepcache}
Xinyin Ma, Gongfan Fang, and Xinchao Wang.
\newblock {DeepCache}: Accelerating diffusion models for free.
\newblock In \emph{IEEE/CVF Conference on Computer Vision and Pattern
  Recognition (CVPR)}, 2024.

\bibitem[Liu et~al.(2025)Liu, Zhang, Wang, et~al.]{liu2025teacache}
Feng Liu, Shiwei Zhang, Xiaofeng Wang, et~al.
\newblock Timestep embedding tells: It's time to cache for video diffusion
  model.
\newblock In \emph{IEEE/CVF Conference on Computer Vision and Pattern
  Recognition (CVPR)}, 2025.

\bibitem[Zhao et~al.(2026)Zhao, Nguyen, Lu, and Shang]{zhao2026c3ache}
Weisen Zhao, Lam Nguyen, Zhicong Lu, and Yuzhang Shang.
\newblock {C$^3$ache}: Accelerating world action models with cross inference
  chunk cache.
\newblock \emph{arXiv preprint arXiv:2606.08962}, 2026.

\bibitem[Bolya and Hoffman(2023)]{bolya2023tomesd}
Daniel Bolya and Judy Hoffman.
\newblock Token merging for fast stable diffusion.
\newblock In \emph{IEEE/CVF Conference on Computer Vision and Pattern
  Recognition Workshops (CVPRW)}, 2023.

\bibitem[Zou et~al.(2025)Zou, Liu, Liu, et~al.]{zou2025toca}
Chang Zou, Xuyang Liu, Ting Liu, et~al.
\newblock Accelerating diffusion transformers with token-wise feature caching.
\newblock In \emph{International Conference on Learning Representations
  (ICLR)}, 2025.

\bibitem[Xie et~al.(2026)Xie, Wang, Mi, et~al.]{xie2026sparsewam}
Xinling Xie, Haodong Wang, Jiazhi Mi, et~al.
\newblock {Sparse-WAM}: Accelerating world action models via action-guided
  sparse imagination.
\newblock \emph{arXiv preprint arXiv:2609.38984}, 2026.

\bibitem[Yuan et~al.(2026)Yuan, Dong, Liu, and Zhao]{yuan2026fastwam}
Tianyuan Yuan, Zibin Dong, Yicheng Liu, and Hang Zhao.
\newblock {Fast-WAM}: Do world action models need test-time future imagination?
\newblock \emph{arXiv preprint arXiv:2603.16666}, 2026.

\bibitem[Han et~al.(2021)Han, Huang, Song, Yang, Wang, and
  Wang]{han2021dynamic}
Yizeng Han, Gao Huang, Shiji Song, Le~Yang, Honghui Wang, and Yulin Wang.
\newblock Dynamic neural networks: A survey.
\newblock \emph{IEEE Transactions on Pattern Analysis and Machine Intelligence
  (TPAMI)}, 2021.

\bibitem[Zhao et~al.(2025)Zhao, Han, Tang, Wang, Song, Huang, Wang, and
  You]{zhao2025dydit}
Wangbo Zhao, Yizeng Han, Jiasheng Tang, Kai Wang, Yibing Song, Gao Huang, Fan
  Wang, and Yang You.
\newblock Dynamic diffusion transformer.
\newblock In \emph{International Conference on Learning Representations
  (ICLR)}, 2025.

\bibitem[Hu et~al.(2022)Hu, Shen, Wallis, Allen-Zhu, Li, Wang, Wang, and
  Chen]{hu2022lora}
Edward~J. Hu, Yelong Shen, Phillip Wallis, Zeyuan Allen-Zhu, Yuanzhi Li, Shean
  Wang, Lu~Wang, and Weizhu Chen.
\newblock {LoRA}: Low-rank adaptation of large language models.
\newblock In \emph{International Conference on Learning Representations
  (ICLR)}, 2022.

\bibitem[Hu et~al.(2026)Hu, Wang, Liu, Chen, Guo, Shi, Liu, Rao, Wang, and
  Xiong]{hu2026simulating}
Yuqi Hu, Longguang Wang, Xian Liu, Ling-Hao Chen, Yuwei Guo, Yukai Shi, Ce~Liu,
  Anyi Rao, Zeyu Wang, and Hui Xiong.
\newblock Simulating the real world: A unified survey of multimodal generative
  models.
\newblock \emph{IEEE Transactions on Pattern Analysis and Machine Intelligence
  (TPAMI)}, 48\penalty0 (9), 2026.

\bibitem[Du et~al.(2023)Du, Yang, Dai, et~al.]{du2023unipi}
Yilun Du, Mengjiao Yang, Bo~Dai, et~al.
\newblock Learning universal policies via text-guided video generation.
\newblock In \emph{Advances in Neural Information Processing Systems
  (NeurIPS)}, 2023.

\bibitem[Wu et~al.(2024)Wu, Jing, Cheang, et~al.]{wu2024gr1}
Hongtao Wu, Ya~Jing, Chilam Cheang, et~al.
\newblock Unleashing large-scale video generative pre-training for visual robot
  manipulation.
\newblock In \emph{International Conference on Learning Representations
  (ICLR)}, 2024.

\bibitem[Cheang et~al.(2024)Cheang, Chen, Jing, et~al.]{cheang2024gr2}
Chi-Lam Cheang, Guangzeng Chen, Ya~Jing, et~al.
\newblock {GR-2}: A generative video-language-action model with web-scale
  knowledge for robot manipulation.
\newblock \emph{arXiv preprint arXiv:2410.06158}, 2024.

\bibitem[Li et~al.(2025{\natexlab{a}})Li, Gao, Sadigh, et~al.]{li2025uva}
Shuang Li, Yihuai Gao, Dorsa Sadigh, et~al.
\newblock Unified video action model.
\newblock \emph{arXiv preprint arXiv:2503.00200}, 2025{\natexlab{a}}.

\bibitem[Liu et~al.(2026{\natexlab{a}})Liu, Zhang, Lin, Wang, Wang, Wang, and
  Qi]{liu2026mobiagent}
Chenzhi Liu, Yue Zhang, Jiehong Lin, Jianan Wang, Bo~Wang, Zhongrui Wang, and
  Xiaojuan Qi.
\newblock {MobiAgent}: Dual-loop recursive policy self-improvement for
  long-horizon mobile manipulation.
\newblock In \emph{Conference on Robot Learning (CoRL)}, 2026{\natexlab{a}}.

\bibitem[Liu et~al.(2026{\natexlab{b}})Liu, Lin, Huang, Huang, Li, Zhang,
  Huang, Cai, Wang, Kosuge, Wang, and Qi]{liu2026roboevo2}
Chenzhi Liu, Jiehong Lin, Wei Huang, Xuzhao Huang, Haoyuan Li, Yang Zhang,
  Junchao Huang, Chenyeyang Cai, Bo~Wang, Kazuhiro Kosuge, Zhongrui Wang, and
  Xiaojuan Qi.
\newblock {RoboEvo$^2$}: Recursive robot self-improvement via harness-policy
  co-evolution.
\newblock \emph{arXiv preprint arXiv:2611.34675}, 2026{\natexlab{b}}.

\bibitem[Li et~al.(2026{\natexlab{b}})Li, Huang, Lin, Zhang, Liu, Zhou, Fan,
  Qi, and Yang]{li2026refocus}
Haoyuan Li, Wei Huang, Jiehong Lin, Shengrong Zhang, Chenzhi Liu, Shengchao
  Zhou, Hehe Fan, Xiaojuan Qi, and Yi~Yang.
\newblock {ReFocus}: Progress-guided adaptive practice for long-horizon robotic
  manipulation reinforcement learning.
\newblock \emph{arXiv preprint arXiv:2611.32639}, 2026{\natexlab{b}}.

\bibitem[Wong et~al.(2026)Wong, Bai, Bao, Yang, Liu, Lin, Huang, Li, Liu, Yang,
  Kutyniok, Wang, and Qi]{wong2026wiserrl}
Kwunhang Wong, Yang Bai, Qingyang Bao, Liudi Yang, Chenzhi Liu, Jiehong Lin,
  Wei Huang, Lin Li, Ziyuan Liu, Yujie Yang, Gitta Kutyniok, Zhongrui Wang, and
  Xiaojuan Qi.
\newblock {WISER-RL}: A wake-sleep learning mechanism for robot reinforcement
  learning from one demonstration.
\newblock \emph{arXiv preprint arXiv:2611.34043}, 2026.

\bibitem[Akbari et~al.(2026)Akbari, Zhang, Akbari, et~al.]{akbari2026flashwam}
Arman Akbari, Ci~Zhang, Arash Akbari, et~al.
\newblock {Flash-WAM}: Modality-aware distillation for world action models.
\newblock \emph{arXiv preprint arXiv:2606.05254}, 2026.

\bibitem[Ji et~al.(2026)Ji, Meng, Cui, Li, Zhou, Hua, Chen, and
  Wang]{ji2026bac}
Kangye Ji, Yuan Meng, Hanyun Cui, Ye~Li, Jianbo Zhou, Shengjia Hua, Lei Chen,
  and Zhi Wang.
\newblock Block-wise adaptive caching for accelerating diffusion policy.
\newblock In \emph{International Conference on Learning Representations
  (ICLR)}, 2026.

\bibitem[Su et~al.(2026{\natexlab{b}})Su, Chen, Shi, Liu, Zhang, Huang, Zhong,
  Zhu, Liu, and Liu]{su2026worldguidance}
Yue Su, Sijin Chen, Haixin Shi, Mingyu Liu, Zhengshen Zhang, Ningyuan Huang,
  Weiheng Zhong, Zhengbang Zhu, Yuxiao Liu, and Xihui Liu.
\newblock World guidance: World modeling in condition space for action
  generation.
\newblock In \emph{International Conference on Machine Learning (ICML)}, volume
  306 of \emph{Proceedings of Machine Learning Research}, pages 115917--115933,
  2026{\natexlab{b}}.

\bibitem[Feng et~al.(2026)Feng, Fan, Qin, et~al.]{feng2026worldcache}
Weilun Feng, Guoxin Fan, Haotong Qin, et~al.
\newblock {WorldCache}: Accelerating world models for free via heterogeneous
  token caching.
\newblock \emph{arXiv preprint arXiv:2603.06331}, 2026.

\bibitem[Xu et~al.(2025)Xu, Wang, Xia, Zhu, Huang, and Xu]{xu2025vlacache}
Siyu Xu, Yunke Wang, Chenghao Xia, Dihao Zhu, Tao Huang, and Chang Xu.
\newblock {VLA-Cache}: Efficient vision-language-action manipulation via
  adaptive token caching.
\newblock In \emph{Advances in Neural Information Processing Systems
  (NeurIPS)}, 2025.

\bibitem[Wang et~al.(2026{\natexlab{b}})Wang, Xu, Xiang, Pan, Zhou, Li, and
  Dai]{wang2026specprune}
Hanzhen Wang, Jiaming Xu, Yushun Xiang, Jiayi Pan, Yongkang Zhou, Yong-Lu Li,
  and Guohao Dai.
\newblock {SpecPrune-VLA}: Accelerating vision-language-action models via
  action-aware self-speculative pruning.
\newblock In \emph{International Conference on Machine Learning (ICML)},
  2026{\natexlab{b}}.

\bibitem[Lv et~al.(2024)Lv, Si, Song, et~al.]{lv2024fastercache}
Zhengyao Lv, Chenyang Si, Junhao Song, et~al.
\newblock {FasterCache}: Training-free video diffusion model acceleration with
  high quality.
\newblock \emph{arXiv preprint arXiv:2410.19355}, 2024.

\bibitem[Xi et~al.(2025)Xi, Yang, Zhao, et~al.]{xi2025sparsevideogen}
Haocheng Xi, Shuo Yang, Yilong Zhao, et~al.
\newblock Sparse {VideoGen}: Accelerating video diffusion transformers with
  spatial-temporal sparsity.
\newblock \emph{arXiv preprint arXiv:2502.01776}, 2025.

\bibitem[Li et~al.(2025{\natexlab{b}})Li, Li, Cai, et~al.]{li2025radial}
Xingyang Li, Muyang Li, Tianle Cai, et~al.
\newblock Radial attention: {$O(n\log n)$} sparse attention with energy decay
  for long video generation.
\newblock In \emph{Advances in Neural Information Processing Systems
  (NeurIPS)}, 2025{\natexlab{b}}.

\bibitem[Tang et~al.(2026)Tang, Liang, Wan, Zhu, Xu, Zhou, Song, You, and
  Zhao]{tang2026efficient}
Weidong Tang, Zhiyuan Liang, Xinyan Wan, Chen Zhu, Zhaopan Xu, Pengfei Zhou,
  Yan Song, Yang You, and Wangbo Zhao.
\newblock Efficient video object segmentation and tracking with recurrent
  dynamic submodel.
\newblock In \emph{Proceedings of the IEEE/CVF Conference on Computer Vision
  and Pattern Recognition (CVPR)}, pages 20912--20921, 2026.

\bibitem[Teerapittayanon et~al.(2016)Teerapittayanon, McDanel, and
  Kung]{teerapittayanon2016branchynet}
Surat Teerapittayanon, Bradley McDanel, and H.~T. Kung.
\newblock {BranchyNet}: Fast inference via early exiting from deep neural
  networks.
\newblock In \emph{International Conference on Pattern Recognition (ICPR)},
  2016.

\bibitem[Huang et~al.(2018)Huang, Chen, Li, Wu, van~der Maaten, and
  Weinberger]{huang2018msdnet}
Gao Huang, Danlu Chen, Tianhong Li, Felix Wu, Laurens van~der Maaten, and
  Kilian~Q. Weinberger.
\newblock Multi-scale dense networks for resource efficient image
  classification.
\newblock In \emph{International Conference on Learning Representations
  (ICLR)}, 2018.

\bibitem[Yue et~al.(2024)Yue, Wang, Kang, et~al.]{yue2024deervla}
Yang Yue, Yulin Wang, Bingyi Kang, et~al.
\newblock {DeeR-VLA}: Dynamic inference of multimodal large language models for
  efficient robot execution.
\newblock In \emph{Advances in Neural Information Processing Systems
  (NeurIPS)}, 2024.

\bibitem[Wang et~al.(2018)Wang, Yu, Dou, Darrell, and
  Gonzalez]{wang2018skipnet}
Xin Wang, Fisher Yu, Zi-Yi Dou, Trevor Darrell, and Joseph~E. Gonzalez.
\newblock {SkipNet}: Learning dynamic routing in convolutional networks.
\newblock In \emph{European Conference on Computer Vision (ECCV)}, 2018.

\bibitem[Raposo et~al.(2024)Raposo, Ritter, Richards, et~al.]{raposo2024mod}
David Raposo, Sam Ritter, Blake Richards, et~al.
\newblock Mixture-of-depths: Dynamically allocating compute in
  transformer-based language models.
\newblock \emph{arXiv preprint arXiv:2404.02258}, 2024.

\bibitem[Rao et~al.(2021)Rao, Zhao, Liu, Lu, Zhou, and
  Hsieh]{rao2021dynamicvit}
Yongming Rao, Wenliang Zhao, Benlin Liu, Jiwen Lu, Jie Zhou, and Cho-Jui Hsieh.
\newblock {DynamicViT}: Efficient vision transformers with dynamic token
  sparsification.
\newblock In \emph{Advances in Neural Information Processing Systems
  (NeurIPS)}, 2021.

\bibitem[Yin et~al.(2022)Yin, Vahdat, Alvarez, Mallya, Kautz, and
  Molchanov]{yin2022avit}
Hongxu Yin, Arash Vahdat, Jose~M. Alvarez, Arun Mallya, Jan Kautz, and Pavlo
  Molchanov.
\newblock {A-ViT}: Adaptive tokens for efficient vision transformer.
\newblock In \emph{IEEE/CVF Conference on Computer Vision and Pattern
  Recognition (CVPR)}, 2022.

\bibitem[Meng et~al.(2022)Meng, Li, Chen, Lan, Wu, Jiang, and
  Lim]{meng2022adavit}
Lingchen Meng, Hengduo Li, Bor-Chun Chen, Shiyi Lan, Zuxuan Wu, Yu-Gang Jiang,
  and Ser-Nam Lim.
\newblock {AdaViT}: Adaptive vision transformers for efficient image
  recognition.
\newblock In \emph{IEEE/CVF Conference on Computer Vision and Pattern
  Recognition (CVPR)}, 2022.

\bibitem[Williams(1992)]{williams1992reinforce}
Ronald~J. Williams.
\newblock Simple statistical gradient-following algorithms for connectionist
  reinforcement learning.
\newblock \emph{Machine Learning}, 8\penalty0 (3):\penalty0 229--256, 1992.

\bibitem[Bengio et~al.(2013)Bengio, L{\'e}onard, and Courville]{bengio2013ste}
Yoshua Bengio, Nicholas L{\'e}onard, and Aaron Courville.
\newblock Estimating or propagating gradients through stochastic neurons for
  conditional computation.
\newblock \emph{arXiv preprint arXiv:1308.3432}, 2013.

\bibitem[Liu et~al.(2023)Liu, Zhu, Gao, Feng, Liu, Zhu, and
  Stone]{liu2023libero}
Bo~Liu, Yifeng Zhu, Chongkai Gao, Yihao Feng, Qiang Liu, Yuke Zhu, and Peter
  Stone.
\newblock {LIBERO}: Benchmarking knowledge transfer for lifelong robot
  learning.
\newblock In \emph{Advances in Neural Information Processing Systems
  (NeurIPS)}, 2023.

\bibitem[Chen et~al.(2025)Chen, Chen, Chen, Cai, Liu, Li, Liang, Lin, Ge, Gu,
  Deng, Guo, Nian, Xie, Chen, Su, Xu, Liu, Hu, Gao, Wang, Liang, Qin, Yang,
  Luo, and Mu]{chen2025robotwin2}
Tianxing Chen, Zanxin Chen, Baijun Chen, Zijian Cai, Yibin Liu, Zixuan Li,
  Qiwei Liang, Xianliang Lin, Yiheng Ge, Zhenyu Gu, Weiliang Deng, Yubin Guo,
  Tian Nian, Xuanbing Xie, Qiangyu Chen, Kailun Su, Tianling Xu, Guodong Liu,
  Mengkang Hu, Huan-ang Gao, Kaixuan Wang, Zhixuan Liang, Yusen Qin, Xiaokang
  Yang, Ping Luo, and Yao Mu.
\newblock {RoboTwin} 2.0: A scalable data generator and benchmark with strong
  domain randomization for robust bimanual robotic manipulation.
\newblock \emph{arXiv preprint arXiv:2506.18088}, 2025.

\bibitem[Nasiriany et~al.(2026)Nasiriany, Nasiriany, Maddukuri, and
  Zhu]{nasiriany2026robocasa365}
Soroush Nasiriany, Sepehr Nasiriany, Abhiram Maddukuri, and Yuke Zhu.
\newblock {RoboCasa365}: A large-scale simulation framework for training and
  benchmarking generalist robots.
\newblock In \emph{International Conference on Learning Representations
  (ICLR)}, 2026.

\bibitem[Nasiriany et~al.(2024)Nasiriany, Maddukuri, Zhang, Parikh, Lo, Joshi,
  Mandlekar, and Zhu]{nasiriany2024robocasa}
Soroush Nasiriany, Abhiram Maddukuri, Lance Zhang, Adeet Parikh, Aaron Lo,
  Abhishek Joshi, Ajay Mandlekar, and Yuke Zhu.
\newblock {RoboCasa}: Large-scale simulation of everyday tasks for generalist
  robots.
\newblock In \emph{Robotics: Science and Systems (RSS)}, 2024.

\bibitem[Selvaraju et~al.(2024)Selvaraju, Ding, Chen,
  et~al.]{selvaraju2024fora}
Pratheba Selvaraju, Tianyu Ding, Tianyi Chen, et~al.
\newblock {FORA}: Fast-forward caching in diffusion transformer acceleration.
\newblock \emph{arXiv preprint arXiv:2407.01425}, 2024.

\bibitem[Chen et~al.(2024)Chen, Shen, Ye, et~al.]{chen2024deltadit}
Pengtao Chen, Mingzhu Shen, Peng Ye, et~al.
\newblock {$\Delta$-DiT}: A training-free acceleration method tailored for
  diffusion transformers.
\newblock \emph{arXiv preprint arXiv:2406.01125}, 2024.

\end{thebibliography}

\clearpage
\beginappendix
\startcontents[appendix]
\setcounter{table}{0}
\setcounter{figure}{0}
\setcounter{equation}{0}
\renewcommand{\thetable}{S\arabic{table}}
\renewcommand{\thefigure}{S\arabic{figure}}
\renewcommand{\theequation}{S\arabic{equation}}
\renewcommand{\theHtable}{S\arabic{table}}
\renewcommand{\theHfigure}{S\arabic{figure}}
\renewcommand{\theHequation}{S\arabic{equation}}

We organize our appendix as follows. \Cref{sec:real} evaluates DyWAM on a real robot. \Cref{sec:p05} asks how much of the imagination of a WAM is
redundant, at the level of steps, branches and tokens, and whether the
redundancy depends on the input. \Cref{sec:theory} analyzes the trade-off
between action deviation and computation: how the input-dependent allocation
helps, how skipped computation reaches the actions and the task value, and
why the router gradient is unbiased.
\Cref{sec:learn} shows how the computation of DyWAM changes along
episodes, across tasks, between consecutive chunks and across the scene.
\Cref{sec:rollouts} shows closed-loop rollouts and the
futures that DyWAM imagines. \Cref{sec:results} gives all test results,
\cref{sec:ablations} further analyses, \cref{sec:impl} the details of the
method, training, evaluation and baselines, and \cref{sec:related-ext} an
extended discussion of related work.

\vspace{0.6em}
{\subsectionfont\sffamily\bfseries\accentblue{Contents}\par}
\vspace{0.2em}
{\setlength{\parskip}{0pt}\linespread{0.92}\selectfont\footnotesize\printcontents[appendix]{l}{1}{\setcounter{tocdepth}{2}}}
\clearpage

\section{Real-World Experiments}
\label{sec:real}
This section takes DyWAM from the simulated benchmarks of
Section~\ref{sec:setup} to a real robot. It deploys OpenWAM, its official cache and
DyWAM on a bimanual ALOHA robot and compares their success and computation.

\subsection{Task and Setup}
\label{sec:real-setup}
\paragraph{Robot and task.} The robot has two 6-DoF arms with parallel
grippers and three RGB cameras at $640{\times}480$: a head camera and one
camera on each wrist. The task follows the instruction ``Pick up the red block
and place it in the box.'' The right arm picks the red block from the table
and drops it into a transparent box (\cref{fig:real}). A trial succeeds when
the block lies fully inside the box, and fails when it does not within
120\,s.

\paragraph{Data.} The training set holds 150 teleoperated
demonstrations recorded on the same robot across five scene layouts. A
held-out set of 60 further demonstrations from these layouts is never used
for training. The states, actions and
camera frames are resampled to the 25\,Hz control rate from their recorded
timestamps. The state and the action are the 14 absolute joint positions and
gripper openings of the two arms, normalized with statistics of the training
demonstrations.

\paragraph{Base model.} The base starts from the released RoboTwin checkpoint
of OpenWAM and uses its three-camera layout, with the head camera as the main
view. Only the action encoder, the action decoder and the proprioception
encoder are re-initialized to match the 14 joint dimensions, and all other
weights are kept. A chunk holds 48 actions and the
sampler uses 10 denoising steps, as in the released model. Fine-tuning
follows the official recipe of OpenWAM: AdamW with learning rate $10^{-4}$,
betas $(0.9, 0.95)$ and weight decay 0.01, a cosine schedule with 5\% warm-up,
equal weights for the video and action flow losses, BF16, and a batch of 4 per GPU, with the text encoder and the VAE frozen.

\paragraph{DyWAM and the official cache.} DyWAM trains on the deployed
base with the recipe of OpenWAM on RoboTwin (\cref{sec:train}) without changes, i.e.,
$\lambda=1$, 128 updates with a batch of 4 windows from the training
demonstrations and rank-16 LoRA. The official cache uses its released setting
(\cref{sec:baselines}).

\paragraph{Evaluation.} The test set consists of closed-loop trials on the
robot, separate from the training and held-out demonstrations. Each model runs
10 trials in each of two of the layouts, 20 trials per model, and all models
are tested on the same two layouts. The policy runs synchronously: the robot executes
the whole chunk before the next observation. All models run on one NVIDIA
RTX PRO 6000 Blackwell workstation GPU in BF16. The FLOPs per chunk follow
\cref{sec:flops} and are counted for every model on the same held-out windows,
one every 25 steps of the held-out demonstrations. The latency of a chunk is
measured on the robot from the observation to the returned actions, and the
first chunk of each episode is left out as warm-up.

\subsection{Does DyWAM Keep Its Gains on a Real Robot?}
\label{sec:real-results}
\begin{figure}[p]
\centering
\includegraphics[width=0.86\linewidth]{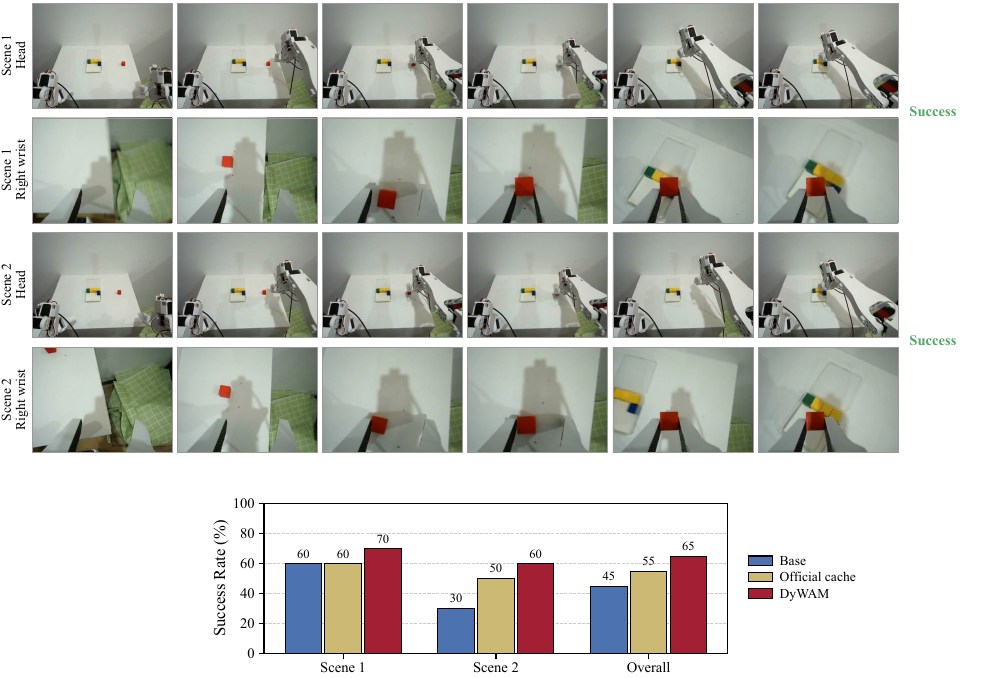}
\caption{\textbf{DyWAM on the real-robot pick task.} Top: two successful
episodes of DyWAM, one per scene layout, seen from the head camera and the
right-wrist camera, with frames from the start of the motion until the block
is in the box. Bottom: success rate per scene layout (10 trials each) and
over both layouts (20 trials).}
\label{fig:real}
\vspace{0.3em}
\includegraphics[width=0.9\linewidth]{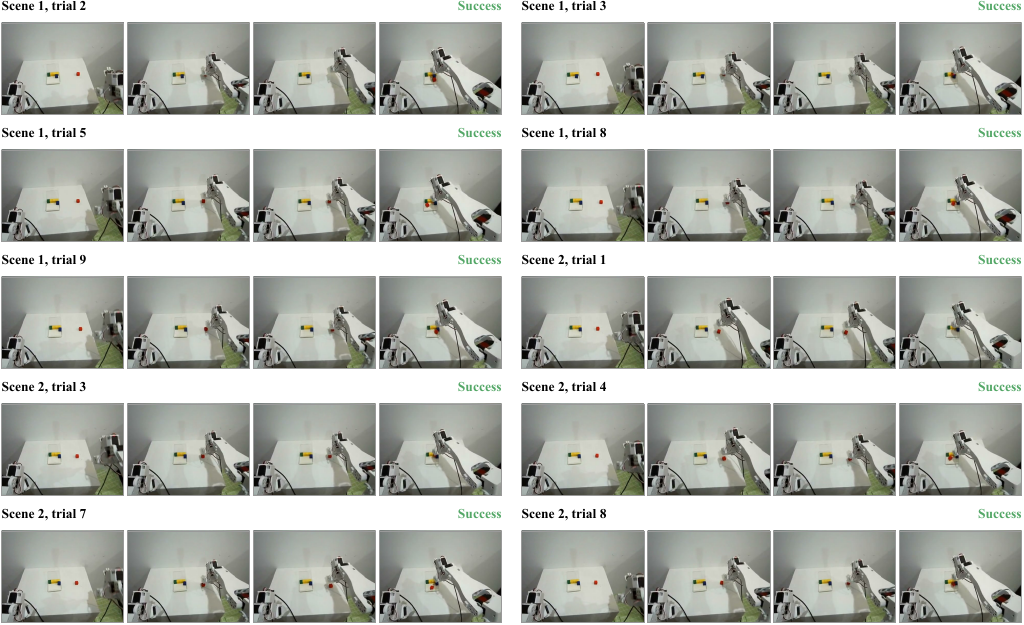}
\caption{\textbf{Further successful episodes of DyWAM on the real-robot pick
task}. Each group of four frames spans one episode, from
the start of the motion until the block is in the box.}
\label{fig:real-more}
\end{figure}

\textbf{DyWAM succeeds in both scene layouts and computes the
least.} \Cref{fig:real,tab:real} give the results. DyWAM succeeds in
65\% of the trials, against 45\% for the base model and
55\% for the official cache, and it leads in each of the two
layouts. It computes 2.9 TF per chunk, 11.7$\times$ less
than the base model and 4.7$\times$ less than the official cache,
and 3.0 TF per chunk over its trials on the robot. On the robot, it
halves the median latency per chunk of the base model, from 353 to
175\,ms (2.0$\times$). The episodes of \cref{fig:real} show DyWAM approaching the block,
grasping it and placing it in the box, seen from the head and the right-wrist
cameras. \Cref{fig:real-more} shows ten further successful episodes of
DyWAM across both layouts. The gains of DyWAM in simulation therefore
carry over to a real robot with a new embodiment, an action space of absolute
joints and a recipe transferred unchanged from RoboTwin.

\begin{table}[!htb]
\centering
\footnotesize
\setlength{\tabcolsep}{5pt}
\begin{tabular}{l cc c cc}
\toprule
Method & Scene 1 & Scene 2 & Success (\%) & TF / chunk & Reduction \\
\midrule
Base & 6/10 & 3/10 & 45 & 33.4 & 1.0$\times$ \\
Official cache~\cite{wang2026openwam} & \underline{6/10} & \underline{5/10} & \underline{55} & \underline{13.4} & \underline{2.5$\times$} \\
\rowcolor{gray!12}
DyWAM ($\lambda{=}1$) & \textbf{7/10} & \textbf{6/10} & \textbf{65} & \textbf{2.9} & \textbf{11.7$\times$} \\
\bottomrule
\end{tabular}
\caption{\textbf{Real-robot pick task with OpenWAM.} Successes per scene
layout, success rate over both layouts, and FLOPs per chunk. }
\label{tab:real}
\end{table}

\section{How Redundant Is the Imagination of a WAM?}
\label{sec:p05}
This section gives the full analysis behind Figure~\ref{fig:teaser}, which
motivates the three levels of DyWAM (Section~\ref{sec:method}). The step and
branch analyses run the frozen OpenWAM offline on held-out windows of the LIBERO
training demonstrations (\cref{sec:train}) and compare its actions with the
expert actions. The token analysis and the per-task episodes run in closed
loop.

\begin{figure}[!htb]
\centering
\includegraphics[width=0.76\linewidth]{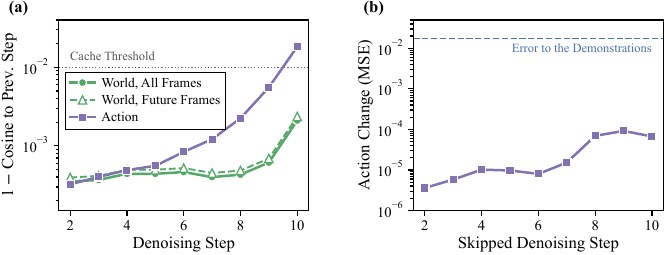}
\caption{\textbf{Step redundancy of the frozen OpenWAM.} \textbf{(a)} One minus
the cosine similarity between the flows predicted at adjacent denoising
steps. The dotted line marks the threshold of the official cache.
\textbf{(b)} Change of the final action when one denoising step is skipped.
The dashed line marks the error of the full sampler to the expert actions.}
\label{fig:redundancy}
\end{figure}

\subsection{How Similar Are Adjacent Denoising Steps?}
\label{sec:p05-steps}
The cosine similarity of the flows predicted at adjacent denoising steps
falls from 0.99965 (steps 1--2) to 0.99790 (steps 9--10) for
the world flow and from 0.99968 to 0.98173 for the action flow
(\cref{fig:redundancy}a). The future latent frames alone behave like the
whole world flow. The action flow changes most at the last steps, where its
similarity falls below the threshold of the official cache setting ($\tau{=}0.99$).
The world flow, which the cache tests, stays above it.

\subsection{How Much Does Skipping One Step Change the Action?}
\label{sec:p05-reuse}
Skipping a single denoising step and keeping the flow of the previous step
changes the final action by an MSE of $3.6\times 10^{-6}$ to $9.2\times 10^{-5}$
(\cref{fig:redundancy}b), two to four orders of magnitude below the error of
the full sampler to the expert actions (0.01748). How much a step can be
skipped differs from chunk to chunk, so DyWAM learns the threshold per
chunk from the action error instead of using one hand-set threshold.

\subsection{Does the Action Need a Fresh Imagination?}
\label{sec:p05-branch}
\Cref{tab:p05} computes the action branch at all ten steps and the world
branch at ten, five or one of them. Computing the world branch once does not
increase the action error and costs 8.5$\times$ fewer FLOPs. One
world-branch forward costs 3.25 TF and one action-only forward
0.063 TF, so the world branch accounts for 98\% of a full
denoising step.

\begin{table}[H]
\centering
\footnotesize
\begin{tabular}{l c c c}
\toprule
World branch computed & Count & Action MSE & TF / chunk \\
\midrule
Every step & 10 & 0.01745 & 33.10 \\
Every second step & 5  & 0.01666 & 16.87 \\
First step only & 1  & 0.01688 & 3.88 \\
\bottomrule
\end{tabular}
\caption{\textbf{Branch redundancy of the frozen OpenWAM.} The action branch
runs at every step. Action MSE is measured against the expert actions.}
\label{tab:p05}
\end{table}

\subsection{How Many World Tokens Does the Action Need?}
\label{sec:p05-tokens}
Figure~\ref{fig:teaser}c runs the frozen OpenWAM with step and branch skipping
on the LIBERO test episodes and removes world tokens in two ways.
Restricting the world attention of each query block to the top-scoring
fraction $r$ of the key blocks keeps the success at 98.85\%,
98.55\% and 95.20\% for $r=0.75$, $0.5$ and
$0.25$, so most world attention is redundant. Passing only $k$ randomly drawn
world tokens of each layer through the FFN lowers the success to
90.40\%, 52.20\% and 3.05\% at
64\%, 55\% and 45\% of the tokens. Which tokens are computed matters more in
the FFN than in attention, which is why DyWAM learns an FFN router
(\cref{sec:budget}).

\subsection{Imagination Redundancy in Other WAMs}
\label{sec:p05-wams}
\begin{figure}[!htb]
\centering
\includegraphics[width=0.82\linewidth]{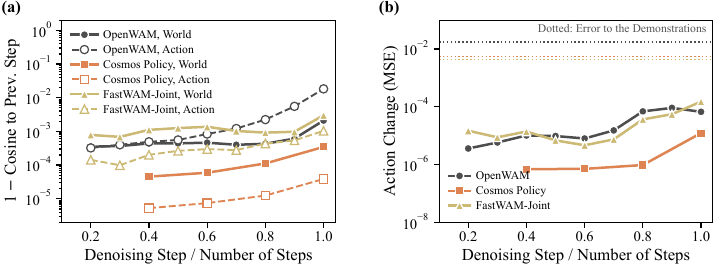}
\caption{\textbf{Redundancy of three frozen WAMs on LIBERO.} The step
index is divided by the number of steps of each sampler. \textbf{(a)}
Similarity of the world and action outputs at adjacent steps. \textbf{(b)}
Change of the final action when one step is skipped. Dotted lines mark the
error of the full sampler to the expert actions.}
\label{fig:appx-wams}
\end{figure}

\Cref{fig:appx-wams} repeats the step analyses on the frozen
LIBERO models of Cosmos Policy and FastWAM-Joint (\cref{sec:backbones}).
Adjacent steps are as similar as on OpenWAM. The cosine similarity of the world
outputs of adjacent steps stays above 0.997 on all three backbones,
and that of the action outputs above 0.998 on Cosmos Policy and
FastWAM-Joint (\cref{fig:appx-wams}a). Skipping one step changes the final
action by at most $1.2\times10^{-5}$ on Cosmos Policy and $1.5\times10^{-4}$ on
FastWAM-Joint, more than an order of magnitude below their errors to the
expert actions (\cref{fig:appx-wams}b). Step redundancy is thus common to
WAMs and not specific to OpenWAM.

\subsection{Training-Free Skips on Four LIBERO Tasks}
\label{sec:p05-task}
\begin{figure}[p]
\centering
\includegraphics[width=0.86\linewidth]{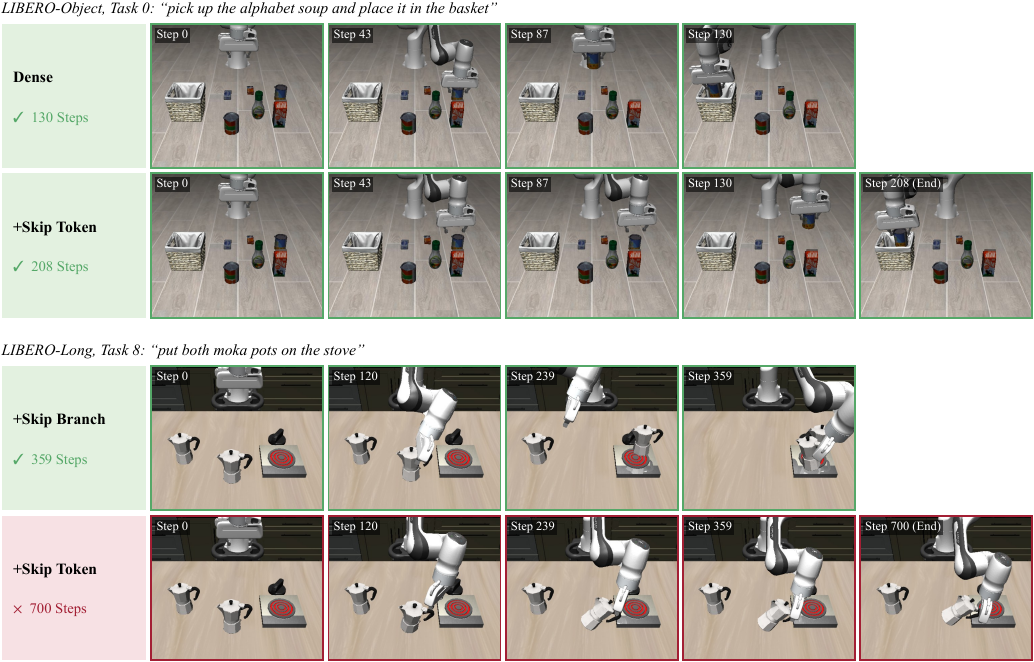}\\[2pt]
\includegraphics[width=0.86\linewidth]{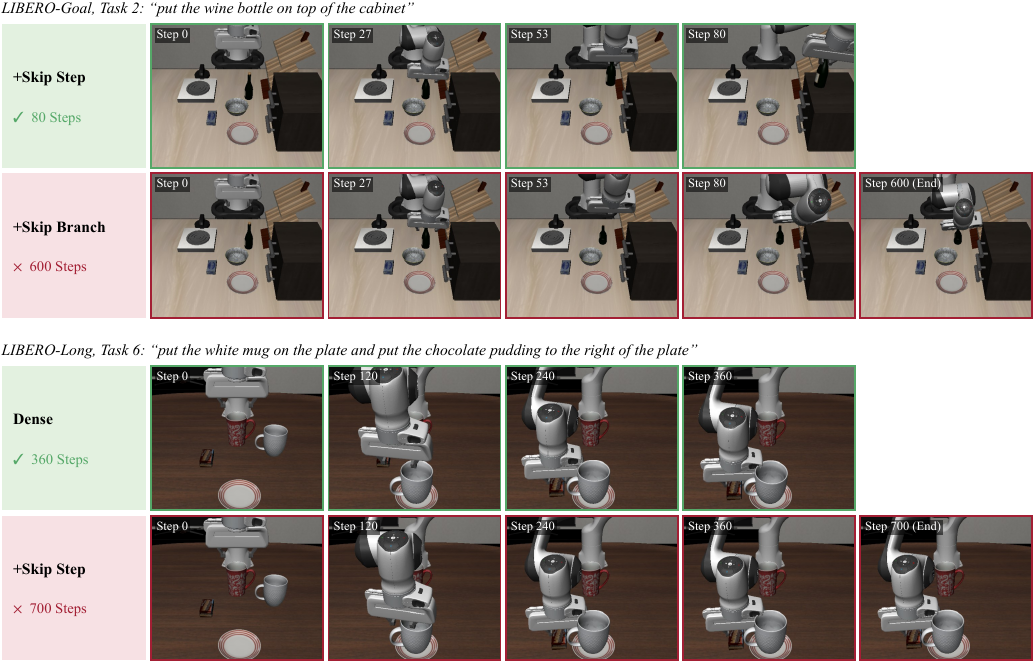}
\caption{\textbf{Episodes of Figure~\ref{fig:teaser}d on the four tasks.} For
each task, the top row shows the last tier that succeeds and the bottom row
the next tier, at the same steps. The last frame of the bottom row is the end
of that run. Green marks success and red marks failure.}
\label{fig:replay1}
\end{figure}

Figure~\ref{fig:teaser}d adds three training-free skips to the frozen OpenWAM in
turn: step skipping, then the world branch at the first computed step only,
and then partial random world tokens of each layer in the
FFN, drawn at random. \Cref{fig:replay1} replays one episode of
each of its four tasks under the last tier that succeeds and under the next
one, from the same initial state.

The four tasks fail at different tiers. The LIBERO-Object episode succeeds
with all three skips, although it takes 208 instead of
130 steps. With token skipping added, the moka-pot episode
brings the nearer pot to the stove, but the pot stays tilted against the
stove edge and the other pot is never touched. With branch skipping added,
the wine-bottle episode moves back and forth between the bottle and the
cabinet without picking up the bottle. With step skipping alone, the
LIBERO-Long task 6 episode puts the mug on the plate, carries the pudding
next to the plate and then stays still until the timeout. Overall, a skip that one
task tolerates makes another fail.

\begin{samepage}
\section{Theoretical Analysis of Dynamic Computation Allocation}
\label{sec:theory}

We analyze how DyWAM trades action deviation against FLOPs and
conditioning the allocation on observation features lowers the expected chunk loss. We bound how skipping steps, branches, and token computation
can affect the executed actions and relate action deviation to task value.
We also show that the grouped estimator used to train the allocation
routers gives an unbiased gradient estimate for the chunk objective
and removes within-group sampling variance.

\subsection{Preliminaries and Setup}
\label{sec:theory-setup}

Following Eq.~(\ref{eq:alloc}), the step, branch, and attention routers
(parameters $\psi$) choose the chunk-level allocation
$\xi_j=(\tau_j,\mathbf b_j,r_j)$ from observation features
$h_j=\phi(o_j)$. During generation, the FFN router (parameters $\eta$)
computes the token masks $\mathbf m_j$ from the hidden states of the
world forwards that run. We write $\omega_j=(\xi_j,\mathbf m_j)$ for the
realized computation decision.
\par
\end{samepage}

\paragraph{Closed-loop execution.}
Let $j=1,\ldots,T$ index the chunks generated before termination. At the
start of chunk $j$, the environment has state $s_j$ and supplies a
possibly partial observation $o_j\sim\mathcal O(\cdot\mid s_j)$. Given the
allocation $\xi_j$ and sampler randomness $\zeta_j$, the WAM with
parameters $\theta$ (including adaptation) and FFN router $\eta$ generates
the actions for the next $n$ primitive steps,
\begin{equation}
\widehat{\mathbf a}_j = G_{\theta,\eta}(o_j,\xi_j;\zeta_j)_{1:n}.
\label{eq:theory-generation}
\end{equation}
The subscript $1\!:\!n$ takes the first $n$ actions of the generated
sequence. We model the full environment state at chunk boundaries as a
controlled Markov process. Given $s_j$ and $\widehat{\mathbf a}_j$, the
distribution of the next state is independent of the preceding history.
The chunk transition and reward are
\begin{equation}
s_{j+1}\sim P_n(\cdot\mid s_j,\widehat{\mathbf a}_j),
\qquad
R_j=\sum_{i=1}^n R_{j,i},
\label{eq:theory-transition}
\end{equation}
Here $P_n$ composes the $n$ primitive transitions and $R_{j,i}$ is the
reward at primitive step $i$ of chunk $j$. Early termination within a
chunk is represented by an absorbing state with zero subsequent reward.

Write $C_j=C(o_j,\omega_j;\zeta_j)$ for the executed transformer FLOPs of
chunk $j$, using Eq.~(\ref{eq:levels}). The explicit dependence on $\zeta_j$
accounts for skipped steps and token masks that depend on the sampler trajectory.
The episode cost sums over the number $T$ of chunks actually generated,
\begin{equation}
C_{\mathrm{ep}}=\sum_{j=1}^{T} C_j.
\label{eq:theory-episode-cost}
\end{equation}

\paragraph{Fixed-distribution comparison.}
We compare allocation policies on a fixed distribution $\mu$ of
demonstration windows. Each policy $u\in\mathcal U$ selects $\xi$ from
$h$ and incurs action deviation $D_u$ and transformer FLOPs $C_u$.
Their normalized means are $d(u)=\mathbb E_\mu[D_u]/D_{\mathrm{norm}}$
and $c(u)=\mathbb E_\mu[C_u]/C_{\mathrm{norm}}$. The averages include
the randomness of the window, the allocation, and the sampler.
Taking the expectation of the chunk loss $\mathcal L_u$ in
Eq.~(\ref{eq:chunkloss}) under policy $u$ gives
\begin{equation}
F_\lambda(u)=\mathbb E_\mu[\mathcal L_u]=d(u)+\lambda c(u).
\label{eq:theory-objective}
\end{equation}
At each compute price $\lambda\ge 0$ that we compare, we assume a global
minimizer exists and denote any such policy by $u_\lambda$. The means
are finite and $c(u)\ge 0$. We use the same $\mu$, feasible class, FLOPs
convention, and positive normalizers at every price. The WAM and FFN
parameters $\theta,\eta$ can be held fixed or included in a larger
common feasible class evaluated by \cref{eq:theory-objective}.

\subsection{The Action-Deviation--Compute Trade-off}
\label{sec:theory-tradeoff}

The compute price $\lambda$ in \cref{eq:theory-objective} sets the penalty
for transformer FLOPs when minimizing expected action deviation. On the
same demonstration distribution and over the same policy class,
increasing $\lambda$ gives no more expected computation and no less
expected action deviation at a global optimum.

\begin{proposition}[Monotone trade-off]
\label{prop:tradeoff}
Let $0\le\lambda_1<\lambda_2$ and choose any global minimizer
$u_i=u_{\lambda_i}$ at each price. Write $d_i=d(u_i)$ and $c_i=c(u_i)$.
Then $c_2\le c_1$, $d_2\ge d_1$, and
\begin{equation}
\lambda_1(c_1-c_2)\le d_2-d_1\le\lambda_2(c_1-c_2).
\label{eq:theory-tradeoff}
\end{equation}
Every global minimizer at a positive price is Pareto efficient in
expected deviation and computation. In particular, for $\lambda>0$,
$u_\lambda$ minimizes $d(u)$ among all $u\in\mathcal U$ satisfying
$c(u)\le c(u_\lambda)$.
\end{proposition}

\begin{proof}
Since $u_1$ minimizes $F_{\lambda_1}$, we have
$F_{\lambda_1}(u_1)\le F_{\lambda_1}(u_2)$, which gives the lower
bound in \cref{eq:theory-tradeoff}. Optimality of $u_2$ at $\lambda_2$
gives the upper bound. The bounds imply
$(\lambda_2-\lambda_1)(c_1-c_2)\ge 0$, hence $c_2\le c_1$. Since
$\lambda_1\ge 0$, the lower bound then gives $d_2\ge d_1$. At any
$\lambda>0$, both objectives have positive weights. A policy that
improved either objective while keeping the other at or below its
attained value would decrease $F_\lambda$, contradicting optimality.
\end{proof}

When the higher price saves compute, \cref{eq:theory-tradeoff} bounds the
increase in normalized action deviation per unit saved between $\lambda_1$
and $\lambda_2$. Equal compute implies equal deviation. In raw units,
the price is $\lambda D_{\mathrm{norm}}/C_{\mathrm{norm}}$ units of
action deviation per FLOP.

For a normalized compute budget $c(u)\le B$, the Lagrangian for
minimizing $d(u)$ is $F_\lambda(u)-\lambda B$. Thus $\lambda$ is the
multiplier on the compute constraint. Sweeping positive prices selects
supported points $(c(u_\lambda),d(u_\lambda))$ on the Pareto frontier,
each on a supporting line of slope $-\lambda$. The same point can be
optimal over a range of prices, and a prescribed budget can select a
Pareto point that no positive price reaches.

\begin{corollary}[Optimal value as a function of price]
\label{cor:value}
The function $V(\lambda)=\inf_{u\in\mathcal U}F_\lambda(u)$ is
nondecreasing and concave for $\lambda\ge 0$. At the two prices in
Proposition~\ref{prop:tradeoff}, it satisfies
\begin{equation}
c_2\le \frac{V(\lambda_2)-V(\lambda_1)}{\lambda_2-\lambda_1}\le c_1.
\label{eq:theory-value}
\end{equation}
At any differentiable interior price with an attained minimum,
$V'(\lambda)=c(u_\lambda)$ for every global minimizer $u_\lambda$.
\end{corollary}

\begin{proof}
For each $u$, $F_\lambda(u)$ is affine in $\lambda$ with slope $c(u)\ge 0$.
Its pointwise infimum over $u$ is concave and nondecreasing. Evaluating
$u_1$ at $\lambda_2$ gives the upper bound in \cref{eq:theory-value}.
Evaluating $u_2$ at $\lambda_1$ gives the lower bound. The objective
of any minimizer $u_\lambda$ bounds $V$ from above and agrees with it
at $\lambda$. If $V$ is differentiable there, its slope is the slope
$c(u_\lambda)$ of that objective.
\end{proof}

Proposition~\ref{prop:tradeoff} applies to global optima on the fixed distribution $\mu$.
The training procedure in \cref{sec:train} uses finite stochastic updates
and a separate loss for the FFN router. At deployment, the policy can
change the observations encountered and the number of chunks $T$.
We therefore measure task success and episode FLOPs
(\cref{eq:theory-episode-cost}) directly in the price sweep
(\cref{sec:lamsweep}).

\subsection{Value of Dynamic Allocation}
\label{sec:theory-input-dependent}

At a fixed compute price, the optimal dynamic allocation can achieve a lower expected
chunk loss than the best fixed allocation. We use the demonstration
distribution $\mu$ and chunk loss from \cref{eq:theory-objective}.
We hold $\lambda$, the WAM parameters $\theta$, the FFN router parameters
$\eta$, the sampler, the normalizers, and the FLOPs convention fixed.
All windows share a finite, nonempty set of candidate allocations $\Xi$.
Skipped steps and token masks can vary during generation under a fixed
allocation $\xi=(\tau,\mathbf b,r)$.

Let $W=(o,\mathbf a^\star)$ be a window drawn from $\mu$, and let
$H=\phi(o)$ be the observation features available when choosing $\xi$.
Write $\mathcal L_\xi$ for the chunk loss in Eq.~(\ref{eq:chunkloss}) on
window $W$ under allocation $\xi$ and sampler randomness $\zeta$.
The expected loss of allocation $\xi$ conditional on $H=h$ is
\begin{equation}
\ell_\lambda(h,\xi)=\mathbb E_\mu[\mathcal L_\xi\mid H=h].
\label{eq:theory-conditional-loss}
\end{equation}
The expectation averages over demonstration windows and sampler draws.

A fixed policy uses the same allocation for every window. A dynamic
policy selects an allocation from $\Xi$ based on $H$ before generation.
For each feature value $h$, selecting the first minimizer of
$\ell_\lambda(h,\xi)$ in a fixed ordering of the finite set $\Xi$ gives
a measurable policy. The minimum expected losses under fixed and dynamic
allocation are, respectively,
\begin{equation}
L_{\mathrm S}(\lambda)=\min_{\xi\in\Xi}\mathbb E_\mu[\ell_\lambda(H,\xi)],
\qquad
L_{\mathrm D}(\lambda)=\mathbb E_\mu\!\left[\min_{\xi\in\Xi}
  \ell_\lambda(H,\xi)\right].
\label{eq:theory-fixed-dynamic}
\end{equation}

\begin{proposition}[Value of dynamic allocation]
\label{prop:dynamic}
The gain $\Gamma_\lambda=L_{\mathrm S}(\lambda)-L_{\mathrm D}(\lambda)$
is nonnegative. The gain is zero exactly when some fixed allocation
minimizes the conditional loss almost surely.
\end{proposition}

\begin{proof}
Let $\xi_{\mathrm S}$ be a fixed allocation that attains
$L_{\mathrm S}(\lambda)$. The gain from dynamic allocation is
\begin{equation}
\Gamma_\lambda=
\mathbb E_\mu\!\left[\ell_\lambda(H,\xi_{\mathrm S})
  -\min_{\xi\in\Xi}\ell_\lambda(H,\xi)\right].
\label{eq:theory-conditional-gap}
\end{equation}
The integrand is nonnegative, so a zero gain requires $\xi_{\mathrm S}$
to attain the conditional minimum almost surely. Conversely, any fixed
allocation that attains this minimum almost surely achieves expected
loss $L_{\mathrm D}(\lambda)$, so the gain is zero.
\end{proof}

Dynamic allocation can therefore achieve a lower expected chunk loss than
the best fixed allocation, motivating the observation-dependent routing
in DyWAM.

\subsection{Error Propagation from Skipped Computation}
\label{sec:theory-perturbation}

We bound the difference in executed actions between full and skipped
computation by analyzing how local flow errors propagate across sampling
steps.
Both sampler runs use the same adapted WAM weights, observation,
sampler schedule, and initial noise.
Write $x_k=(\mathbf z_k,\mathbf a_k)$ for the joint sampler state and
$f_k(x)=f_\theta(x,k;o)$ for the full joint flow at step $k$. The full
trajectory follows Eq.~(\ref{eq:sampler}). The sparse trajectory starts
from $\widetilde x_1=x_1$ and updates as
$\widetilde x_{k+1}=\widetilde x_k+\Delta_k\widetilde{\mathbf v}_k$,
where $\widetilde{\mathbf v}_k$ is the flow actually used, including
flows kept from earlier steps. We measure the error introduced at step $k$ by
evaluating the full flow at the same sparse state:
\begin{equation}
\varepsilon_k=\|\widetilde{\mathbf v}_k-f_k(\widetilde x_k)\|_2.
\label{eq:theory-local-defect}
\end{equation}
The difference between $x_k$ and $\widetilde x_k$ captures the error
already accumulated before this step. Joint norms use a fixed scaling
of the world and action coordinates.

\begin{proposition}[Propagation of local defects]
\label{prop:skip}
At each step $k$, assume the full flow $f_k$ is $L_k$-Lipschitz
on a region containing both trajectories, with $0\le L_k<\infty$.
Thus $\|f_k(x)-f_k(y)\|_2\le L_k\|x-y\|_2$ for all states $x,y$ in
that region.
Let $\alpha_k=|\Delta_k|$ and $e_k=\|\widetilde x_k-x_k\|_2$. Then
\begin{equation}
e_{K+1}\le \sum_{k=1}^{K}\alpha_k\varepsilon_k
                 \prod_{\ell=k+1}^{K}(1+\alpha_\ell L_\ell).
\label{eq:theory-terminal-defect}
\end{equation}
If the map from the terminal state to the first $n$ executed actions
is $L_{\mathrm{out}}$-Lipschitz, then
$\|\widehat{\mathbf a}^{\mathrm{skip}}-\widehat{\mathbf a}^{\mathrm{full}}\|_2
\le L_{\mathrm{out}}e_{K+1}$.
\end{proposition}

\begin{proof}
Subtract the two sampler updates and insert $f_k(\widetilde x_k)$
inside the flow difference. The triangle inequality and the Lipschitz
bound for $f_k$ give $e_{k+1}\le(1+\alpha_kL_k)e_k+\alpha_k\varepsilon_k$.
Iterating from $e_1=0$ gives \cref{eq:theory-terminal-defect}.
Applying the output map gives the action bound.
\end{proof}

The product in \cref{eq:theory-terminal-defect} controls how much the
remaining steps can amplify each local defect. For example, if
$L_k\le\overline L$, the product is bounded by
$\exp(\overline L\sum_{k=1}^{K}\alpha_k)$.
The bound is conditional on the realized trajectory and applies with
discrete routing decisions. A direct projection to the executed action
coordinates has $L_{\mathrm{out}}=1$ in the unscaled joint Euclidean norm.

\paragraph{Step skipping (SDS).}
At a skipped step $k$, let $k_{\mathrm s}<k$ be the last computed step.
The sampler still advances the joint state using the flow
$\widetilde{\mathbf v}_{k_{\mathrm s}}$ kept from that step (Section~\ref{sec:sfr}).
Consecutive skipped steps use the same flow until the next computed step. To
separate the error already in that flow from the change since it
was computed, insert the full flow at step $k_{\mathrm s}$ into
\cref{eq:theory-local-defect}. The triangle inequality gives
\[
\varepsilon_k \le \varepsilon_{k_{\mathrm s}}
  + \|f_k(\widetilde x_k)-f_{k_{\mathrm s}}(\widetilde x_{k_{\mathrm s}})\|_2 .
\]
Here $\varepsilon_{k_{\mathrm s}}$ measures the error of the kept flow when it
was computed, which can include branch or token approximations. The second
term measures how much the full flow changes as the state and sampler
time advance from $k_{\mathrm s}$ to $k$.

Assume the full flow satisfies
$\|f_k(x)-f_j(y)\|_2\le L_x\|x-y\|_2+L_t|t_k-t_j|$.
The constants $L_x$ and $L_t$ bound its sensitivity to changes in state
and sampler time, respectively. Also assume the flow used at each
update satisfies $\|\widetilde{\mathbf v}_i\|_2\le M$. For $j<k$, let
$A(j,k)=\sum_{i=j}^{k-1}\alpha_i$ be the total absolute time increment
between the two steps. In an Euler update, the state at step $i$ moves
by $\alpha_i\|\widetilde{\mathbf v}_i\|_2$. Summing these distances gives
$\|\widetilde x_k-\widetilde x_j\|_2\le MA(j,k)$. With
$\Delta_i=t_{i+1}-t_i$, the sampler time difference also satisfies
$|t_k-t_j|\le A(j,k)$. Together these yield
\begin{equation}
\varepsilon_k\le\varepsilon_{k_{\mathrm s}}
                  +(L_xM+L_t)A(k_{\mathrm s},k).
\label{eq:theory-step-reuse-defect}
\end{equation}
The cap $S$ on consecutive skips (\cref{sec:backbones}) keeps
$A(k_{\mathrm s},k)\le S\max_i\alpha_i$ and therefore limits the
contribution of flow changes after step $k_{\mathrm s}$.

In this paper, we use the cosine similarity between the two most recently
computed world flows to decide when to skip a step and keep the flows of
the previous step (Eq.~(\ref{eq:reuse})).
When the recent flows have similar magnitudes, high cosine similarity
indicates a small change relative to their scale. We use this agreement
as a signal that the joint flow will continue to change slowly over
the next few steps. This approximation is motivated by the high
adjacent-step world-flow similarity and the small changes in final
actions when a single step is skipped, observed in
\cref{sec:p05-steps,sec:p05-reuse}.

\paragraph{World-branch skipping (BDS).}
At an action-only step $k$ (Eq.~(\ref{eq:bds})), let $k_{\mathrm w}$ be
the last step that computed the world branch. The sampler advances the
world state using the world flow kept from $k_{\mathrm w}$, while the action
branch computes a new flow using the cached world keys and values.
Several action-only steps can use the same cached keys and values.

For the world flow, the same argument as in
\cref{eq:theory-step-reuse-defect} gives an error bound of
$\varepsilon^w_{k_{\mathrm w}}+(L_x^w M+L_t^w)A(k_{\mathrm w},k)$,
where $\varepsilon_j^w=\|\widetilde{\mathbf v}_j^w
-f_j^w(\widetilde x_j)\|_2$ and $L_x^w,L_t^w$ satisfy the corresponding
world-flow regularity condition. The first term is the error in the
kept world flow when it was computed. The second bounds how much the
full world flow can change as the sampler advances from $k_{\mathrm w}$
to $k$.

In the action branch, the world keys affect which tokens receive
attention, and the world values affect what the branch reads from those
tokens. For one head and action query $\mathbf q\in\mathbb R^{d_q}$, let
$\mathsf A(\mathbf q,\mathbf K,\mathbf V)=
\mathbf V^\top\operatorname{softmax}(\mathbf K\mathbf q/\sqrt{d_q})$.
Let $\mathbf K,\mathbf V$ contain the visible keys and values with
the world branch evaluated at step $k$. Form
$\widehat{\mathbf K},\widehat{\mathbf V}$ by replacing the world entries
with their cached counterparts. Holding the query and visible tokens
fixed gives
\begin{equation}
\begin{aligned}
&\|\mathsf A(\mathbf q,\mathbf K,\mathbf V)
      -\mathsf A(\mathbf q,\widehat{\mathbf K},\widehat{\mathbf V})\|_2\le \|\mathbf V-\widehat{\mathbf V}\|_F
     +\frac{\|\mathbf q\|_2\|\widehat{\mathbf V}\|_{\mathrm{op}}}
            {2\sqrt{d_q}}\,\|\mathbf K-\widehat{\mathbf K}\|_F.
\end{aligned}
\label{eq:theory-cached-attention}
\end{equation}
The first term comes from substituting the cached values at fixed
attention weights. The probability vector has Euclidean norm at most
one, so this change is bounded by the Frobenius norm of the value
difference. The second term comes from substituting the cached keys
with the cached values held fixed. The softmax Jacobian
$\operatorname{diag}(p)-pp^\top$ has spectral norm at most $1/2$ because
its maximum absolute row sum is $\max_i 2p_i(1-p_i)\le 1/2$.
The change in attention weights is therefore bounded by
$\|(\mathbf K-\widehat{\mathbf K})\mathbf q\|_2/(2\sqrt{d_q})$.

Within the same sampler step, an earlier layer can change the action
hidden state and hence the query at the next layer. Let $e_l^a$ be the
norm of the difference between the action hidden states entering
layer $l$ with fresh and cached world information. If the action-layer
update has input sensitivity $A_l^a$ for fixed world keys and values, and
attention-output sensitivity $G_l^a$, then
$e^a_{l+1}\le A_l^a e_l^a+G_l^a\beta_l$.
The first term carries forward the error from earlier layers. The
second accounts for the cache substitution at layer $l$, with $\beta_l$
bounding the attention-output change at the same action hidden state
using \cref{eq:theory-cached-attention} across queries and heads.

\Cref{sec:theory-tds} analyzes the perturbations from token-level skipping.

\subsection{Action Deviation as a Surrogate for Task Value}
\label{sec:theory-task-value}

The quality term $D$ in Eq.~(\ref{eq:chunkloss}) measures the mean squared
deviation of the executed actions from the expert chunk. Under the
Lipschitz condition below, we can use $D$ to bound the expected return
loss from replacing the expert chunk with the generated chunk and
following the same reference policy thereafter.

Consider a window from the fixed distribution $\mu$ in
\cref{sec:theory-setup}, with underlying state $s$ and expert chunk
$\mathbf a^\star$. Starting from $s$, execute a candidate chunk
$\mathbf a$ and then follow a fixed reference policy. Its task value is
\begin{equation}
Q^{\mathrm{ref}}(s,\mathbf a)
  =\mathbb E[R+V^{\mathrm{ref}}(s')\mid s,\mathbf a],
\label{eq:theory-chunk-value}
\end{equation}
where $R$ and $s'$ are the chunk reward and next state in
\cref{eq:theory-transition}. The term $V^{\mathrm{ref}}(s')$ is the
expected remaining return under the reference policy. The state
includes the remaining time for a finite horizon. This value captures
both the reward earned during the chunk and the effect of the chunk
on the state from which the task continues.

Let $\widehat{\mathbf a}_u$ be the executed chunk generated under
allocation policy $u$. We compare it with $\mathbf a^\star$ from
the same state and under the same reference continuation. The
expected task-value deviation from the demonstration is
\begin{equation}
\mathcal V_{\mathrm{ref}}(u)=\mathbb E_\mu\!\left[
  \left|Q^{\mathrm{ref}}(s,\widehat{\mathbf a}_u)
        -Q^{\mathrm{ref}}(s,\mathbf a^\star)\right|\right].
\label{eq:theory-value-deviation}
\end{equation}
where $\mathbb E_\mu$ includes allocation and sampler randomness.
The absolute difference counts changes in either direction, including
when a generated chunk has higher value than the expert chunk.

We assume the task value is Lipschitz in the action chunk, so that for
each state and pair of action chunks in the comparison,
\begin{equation}
\left|Q^{\mathrm{ref}}(s,\mathbf a)-Q^{\mathrm{ref}}(s,\mathbf a')\right|
  \le L_Q\|\mathbf a-\mathbf a'\|_2.
\label{eq:theory-value-lipschitz}
\end{equation}
The finite constant $L_Q$ bounds how sensitive task return can be to a
change in the executed chunk. We use one constant across the compared
windows and the same action coordinates as in $D_u$.

\begin{proposition}[Task-value bound from action deviation]
\label{prop:return}
Under \cref{eq:theory-value-lipschitz}, every allocation policy
$u\in\mathcal U$ with finite expected action deviation satisfies
\begin{equation}
\mathcal V_{\mathrm{ref}}(u)
  \le L_Q\sqrt{n\,\mathbb E_\mu[D_u]}
  = L_Q\sqrt{nD_{\mathrm{norm}}\,d(u)}.
\label{eq:theory-value-bound}
\end{equation}
\end{proposition}

\begin{proof}
Apply \cref{eq:theory-value-lipschitz} to the generated and expert
chunks at each demonstration window to obtain
\[
\left|Q^{\mathrm{ref}}(s,\widehat{\mathbf a}_u)
      -Q^{\mathrm{ref}}(s,\mathbf a^\star)\right|
  \le L_Q\|\widehat{\mathbf a}_u-\mathbf a^\star\|_2
  = L_Q\sqrt{nD_u}.
\]
The equality uses the average squared error over the $n$ executed
actions. Taking the expectation gives
$\mathcal V_{\mathrm{ref}}(u)\le L_Q\sqrt n\,\mathbb E_\mu[\sqrt{D_u}]$.
By Jensen's inequality, $\mathbb E_\mu[\sqrt{D_u}]\le
\sqrt{\mathbb E_\mu[D_u]}$, which gives \cref{eq:theory-value-bound}.
\end{proof}

At a fixed compute budget, minimizing $d(u)$ also minimizes the upper
bound in \cref{eq:theory-value-bound}. For a tolerance $\epsilon_Q>0$
and $L_Q>0$, a normalized action deviation of at most
$\epsilon_Q^2/(nL_Q^2D_{\mathrm{norm}})$ suffices to keep the expected
task-value deviation within $\epsilon_Q$. The routers can score each
allocation using the executed actions and their expert targets.
$Q^{\mathrm{ref}}$ and $L_Q$ quantify what that score controls in the
analysis.

The square root in \cref{eq:theory-value-bound} appears because the
value can change to first order with the action distance, whereas $D_u$
measures its square. Suppose the action gradient of $Q^{\mathrm{ref}}$
has norm at most $G_Q$ at each expert chunk and is $\beta_Q$-Lipschitz
along the segment from the expert to the generated chunk. Taylor's
inequality bounds the first-order term by $G_Q$ times the action
distance and the remainder by $\beta_Q/2$ times the squared distance.
Averaging these terms gives
\begin{equation}
\mathcal V_{\mathrm{ref}}(u)
  \le G_Q\sqrt{nD_{\mathrm{norm}}\,d(u)}
     +\frac{\beta_Q nD_{\mathrm{norm}}}{2}\,d(u).
\label{eq:theory-smooth-value}
\end{equation}
If the expert chunks are stationary for $Q^{\mathrm{ref}}$, their action
gradients vanish and the first term drops out. Under this additional
condition, the bound is proportional to the action MSE.

For the paired full and skipped runs in \cref{sec:theory-perturbation},
let $D_{\mathrm{full}}$ be the deviation of the fully computed chunk
from the expert. The triangle inequality and Proposition~\ref{prop:skip} bound the
distance from the skipped chunk to the expert by
$\sqrt{nD_{\mathrm{full}}}+L_{\mathrm{out}}e_{K+1}$. Applying
\cref{eq:theory-value-lipschitz} gives
\begin{equation}
\left|Q^{\mathrm{ref}}(s,\widehat{\mathbf a}^{\mathrm{skip}})
      -Q^{\mathrm{ref}}(s,\mathbf a^\star)\right|
  \le L_Q\big(\sqrt{nD_{\mathrm{full}}}+L_{\mathrm{out}}e_{K+1}\big).
\label{eq:theory-skip-value-bound}
\end{equation}
The first term reflects the action deviation with full computation.
The second accounts for the perturbation from skipping.

At the two global optima in Proposition~\ref{prop:tradeoff}, the squared upper bounds
in \cref{eq:theory-value-bound} differ by $nL_Q^2D_{\mathrm{norm}}(d_2-d_1)$.
By \cref{eq:theory-tradeoff}, the increase at the higher price is at
most $nL_Q^2D_{\mathrm{norm}}\lambda_2(c_1-c_2)$. The FLOPs saved thus
limit how much the task-value deviation bound can grow on the fixed
demonstration distribution.

\subsection{Unbiased Gradient Estimation for Allocation Routers}
\label{sec:theory-router-gradient}

The grouped estimator gives the step, branch, and attention routers an
unbiased estimate of the gradient of the expected chunk loss. It also
removes the variation due to sampling a single attention ratio within a
group. Evaluating an allocation requires generating a chunk. In
training, we score four candidates per window,
one for each attention ratio in the sampled step-branch group
(\cref{sec:train}).

\paragraph{Gradient target.}
Let $W=(o,\mathbf a^\star)\sim\mu$ and $h=\phi(o)$ as in
\cref{sec:theory-setup,sec:theory-input-dependent}. Index the $M$ candidates
in $\Xi$ by $i$ and write $p_i=p_\psi(\xi_i\mid h)$. Let $L_i(W,\zeta)$
be the chunk loss from Eq.~(\ref{eq:chunkloss}) under sampler draw $\zeta$.
It combines the action deviation and the FLOPs realized under $\xi_i$.
Write $\bar L_i(W)=\mathbb E_\zeta[L_i(W,\zeta)\mid W]$ for the loss
averaged over sampler draws. Since the router assigns probability $p_i$
to this allocation, the expected loss is
\begin{equation}
J_\lambda(\psi)=\mathbb E_{W\sim\mu}\!\left[\sum_{i=1}^M p_i\bar L_i(W)\right]
=F_\lambda(p_\psi).
\label{eq:theory-router-objective}
\end{equation}
We hold the WAM and FFN parameters $\theta,\eta$, the price $\lambda$, and
the normalizers fixed when differentiating with respect to $\psi$. The
router changes the expected loss through the probabilities $p_i$. With
finite expected losses and differentiation under the expectation, this
gives $\nabla_\psi J_\lambda=\mathbb E_{W\sim\mu}
[\sum_i\bar L_i(W)\nabla_\psi p_i]$. This is the score-function gradient
in Eq.~(\ref{eq:router}), since $\nabla_\psi p_i=p_i\nabla_\psi\log p_i$
for $p_i>0$.

\paragraph{Sampling one group.}
The proposal $q$ includes a uniform component so that allocations with low
probability under the current router are still evaluated. Candidates in
the same group share a step threshold and a world mask. Let
$\mathcal I_g$ be the index set of group $g$, and let $g(i)$ be the group
containing $i$. These groups partition the candidates. Given $W$, we draw
an index $I$ from $q$ and evaluate all candidates in $g(I)$ on the same
window with a shared generation seed. The proposal and group probability
are
\begin{equation}
q_i=(1-\epsilon)\,\mathrm{sg}[p_i]+\frac{\epsilon}{M},
\qquad
Q_g=\Pr(g(I)=g\mid W)=\sum_{i\in\mathcal I_g}q_i,
\label{eq:theory-group-proposal}
\end{equation}
where $0<\epsilon<1$ and $\mathrm{sg}$ stops gradients. Drawing any index
in group $g$ triggers the same set of evaluations, so each candidate
loss in that group is observed with probability $Q_g$.

\paragraph{Reference losses and group correction.}
For each candidate, we split the current loss into a fixed reference $b_i$
and a residual $L_i-b_i$. The reference combines the training-window action
deviation and FLOPs using the same normalizers and price. Since every
reference is already available, we can compute their expectation under
the current router exactly. The sampled group supplies the residuals for
the second term of the training surrogate,
\begin{equation}
\widetilde{\mathcal L}_g=\sum_{i=1}^M p_i b_i
  +\sum_{i\in\mathcal I_g}\frac{p_i}{\mathrm{sg}[Q_g]}
  \mathrm{sg}[L_i(W,\zeta)-b_i].
\label{eq:theory-group-surrogate}
\end{equation}
The factor $1/Q_g$ corrects for how often the group's residuals are
observed. The stop-gradient terms treat $Q_g$ and the measured residuals
as constants, so gradients flow only through $p_i$ in both terms.

\begin{proposition}[Unbiased grouped gradient estimator]
\label{prop:unbiased}
Suppose each evaluated loss $L_i$ has conditional mean $\bar L_i(W)$
given $W$ and the selected group. Then the gradient
$\widehat g_g=\nabla_\psi\widetilde{\mathcal L}_g$ satisfies
\begin{equation}
\mathbb E_{W,I,\zeta}[\widehat g_{g(I)}]=\nabla_\psi J_\lambda(\psi).
\label{eq:theory-group-unbiased}
\end{equation}
\end{proposition}

\begin{proof}
Conditional on $W$, group $g$ is evaluated with probability $Q_g>0$.
Averaging the surrogate gradient over the group and sampler draws gives
\begin{align*}
\mathbb E[\widehat g_{g(I)}\mid W]
&=\sum_i b_i\nabla_\psi p_i
 +\sum_g\frac{Q_g}{Q_g}\sum_{i\in\mathcal I_g}
   (\bar L_i(W)-b_i)\nabla_\psi p_i =\sum_i\bar L_i(W)\nabla_\psi p_i.
\end{align*}
The probability $Q_g$ of observing the group cancels its inverse weight.
Every candidate belongs to one group, so its reference contribution is
added once in the full reference term and subtracted once in the expected
residual. Averaging over $W$ gives the gradient of
\cref{eq:theory-router-objective}.
\end{proof}

The correction preserves the expected gradient under the current policy
$p_\psi$ as the proposal explores other allocations. The expected update
therefore retains the same weight $\lambda$ on computation as the
objective analyzed in Proposition~\ref{prop:tradeoff}.

A single-candidate update can vary with the attention ratio drawn even
after the step--branch group is selected. Evaluating all four ratios lets
us average over this source of variation directly.

\begin{corollary}[Within-group sampling variance]
\label{cor:variance}
Fix a window and a joint realization of the candidate losses $L_i$.
Conditional on the window, draw $I\sim q$ independently of these losses.
The grouped gradient is the conditional mean of the single-candidate gradient
$\widehat g_I^{\mathrm{single}}=\sum_i b_i\nabla_\psi p_i
 +(L_I-b_I)\nabla_\psi p_I/q_I$ given the selected group. The squared error
from sampling the allocation therefore satisfies
\begin{equation}
\mathbb E_I\big[\|\widehat g_{g(I)}-g^\star\|_2^2\big]
\le \mathbb E_I\big[\|\widehat g_I^{\mathrm{single}}-g^\star\|_2^2\big],
\qquad g^\star=\sum_i L_i\nabla_\psi p_i.
\label{eq:theory-group-variance}
\end{equation}
\end{corollary}

\begin{proof}
Within group $g$, candidate $i$ has conditional probability $q_i/Q_g$.
Taking the conditional mean of the single-candidate correction cancels
$q_i$, leaving $(1/Q_g)\sum_{i\in\mathcal I_g}(L_i-b_i)\nabla_\psi p_i$,
the correction in the grouped gradient. Conditional Jensen's inequality
gives \cref{eq:theory-group-variance}.
\end{proof}

At fixed candidate losses, the grouped gradient can still vary across
step-branch groups. Within each group, it already averages over the
attention choices. This argument allows the losses to be correlated
through the shared seed. A group draw uses four loss evaluations, compared
with one for a single-candidate draw.

The reference losses affect the variation across groups through the
residuals. References close to the current losses keep the residual
corrections small. If the references match every candidate loss, all
residuals vanish and every group gives the same gradient. The cancellation
in Proposition~\ref{prop:unbiased} applies to any fixed references as the model changes
during training.

\paragraph{Exploration and model adaptation.}
The uniform component in \cref{eq:theory-group-proposal} keeps every
candidate and group reachable, with $q_i\ge\epsilon/M$ and
$Q_g\ge\epsilon|\mathcal I_g|/M$. Since the mixture also includes
$(1-\epsilon)p_i$, it bounds the importance ratios $p_i/q_i$ and
$(\sum_{i\in\mathcal I_g}p_i)/Q_g$ by $1/(1-\epsilon)$. Both ratios are
at most $1.25$ at the training value $\epsilon=0.2$.

For WAM adaptation, only the initially sampled candidate $I$ supplies the
flow-matching example. Each candidate contributes with sampling
probability $q_i$, so its flow-matching gradient is weighted by $p_i/q_i$.
Let $\mathcal L_{\mathrm{flow},i}$ denote the flow-matching loss in
Eq.~(\ref{eq:flowloss}) at candidate $i$, including its own draw of training
noise. For a fixed window and fixed routers, averaging the weighted
gradient for the WAM parameters gives
\begin{equation}
\mathbb E_{I,\zeta_f}\!\left[\frac{p_I}{q_I}\nabla_\theta
  \mathcal L_{\mathrm{flow},I}\,\middle|\,W\right]
=\sum_i p_i\,\mathbb E_{\zeta_f}\!\left[\nabla_\theta
  \mathcal L_{\mathrm{flow},i}\,\middle|\,W\right],
\label{eq:theory-flow-importance}
\end{equation}
where $\zeta_f$ denotes the flow-training randomness. The factor
$q_i(p_i/q_i)=p_i$ makes this the same expected gradient as drawing
the adaptation example from the current router.

\subsection{Token-Level Approximation in TDS}
\label{sec:theory-tds}

\Cref{sec:theory-perturbation} bounds how local flow errors from skipped
computation propagate to the executed actions. Here we analyze the local
errors from the two token-level decisions in TDS (Section~\ref{sec:tsw}). For
each operator, we compare full and reduced computation at the same input
and with the same adapted weights. This isolates the change introduced
by bypassing an FFN or skipping world key blocks.

\paragraph{FFN token bypass.}
Let $X=(\mathbf x_1,\ldots,\mathbf x_{N_w})$ be the input world-token
states of the FFN in layer $l$. Write $F_l(\mathbf x_i)$ for the full FFN
residual of token $i$, including any modulation applied to that residual.
With the binary mask $m_{l,i}$, the full output is
$\mathbf y_i=\mathbf x_i+F_l(\mathbf x_i)$ and the masked output is
$\widetilde{\mathbf y}_i=\mathbf x_i+m_{l,i}F_l(\mathbf x_i)$.
The FFN acts independently on the tokens, so the squared difference
across all world tokens is
\begin{equation}
\|Y-\widetilde Y\|_F^2
=\sum_{i=1}^{N_w}(1-m_{l,i})\|F_l(\mathbf x_i)\|_2^2 .
\label{eq:theory-tds-ffn}
\end{equation}
Two masks that bypass the same number of tokens can give different
errors. If the full residuals were known and the budget allowed $b$
tokens, keeping the $b$ largest residual norms would minimize this error.
Swapping a retained token with a bypassed token of larger residual norm
would reduce the sum in \cref{eq:theory-tds-ffn}. The learned FFN router
chooses the mask from the hidden states available before the FFN.

\paragraph{Attention block selection.}
Consider one attention head and a world query $\mathbf q$ in query block
$i$. Let $\mathcal J_i$ be its nonempty set of visible world key blocks
under the backbone mask. For a retained fraction $0<r\le 1$, the fine
attention in Eq.~(\ref{eq:sparseattn}) keeps all visible action keys and the
$b_i=\lceil r|\mathcal J_i|\rceil$ world blocks with the largest pooled
scores $s_{ij}=\bar{\mathbf q}_i^\top\bar{\mathbf k}_j/\sqrt{d_q}$.
The bars denote block averages, and $d_q$ is the head dimension.
Write $\mathcal S_i$ for the retained world blocks. The following result
relates this ranking to the attention mass assigned by the individual query.

\begin{proposition}[Pooled-score block selection]
\label{prop:blocks}
Fix the query $\mathbf q$ and its visible keys. Suppose each block
$j\in\mathcal J_i$ contains $m\ge 1$ eligible keys and every token logit
is within $\delta\ge 0$ of its block score, so that
\begin{equation}
\left|\frac{\mathbf q^\top\mathbf k_{jt}}{\sqrt{d_q}}-s_{ij}\right|
\le\delta
\qquad (j\in\mathcal J_i,\ t=1,\ldots,m).
\label{eq:theory-tds-logit}
\end{equation}
Let $\rho_i(\mathbf q)$ be the mass that full attention assigns
to the omitted world keys. The full softmax is normalized over all
visible world and action keys. Then
\begin{equation}
\rho_i(\mathbf q)\le
\min\!\left\{1,\ e^{2\delta}
\frac{\sum_{j\in\mathcal J_i\setminus\mathcal S_i}e^{s_{ij}}}
     {\sum_{j\in\mathcal J_i}e^{s_{ij}}}\right\} .
\label{eq:theory-tds-mass}
\end{equation}
Among subsets of $b_i$ visible world blocks, keeping the $b_i$
largest pooled scores minimizes the bound in \cref{eq:theory-tds-mass}.
\end{proposition}

\begin{proof}
Let $Z_j=\sum_{t=1}^m\exp(\mathbf q^\top\mathbf k_{jt}/\sqrt{d_q})$
be the unnormalized mass of world block $j$. By \cref{eq:theory-tds-logit},
$m e^{s_{ij}-\delta}\le Z_j\le m e^{s_{ij}+\delta}$. Use the upper
bound for the omitted blocks in the numerator and the lower bound for
all visible world blocks in the denominator. The visible action keys add
nonnegative mass to the denominator. This gives the ratio in
\cref{eq:theory-tds-mass} because $m e^\delta/(m e^{-\delta})=e^{2\delta}$.
The omitted probability is also at most one. At a fixed budget $b_i$,
the denominator is independent of the selection. Keeping the highest
scores minimizes the omitted sum and hence the bound.
\end{proof}

The factor $e^{2\delta}$ shows why the accuracy of the pooled scores
matters. The bound is small when those scores track the individual
logits closely and the retained blocks account for most of the pooled
mass. If the numbers $m_j$ of eligible keys differ across blocks, the
same argument uses $m_j e^{s_{ij}}$ as each block's weight. In that
case, block size also affects which subset minimizes the bound.

\paragraph{Attention-output error.}
Let $\mathbf y_{\mathrm{full}}$ and $\mathbf y_{\mathrm{keep}}$ be the
attention outputs of the same query on all visible keys and on the
retained keys, respectively. Both attend to all visible action keys.
When $\rho_i=\rho_i(\mathbf q)>0$, let
$\mathbf y_{\mathrm{drop}}$ be attention normalized over the omitted keys.
The full output is $(1-\rho_i)\mathbf y_{\mathrm{keep}}+
\rho_i\mathbf y_{\mathrm{drop}}$. If each visible value vector has norm
at most $M_V$, both component outputs have norm at most $M_V$ because
they are convex combinations of values. Subtracting
$\mathbf y_{\mathrm{keep}}$ and applying the triangle inequality gives
\begin{equation}
\|\mathbf y_{\mathrm{full}}-\mathbf y_{\mathrm{keep}}\|_2
\le 2M_V\rho_i(\mathbf q) .
\label{eq:theory-tds-attention}
\end{equation}
For $\rho_i=0$ the outputs coincide. Together with Proposition~\ref{prop:blocks},
this bound connects the pooled scores to the error introduced by
restricting fine attention to the retained keys.

\paragraph{Learned coarse correction.}
The coarse term in Eq.~(\ref{eq:sparseattn}) can recover part of the missing
attention output. For one query block and head, write
$E_i=Y_{\mathrm{full},i}-Y_{\mathrm{keep},i}$ for the error of the fine
output and $C_i$ for the coarse output broadcast to the query tokens.
Since $Y_{\mathrm{TDS},i}=Y_{\mathrm{keep},i}+\gamma_i C_i$,
\begin{equation}
\|Y_{\mathrm{full},i}-Y_{\mathrm{TDS},i}\|_F^2
=\|E_i\|_F^2-2\gamma_i\langle E_i,C_i\rangle_F
 +\gamma_i^2\|C_i\|_F^2 .
\label{eq:theory-tds-coarse}
\end{equation}
The correction reduces the local error when
$2\gamma_i\langle E_i,C_i\rangle_F>\gamma_i^2\|C_i\|_F^2$.
Its effect therefore depends on both alignment with the missing output
and the size of the correction. In the OpenWAM configuration,
$\gamma_i$ starts at zero (\cref{sec:backbones}), so the model starts
from the retained-key output and learns how much coarse information to add.

\paragraph{Propagation to the executed actions.}
At one sampler step, start the full and TDS computations from the same
sampler state. Let $h_l$ and $\widetilde h_l$ be their joint world and action
states entering layer $l$, and let $T_l$ and $\widetilde T_l$ be the
corresponding layer maps. Assume $T_l$ is $A_l$-Lipschitz on a region
containing both inputs. The perturbation introduced at layer $l$ is
$\delta_l=\|T_l(\widetilde h_l)-\widetilde T_l(\widetilde h_l)\|$.
The argument in Proposition~\ref{prop:skip} gives the recursion
$\|h_{l+1}-\widetilde h_{l+1}\|\le A_l\|h_l-\widetilde h_l\|+\delta_l$.
Starting from $h_1=\widetilde h_1$ and iterating over $L$ layers yields
\begin{equation}
\|h_{L+1}-\widetilde h_{L+1}\|
\le\sum_{l=1}^{L}\delta_l\prod_{j=l+1}^{L}A_j .
\label{eq:theory-tds-layer-propagation}
\end{equation}
Each $\delta_l$ measures the error of the whole layer. An intermediate
computation with reduced attention and a full FFN separates the attention
perturbation from the FFN bypass. The first perturbation passes through
the rest of the layer, so its contribution to $\delta_l$ depends on the
sensitivity of those operations. A Lipschitz bound for the flow head
then converts the final hidden-state difference into a contribution to
the local flow error $\varepsilon_k$ in \cref{eq:theory-local-defect}.
Proposition~\ref{prop:skip} carries that error through the remaining sampler steps
to the executed actions.

\section{How Dynamic Is DyWAM?}
\label{sec:learn}
\label{sec:dynamics}
This section extends Section~\ref{sec:vis}. It shows how the computation changes along an episode, across tasks
and between consecutive chunks, which tokens and layers DyWAM computes, and
how it compares with the baselines.

\begin{figure}[!htb]
\centering
\includegraphics[width=\linewidth]{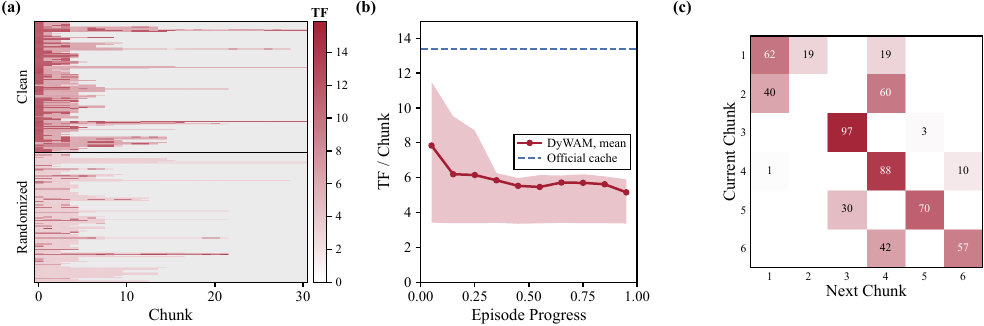}
\caption{\textbf{Computation of DyWAM along the RoboTwin test episodes.}
\textbf{(a)} TF of every chunk, with one row per episode. Gray marks the time
after the episode has ended. \textbf{(b)} Mean TF per chunk of the successful
episodes against their normalized progress. The band shows the interquartile
range and the dashed line the official cache. \textbf{(c)} Probability (\%)
of the allocation of the next chunk given that of the current chunk.
Allocations are numbered by their mean cost. Allocations 1--3 compute the
world branch at the first step only, 4 at every second step, and 5 and 6 at
every computed step.}
\label{fig:appx-dynamics}
\end{figure}

\subsection{How Does the Computation Change along an Episode?}
\label{sec:dyn-episode}
\textbf{DyWAM spends the most computation at the start of an episode.}
\Cref{fig:appx-dynamics}a shows every chunk of the RoboTwin test episodes.
The cost of a chunk ranges from 3.0 to 15.9 TF, and
55\% of the episodes change their allocation at least once.
The first chunk of an episode costs 8.1 TF on average and the
later ones 5.8 TF (\cref{fig:appx-dynamics}b). 47\% of
the first chunks compute the world branch at every computed step, against
14\% of the later ones. A chunk costs 6.12 TF on
average, less than half of the 13.4 TF of the official cache.

\subsection{Does the Computation Depend on the Task?}
\label{sec:dyn-task}
\begin{figure}[!htb]
\centering
\includegraphics[width=\linewidth]{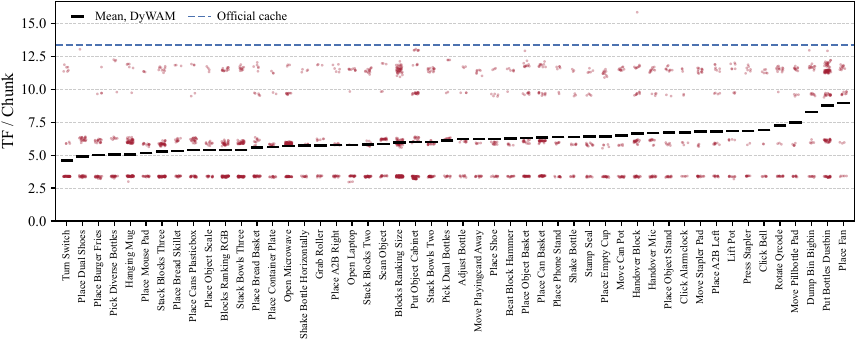}
\caption{\textbf{Cost of every chunk per RoboTwin task.} Dots are chunks and
bars the mean of each task. Tasks are sorted by their mean, and the dashed
line marks the official cache.}
\label{fig:appx-pertask}
\end{figure}

\textbf{Every task uses several allocations, and the mean cost per task varies
by a factor of two.} \Cref{fig:appx-pertask} shows the cost of every chunk of
each of the 50 tasks. The mean cost per task ranges from 4.6 TF
(Turn Switch) to 9.0 TF (Place Fan). The chunk costs form four
levels. The chunks of every task cover at least three of them, and those of
30 tasks cover all four. Most of the variation of the
chunk costs lies within the tasks, so the computation is chosen per chunk and
not per task.

\subsection{How Does the Allocation Switch between Chunks?}
\label{sec:dyn-switch}
\textbf{The allocation is persistent but not fixed.} Consecutive chunks keep
their allocation in 84\% of the cases, and an episode switches
1.1 times on average (\cref{fig:appx-dynamics}c). The two
allocations used most, which compute the world branch at the first step only
and at every second step, are rarely left. The two expensive ones, which
compute it at every computed step, switch to a cheaper one after two to three
chunks on average.

\subsection{Which Tokens Does the FFN Router Keep?}
\label{sec:tokens}
\begin{figure}[!htb]
\centering
\includegraphics[width=\linewidth]{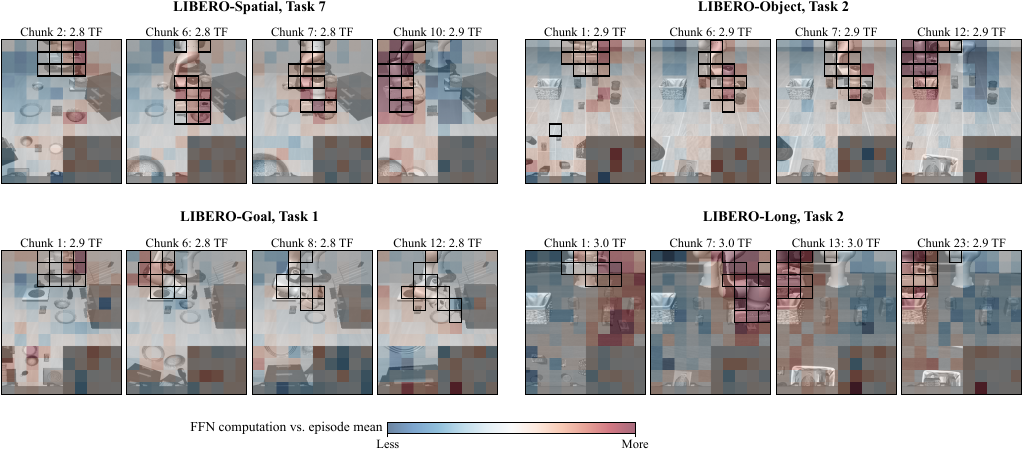}
\caption{\textbf{Token keep maps along four further LIBERO episodes}, one
per suite, drawn as in Figure~\ref{fig:vis}. Red marks the world tokens that the
FFN computes in more layers than the episode average. Boxes mark the cells of
the third-person view that change most before the next chunk.}
\label{fig:tokgrid}
\end{figure}

\begin{figure}[!htb]
\centering
\includegraphics[width=\linewidth]{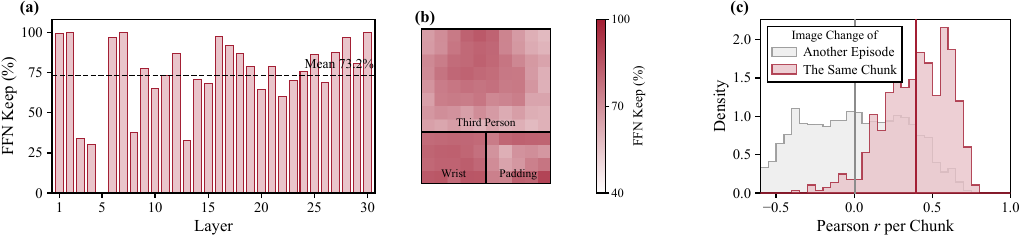}
\caption{\textbf{Statistics of the FFN router on LIBERO.} \textbf{(a)} World
tokens kept in the FFN of each layer. \textbf{(b)} Mean keep map over all
chunks, on the layout of the policy input. \textbf{(c)} Per-chunk correlation
between the keep map and the image change until the next chunk, for the same
chunk (red) and for a random chunk of another episode (gray). Vertical lines
mark the means.}
\label{fig:tokstats}
\end{figure}

\Cref{fig:tokgrid} extends Figure~\ref{fig:vis} to one episode of each suite,
and \cref{fig:tokstats} summarizes the FFN router over 40 replayed LIBERO
episodes. The FFN router keeps 73.3\% of the world tokens on average,
and the share differs from layer to layer (\cref{fig:tokstats}a). Averaged
over all chunks, the keep map follows the layout of the policy input
(\cref{fig:tokstats}b). The FFN router keeps more tokens in the center of the
third-person view than at its edges, and 81.6\% of the wrist view.

What depends on the input is how the keep map of a chunk deviates from the
mean map of its episode. We measure this per chunk as the Pearson correlation
between the deviation and the image change in each token cell of the
third-person view until the next chunk. It averages 0.40 and is
positive in 96\% of the chunks. With the image change of a random
chunk of another episode, it averages 0.00
(\cref{fig:tokstats}c). The FFN router therefore computes more of the world
tokens where the scene is about to change, mostly around the moving arm.

\begin{figure}[!htb]
\centering
\includegraphics[width=\linewidth]{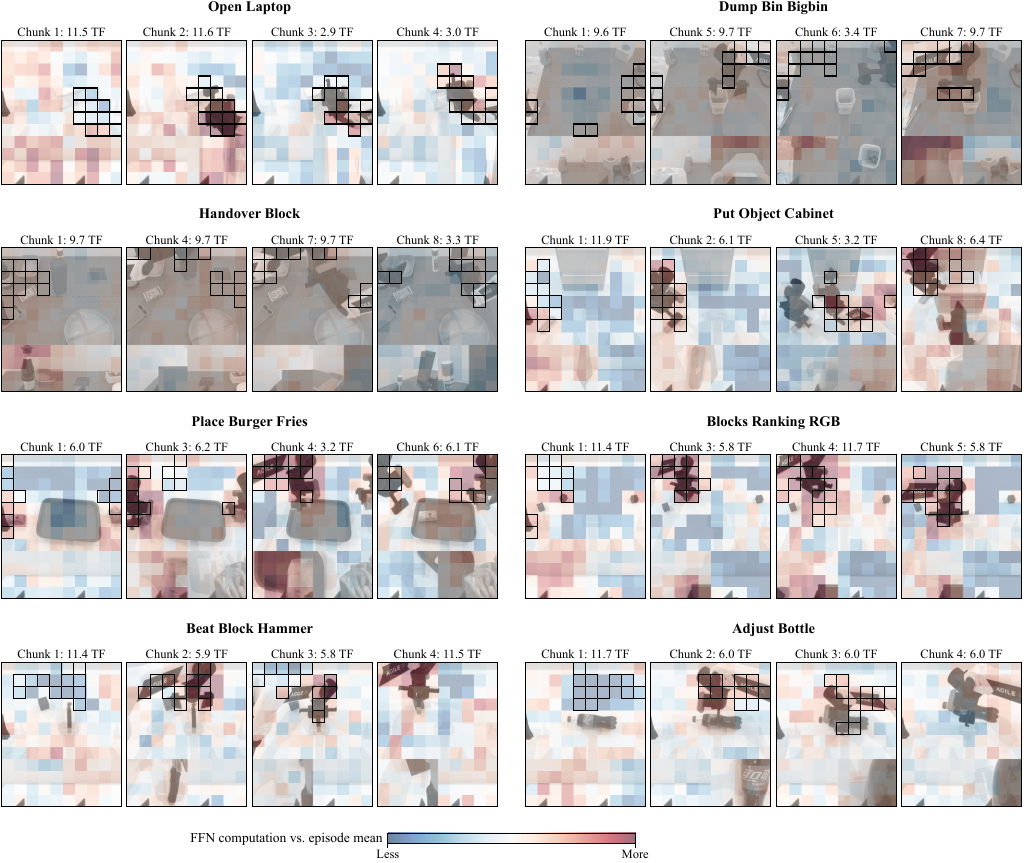}
\caption{\textbf{Token keep maps along eight further RoboTwin episodes},
drawn as in Figure~\ref{fig:vis}. Boxes mark the cells of the head camera that
change most before the next chunk. Titles give the TF of each chunk.}
\label{fig:tokgridrt}
\end{figure}

\textbf{On RoboTwin, the FFN router also computes the tokens that are about to
change.} \Cref{fig:tokgridrt} extends Figure~\ref{fig:vis} to eight further
successful RoboTwin episodes. On the head camera, the correlation averages
0.32 over the nine episodes of Figure~\ref{fig:vis} and \cref{fig:tokgridrt}
and is positive in 92\% of the chunks, against 0.01 with the
image change of another episode. Within one episode, the cost of a chunk
moves between 2.9 and 11.6 TF as the arm reaches, grasps and
places.

\subsection{Where in the Network Is Computation Skipped?}
\label{sec:dyn-layers}
\begin{figure}[!htb]
\centering
\includegraphics[width=\linewidth]{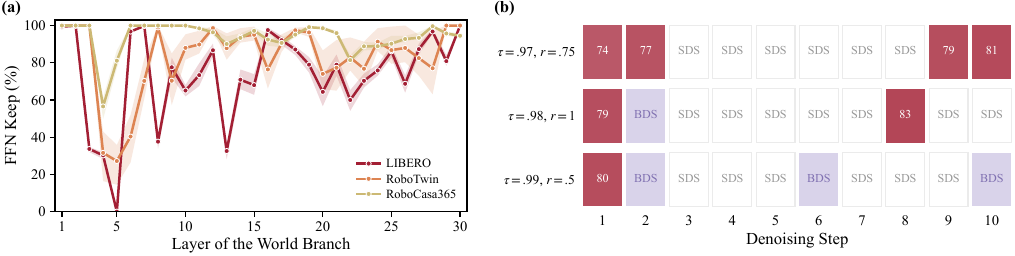}
\caption{\textbf{Where DyWAM computes.} \textbf{(a)} Share of the world
tokens that the FFN router computes in each layer. The band shows the
interquartile range. \textbf{(b)} What the most used allocation of each world mask computes at
each denoising step on RoboTwin. From top to bottom, the world branch is
computed at every computed step, at every second one and at the first one
only. SDS marks a skipped step and BDS a step that
computes only the action branch. The numbers give the share (\%) of world
tokens that the FFN computes under TDS, averaged over the layers.}
\label{fig:appx-layers}
\end{figure}

\Cref{fig:appx-layers} locates the computation of DyWAM inside the
network, from the routing decisions logged in the LIBERO and RoboTwin
episodes of \cref{sec:tokens} and in RoboCasa365 test episodes. The FFN
router does not thin all layers alike (\cref{fig:appx-layers}a). The first
layers keep every world token, a few early layers keep few, and the deeper
layers keep most. On LIBERO, layer 5 passes 0.01\% of the world
tokens on average, while layers 1, 2 and 30 pass nearly all of them. Every
allocation computes the world branch at the first denoising step
(\cref{fig:appx-layers}b). Allocations that compute it at every second or
every computed step compute it again at later steps that SDS keeps. At
the other steps, the action branch runs alone on the cached world keys and
values.

\FloatBarrier
\subsection{Is DyWAM More Dynamic than Other Accelerators?}
\label{sec:dyn-baselines}
\begin{figure}[!htb]
\centering
\includegraphics[width=\linewidth]{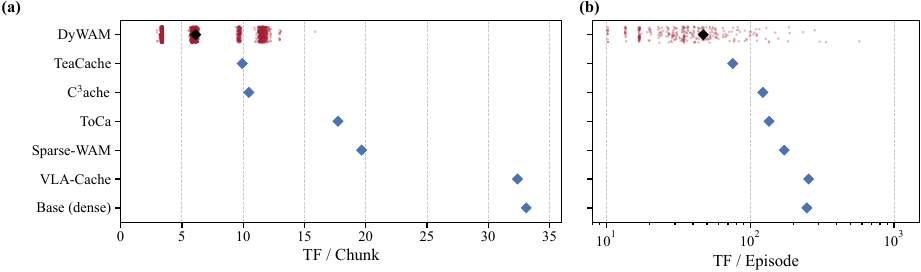}
\caption{\textbf{Cost of DyWAM and the baselines on RoboTwin.} \textbf{(a)}
TF per chunk. \textbf{(b)} TF per episode on a log scale. Dots are chunks or
episodes and diamonds are means.}
\label{fig:appx-spread}
\end{figure}

\textbf{Every baseline spends nearly the same computation on every chunk,
while DyWAM spreads it over a factor of four.} \Cref{fig:appx-spread}
compares the cost of the RoboTwin chunks and episodes of DyWAM with those
of the baselines of \cref{tab:robotwin}. TeaCache computes three of the ten
steps in nearly every chunk. ToCa and Sparse-WAM
compute all ten steps with a fixed share of the tokens. The cost per chunk of
the baselines is therefore set by their configuration and not by the scene.
The chunks of DyWAM range from 3.0 to 15.9 TF,
and 81\% of them are cheaper than a chunk of TeaCache, the
cheapest baseline. Per episode, DyWAM is the cheapest method by a wide
margin.

\section{Closed-Loop Rollouts and Imagined Futures}
\label{sec:rollouts}
This section shows DyWAM in closed loop, alone and next to the baselines,
and the future frames that its world branch imagines.

\subsection{Rollouts on LIBERO and RoboTwin}
\label{sec:roll-bench}
\begin{figure}[!htb]
\centering
\includegraphics[width=\linewidth]{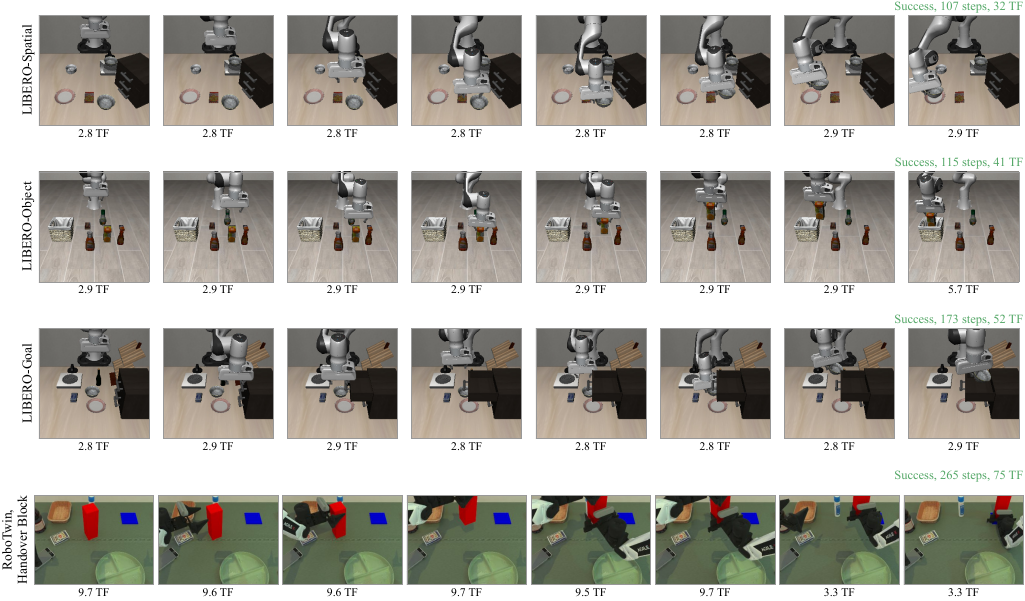}
\caption{\textbf{Episodes of DyWAM on OpenWAM.} Frames are taken at evenly
spaced chunks, with the TF of each chunk below the frame. The top right of
each row gives the outcome, length and TF of the episode.}
\label{fig:appx-roll-dywam}
\end{figure}

\Cref{fig:appx-roll-dywam} follows DyWAM on OpenWAM through successful
test episodes of LIBERO and RoboTwin. On RoboTwin, it switches within the
episode between about 10 TF, when it computes the world branch at every
computed step, and about 3 TF, when it computes the world branch at the
first step only (\cref{sec:dyn-episode}).

\subsection{DyWAM and the Baselines on the Same Episode}
\label{sec:roll-baselines}
\begin{figure}[!htb]
\centering
\includegraphics[width=\linewidth]{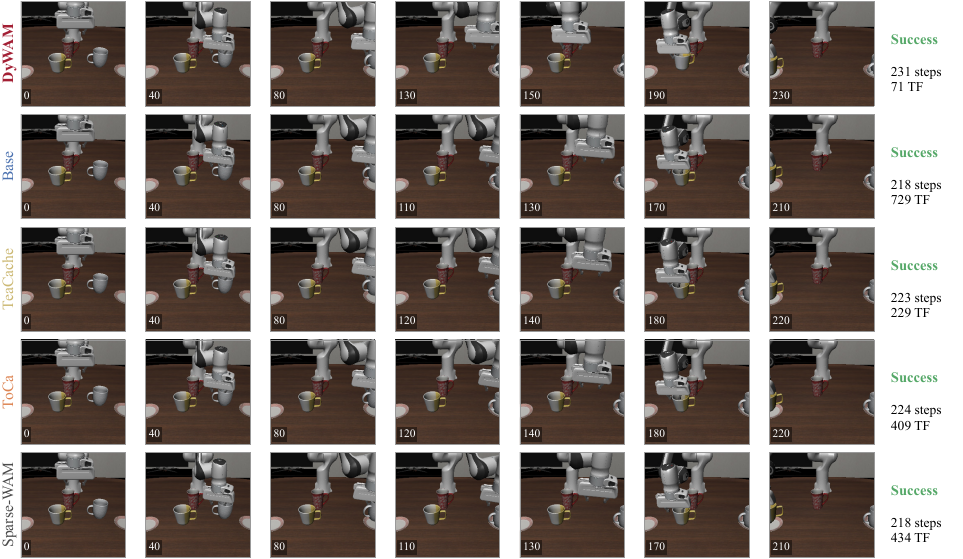}
\caption{\textbf{One LIBERO-Long episode under DyWAM and the baselines.}
Each row shows one method at evenly spaced chunks, with the environment step
on each frame. The right column gives the outcome, length and TF of the
episode.}
\label{fig:appx-roll-libero}
\end{figure}

\begin{figure}[!htb]
\centering
\includegraphics[width=\linewidth]{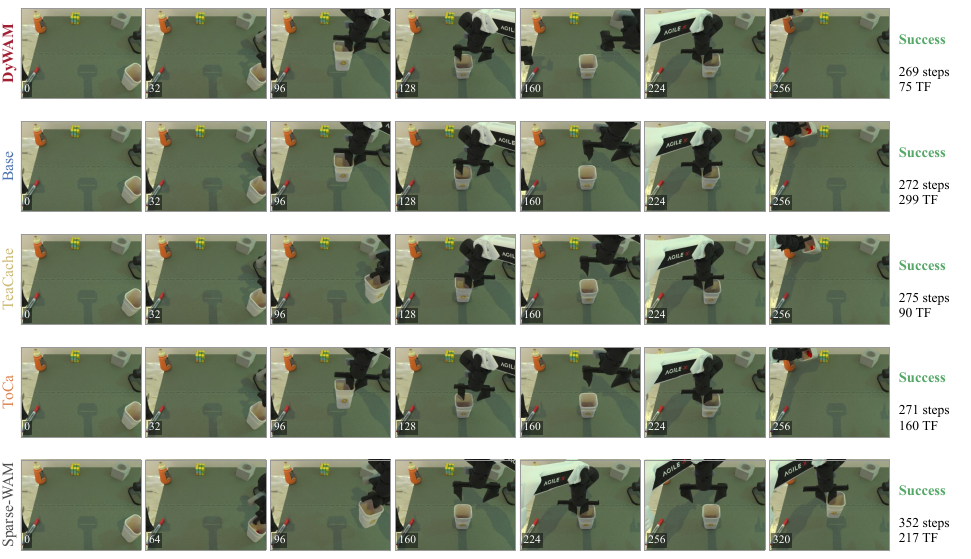}
\caption{\textbf{One RoboTwin episode under DyWAM and the baselines},
drawn as in \cref{fig:appx-roll-libero}.}
\label{fig:appx-roll-robotwin}
\end{figure}

\begin{figure}[!htb]
\centering
\includegraphics[width=\linewidth]{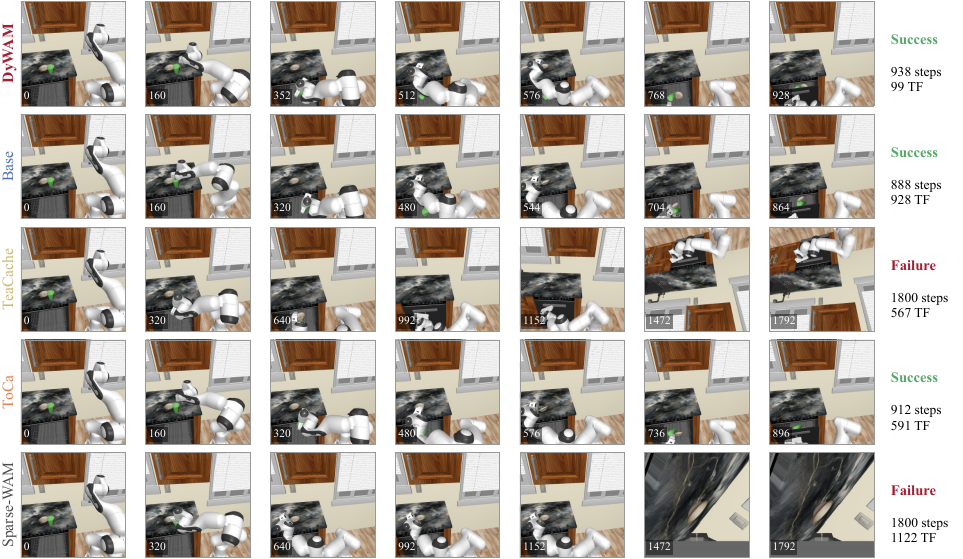}
\caption{\textbf{One RoboCasa365 episode under DyWAM and the baselines},
drawn as in \cref{fig:appx-roll-libero}.}
\label{fig:appx-roll-rc365}
\end{figure}

\Cref{fig:appx-roll-libero,fig:appx-roll-robotwin,fig:appx-roll-rc365} run
DyWAM, the base model and three accelerators from the same initial state,
one episode per benchmark. All five succeed on the LIBERO-Long and the
RoboTwin episode, where DyWAM uses 10$\times$ and
4.0$\times$ less computation than the base model and less than every
accelerator. On the RoboCasa365 episode, DyWAM succeeds with
9.4$\times$ less computation than the base model, while TeaCache and
Sparse-WAM time out. The trajectories drift apart over the episode, so the
frames at the same step differ even when all methods succeed.

\subsection{What Does DyWAM Imagine?}
\label{sec:roll-imagine}
\begin{figure}[!htb]
\centering
\includegraphics[width=\linewidth]{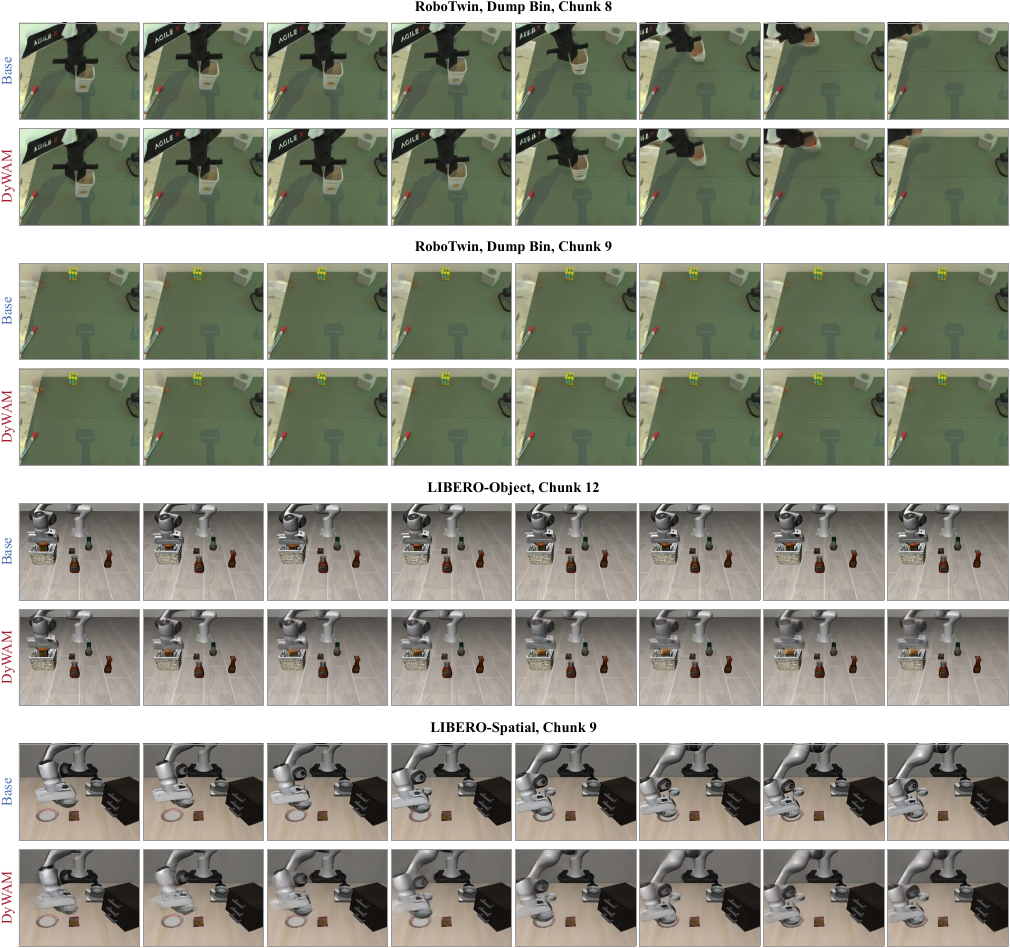}
\caption{\textbf{Futures imagined by the base model and by DyWAM for the
same chunk.} Each pair of rows shows the eight decoded future frames of the
main camera.}
\label{fig:appx-imagine}
\end{figure}

DyWAM skips steps, the world branch and world tokens, and its world branch
still imagines the future. \Cref{fig:appx-imagine} decodes the future frames
of the world branch for the same chunk under the base model and under
DyWAM, from the same observation and initial noise. The futures of DyWAM
match those of the base model in the motion of the arm and of the objects,
also for chunks that DyWAM computes at a tenth of the cost. Over 9 RoboTwin
and 12 LIBERO chunks, the executed actions of the two differ by a median MSE
of $1.2\times10^{-5}$ and $9.4\times10^{-4}$.

\begin{figure}[!htb]
\centering
\includegraphics[width=\linewidth]{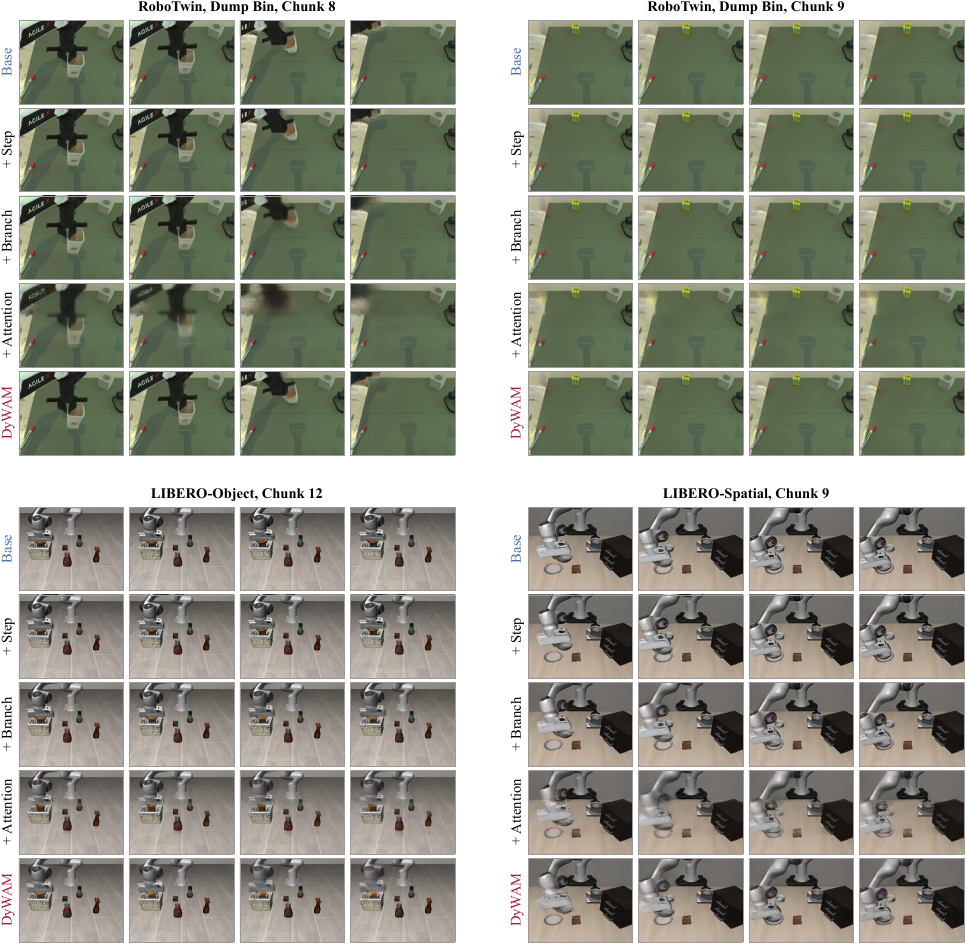}
\caption{\textbf{Futures imagined as the levels are added} on the chunks of
\cref{fig:appx-imagine}. Rows show the base model, step skipping, the world
branch at the first step only, a quarter of the attention blocks, and
DyWAM with its own allocation. Columns show future frames 2, 4, 6 and 8.}
\label{fig:appx-imagine-levels}
\end{figure}

\Cref{fig:appx-imagine-levels} adds the levels one at a time on these chunks.
Skipping steps (13.2 TF) and computing the world branch only at the
first step (3.5 TF) keep the futures of the base model
(33.1 TF). Keeping a quarter of the attention blocks on top blurs the
arm where it moves (RoboTwin, chunk 8). On that chunk, DyWAM keeps full
attention and the world branch at every computed step. On the next chunk,
where the arm has left the view, it keeps 75\% of the blocks and the world
branch of the first step only.

\section{Complete Results}
\label{sec:results}
This section gives the results of Table~\ref{tab:main} in full. FLOPs are
counted as in Table~\ref{tab:main} (\cref{sec:flops}).

\subsection{LIBERO}
\label{sec:res-libero}
\Cref{tab:libero} extends the LIBERO column of Table~\ref{tab:main} for OpenWAM
with the success per suite. DyWAM uses the fewest FLOPs per episode,
3.4$\times$ fewer than TeaCache, the cheapest baseline.

\begin{table}[!htb]
\centering
\footnotesize
\setlength{\tabcolsep}{4pt}
\begin{tabular}{l ccccc c}
\toprule
 & \multicolumn{5}{c}{Success rate (\%)} & \\
\cmidrule(lr){2-6}
Method & Spatial & Object & Goal & Long & Avg & TF / ep. \\
\midrule
Base & {99.2} & {99.2} & {100.0} & {98.6} & {99.25} & 512.4 \\
Official cache~\cite{wang2026openwam} & 99.2 & 99.6 & 99.6 & 98.6 & 99.25 & 204.0 \\
TeaCache~\cite{liu2025teacache} & 99.2 & 99.6 & 99.0 & 98.2 & 99.00 & 154.6 \\
ToCa~\cite{zou2025toca} & 99.0 & 100.0 & 99.4 & 98.6 & 99.25 & 273.5 \\
C$^3$ache~\cite{zhao2026c3ache} & 98.8 & 99.6 & 99.2 & 97.0 & 98.65 & 175.6 \\
Sparse-WAM~\cite{xie2026sparsewam} & 98.4 & 98.0 & 98.0 & 94.8 & 97.30 & 333.0 \\
VLA-Cache~\cite{xu2025vlacache} & 99.0 & 99.4 & 99.8 & 98.0 & 99.05 & 498.9 \\
\rowcolor{gray!12}
DyWAM ($\lambda{=}3$) & 99.4 & 99.8 & 98.6 & 97.6 & 98.85 & 46.1 \\
\bottomrule
\end{tabular}
\caption{\textbf{Success per LIBERO suite with OpenWAM.}}
\label{tab:libero}
\end{table}

\subsection{RoboTwin~2.0}
\label{sec:res-robotwin}
\Cref{tab:robotwin} gives the RoboTwin~2.0 column of Table~\ref{tab:main} with
the reduction of the FLOPs per episode relative to the base. C$^3$ache
computes fewer FLOPs per chunk than the official cache but more per episode,
because its failed episodes run until the step limit and its successful ones
take 8.4 chunks on average, against 6.3 for the official cache.

\begin{table}[!htb]
\centering
\footnotesize
\setlength{\tabcolsep}{5pt}
\begin{tabular}{l ccc}
\toprule
Method & Success (\%) & TF / ep. & Reduction \\
\midrule
Base & 93.98 & 248.0 & 1.0$\times$ \\
Official cache~\cite{wang2026openwam} & 92.31 & 103.3 & 2.4$\times$ \\
TeaCache~\cite{liu2025teacache} & 92.64 & 75.8 & 3.3$\times$ \\
ToCa~\cite{zou2025toca} & 93.98 & 135.4 & 1.8$\times$ \\
C$^3$ache~\cite{zhao2026c3ache} & 77.59 & 122.4 & 2.0$\times$ \\
Sparse-WAM~\cite{xie2026sparsewam} & 87.63 & 172.6 & 1.4$\times$ \\
VLA-Cache~\cite{xu2025vlacache} & 91.97 & 255.0 & 1.0$\times$ \\
\rowcolor{gray!12}
DyWAM ($\lambda{=}1$) & 93.65 & 47.9 & 5.2$\times$ \\
\bottomrule
\end{tabular}
\caption{\textbf{RoboTwin~2.0 with OpenWAM.} Reduction is the FLOPs per
episode of the base divided by those of the method.}
\label{tab:robotwin}
\end{table}

\Cref{tab:robotwin-tasks} splits the successes by task. DyWAM succeeds in
every test episode of 39 of the 50 tasks, and its cost per chunk
varies across tasks (\cref{sec:dyn-task}).

\begin{table}[!htb]
\centering
\scriptsize
\setlength{\tabcolsep}{2.2pt}
\begin{tabular}{@{}l c ccccccc c@{\hspace{1.2em}}l c ccccccc c@{}}
\toprule
Task & $n$ & Base & Cache & Tea & ToCa & SW & VLA & Ours & TF & Task & $n$ & Base & Cache & Tea & ToCa & SW & VLA & Ours & TF \\
\midrule
Adjust Bottle & 6 & 6 & 6 & 6 & 6 & 4 & 6 & 6 & 6.2 & Place Can Basket & 6 & 5 & 5 & 6 & 6 & 6 & 6 & 4 & 6.3 \\
Beat Block Hammer & 6 & 6 & 6 & 6 & 6 & 5 & 6 & 6 & 6.3 & Place Cans Plasticbox & 6 & 6 & 6 & 6 & 6 & 6 & 6 & 6 & 5.4 \\
Blocks Ranking RGB & 6 & 6 & 6 & 6 & 6 & 6 & 6 & 6 & 5.4 & Place Container Plate & 6 & 6 & 5 & 5 & 5 & 5 & 6 & 6 & 5.6 \\
Blocks Ranking Size & 6 & 3 & 3 & 3 & 3 & 4 & 3 & 2 & 6.0 & Place Dual Shoes & 6 & 6 & 6 & 6 & 6 & 4 & 6 & 6 & 4.9 \\
Click Alarmclock & 6 & 6 & 6 & 6 & 6 & 6 & 6 & 6 & 6.7 & Place Empty Cup & 6 & 6 & 6 & 6 & 6 & 6 & 6 & 6 & 6.4 \\
Click Bell & 6 & 6 & 6 & 6 & 6 & 6 & 6 & 6 & 6.9 & Place Fan & 6 & 6 & 6 & 6 & 6 & 6 & 6 & 6 & 9.0 \\
Dump Bin Bigbin & 6 & 6 & 5 & 6 & 6 & 6 & 6 & 6 & 8.3 & Place Mouse Pad & 6 & 6 & 6 & 5 & 6 & 4 & 6 & 6 & 5.2 \\
Grab Roller & 6 & 6 & 6 & 6 & 6 & 6 & 6 & 6 & 5.8 & Place Object Basket & 6 & 4 & 5 & 5 & 5 & 6 & 5 & 5 & 6.3 \\
Handover Block & 6 & 6 & 6 & 6 & 6 & 5 & 5 & 6 & 6.7 & Place Object Scale & 6 & 6 & 6 & 6 & 6 & 5 & 6 & 6 & 5.4 \\
Handover Mic & 6 & 5 & 5 & 6 & 5 & 6 & 5 & 6 & 6.7 & Place Object Stand & 6 & 6 & 6 & 6 & 6 & 5 & 6 & 6 & 6.7 \\
Hanging Mug & 6 & 3 & 2 & 3 & 4 & 0 & 3 & 4 & 5.1 & Place Phone Stand & 6 & 6 & 6 & 6 & 6 & 6 & 6 & 6 & 6.4 \\
Lift Pot & 6 & 6 & 6 & 6 & 6 & 6 & 6 & 6 & 6.8 & Place Shoe & 6 & 6 & 6 & 6 & 6 & 6 & 6 & 6 & 6.3 \\
Move Can Pot & 6 & 6 & 6 & 6 & 6 & 5 & 6 & 6 & 6.5 & Press Stapler & 6 & 6 & 6 & 6 & 6 & 6 & 6 & 6 & 6.9 \\
Move Pillbottle Pad & 6 & 6 & 6 & 6 & 6 & 6 & 6 & 6 & 7.5 & Put Bottles Dustbin & 5 & 5 & 4 & 5 & 4 & 5 & 5 & 4 & 8.8 \\
Move Playingcard Away & 6 & 6 & 6 & 6 & 6 & 6 & 6 & 6 & 6.2 & Put Object Cabinet & 6 & 6 & 4 & 4 & 4 & 4 & 4 & 4 & 6.0 \\
Move Stapler Pad & 6 & 6 & 6 & 6 & 6 & 5 & 6 & 6 & 6.8 & Rotate Qrcode & 6 & 6 & 6 & 6 & 6 & 6 & 6 & 6 & 7.3 \\
Open Laptop & 6 & 6 & 6 & 6 & 6 & 6 & 6 & 6 & 5.8 & Scan Object & 6 & 6 & 6 & 5 & 6 & 4 & 5 & 5 & 5.9 \\
Open Microwave & 6 & 6 & 6 & 5 & 6 & 3 & 6 & 5 & 5.7 & Shake Bottle & 6 & 5 & 5 & 6 & 6 & 6 & 5 & 6 & 6.4 \\
Pick Diverse Bottles & 6 & 4 & 4 & 4 & 4 & 6 & 4 & 5 & 5.1 & Shake Bottle Horizontally & 6 & 6 & 6 & 6 & 6 & 6 & 6 & 6 & 5.7 \\
Pick Dual Bottles & 6 & 6 & 6 & 6 & 6 & 6 & 6 & 6 & 6.1 & Stack Blocks Three & 6 & 6 & 6 & 6 & 6 & 6 & 6 & 6 & 5.3 \\
Place A2B Left & 6 & 6 & 6 & 6 & 6 & 6 & 6 & 6 & 6.8 & Stack Blocks Two & 6 & 6 & 6 & 6 & 6 & 6 & 6 & 6 & 5.8 \\
Place A2B Right & 6 & 6 & 6 & 6 & 6 & 6 & 6 & 6 & 5.8 & Stack Bowls Three & 6 & 5 & 5 & 5 & 5 & 5 & 1 & 6 & 5.4 \\
Place Bread Basket & 6 & 5 & 5 & 5 & 6 & 5 & 5 & 5 & 5.6 & Stack Bowls Two & 6 & 6 & 6 & 6 & 6 & 5 & 6 & 6 & 6.0 \\
Place Bread Skillet & 6 & 6 & 6 & 5 & 6 & 5 & 6 & 6 & 5.3 & Stamp Seal & 6 & 6 & 6 & 6 & 6 & 5 & 6 & 6 & 6.4 \\
Place Burger Fries & 6 & 6 & 6 & 5 & 5 & 5 & 6 & 6 & 5.0 & Turn Switch & 6 & 3 & 3 & 3 & 3 & 3 & 3 & 3 & 4.6 \\
\midrule
\multicolumn{10}{r}{All} & 299 & 281 & 276 & 277 & 281 & 262 & 275 & 280 & 6.1 \\
\bottomrule
\end{tabular}

\caption{\textbf{Successes per RoboTwin task with OpenWAM.} $n$ is the number
of test episodes of a task. Cache is the official cache, Tea is TeaCache, SW
is Sparse-WAM and VLA is VLA-Cache. The last column gives the mean TF per
chunk of DyWAM.}
\label{tab:robotwin-tasks}
\end{table}

\subsection{Other Settings}
\label{sec:res-other}
\Cref{tab:res-other} gives the success of DyWAM per LIBERO suite on
Cosmos Policy and FastWAM-Joint. On both backbones, LIBERO-Object is the
easiest suite. On Cosmos Policy, a LIBERO-Long episode costs 177.1 TF,
about twice an episode of the other suites, since it is longer.

\begin{table}[H]
\centering
\footnotesize
\begin{tabular}{l cccc c c}
\toprule
Backbone & Spatial & Object & Goal & Long & Avg & TF / ep. \\
\midrule
Cosmos Policy & 96.0 & 99.6 & 95.4 & 95.6 & 96.65 & 107.2 \\
FastWAM-Joint & 98.8 & 100.0 & 97.8 & 95.4 & 98.00 & 41.9 \\
\bottomrule
\end{tabular}
\caption{\textbf{Success (\%) of DyWAM per LIBERO suite on Cosmos Policy
and FastWAM-Joint.}}
\label{tab:res-other}
\end{table}

\subsection{Latency}
\label{sec:latency}
At deployment, the LoRA weights are merged, the routers run once per chunk
before the first denoising step, and the text keys and values are computed
once per episode. DyWAM and the base models run in eager PyTorch without
\texttt{torch.compile}, CUDA Graphs or custom kernels, so the speedup comes
from the computation that DyWAM skips. The base is the model without
acceleration, with every denoising step computed. Each setting is measured on A100 GPU at batch size 1. The latency runs from the observation to the
returned actions and includes preprocessing, routing, the VAE encoding of the
camera image and the sampler.

\begin{figure}[!htb]
\centering
\includegraphics[width=0.8\linewidth]{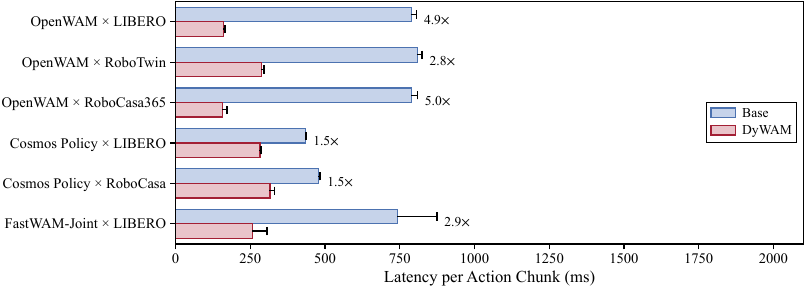}
\caption{\textbf{Latency per action chunk.} Bars show the median and ticks
the 95th percentile of the base model (blue) and DyWAM (red). Labels give
the speedup of the median.}
\label{fig:latency}
\end{figure}

DyWAM lowers the latency per action chunk in every setting
(Table~\ref{tab:latency}, \cref{tab:supp-latency,fig:latency}), by
1.5--5.0$\times$ at the median and by 4.9$\times$ for
OpenWAM on LIBERO.

\begin{table}[!htb]
\centering
\footnotesize
\setlength{\tabcolsep}{4pt}
\begin{tabular}{ll cc cc c}
\toprule
 & & \multicolumn{2}{c}{Base} & \multicolumn{2}{c}{DyWAM} & \\
\cmidrule(lr){3-4}\cmidrule(lr){5-6}
Backbone & Benchmark & p50 & p95 & p50 & p95 & Speedup \\
\midrule
OpenWAM & LIBERO & 788.1 & 806.2 & 159.6 & 165.3 & 4.9$\times$ \\
 & RoboTwin~2.0 & 810.1 & 824.9 & 287.9 & 296.4 & 2.8$\times$ \\
 & RoboCasa365 & 788.2 & 809.0 & 158.0 & 171.2 & 5.0$\times$ \\
\midrule
Cosmos Policy & LIBERO & 433.9 & 435.8 & 282.5 & 286.6 & 1.5$\times$ \\
 & RoboCasa & 479.1 & 482.9 & 315.6 & 331.1 & 1.5$\times$ \\
\midrule
FastWAM-Joint & LIBERO & 743.2 & 874.4 & 258.4 & 306.0 & 2.9$\times$ \\
\bottomrule
\end{tabular}
\caption{\textbf{Latency per action chunk (ms) of the base model and
DyWAM.} The speedup is that of the median.}
\label{tab:supp-latency}
\end{table}

\Cref{tab:latbreak} splits the latency on LIBERO into its components. On
OpenWAM and FastWAM-Joint, the world branch dominates the base model and
shrinks by 7.8$\times$ and 6.0$\times$ under DyWAM,
and the action branch becomes the largest part. On Cosmos Policy, the VAE
encoding of the camera images takes about 100\,ms in both models, which
bounds the speedup there. The routers take 1.5--2.7\,ms per chunk. DyWAM
also lowers the peak memory of OpenWAM from 23.3 to 13.6\,GiB. At batch size 8
on Cosmos Policy, the throughput rises to 3.06 chunks per second
for the base model and 4.74 for DyWAM.

\begin{table}[!htb]
\centering
\footnotesize
\setlength{\tabcolsep}{4pt}
\begin{tabular}{ll ccccccc}
\toprule
Backbone & Model & Preproc. & VAE & Routers & World & Action & Joint & Sampler \\
\midrule
OpenWAM & Base & 1.97 & 8.72 & -- & 462.58 & 321.63 & 39.39 & 0.35 \\
 & DyWAM & 1.86 & 8.92 & 1.79 & 59.10 & 87.80 & 4.50 & 0.37 \\
\midrule
Cosmos Policy & Base & 15.35 & 103.21 & -- & -- & -- & 305.58 & 2.06 \\
 & DyWAM & 12.49 & 100.89 & 2.73 & -- & -- & 147.42 & 1.83 \\
\midrule
FastWAM-Joint & Base & 0.12 & 7.73 & -- & 442.75 & 294.15 & 77.88 & 0.68 \\
 & DyWAM & 0.14 & 7.78 & 1.48 & 73.50 & 164.05 & 7.99 & 0.66 \\
\bottomrule
\end{tabular}
\caption{\textbf{Latency by component on LIBERO} (median ms per chunk).
World and Action are the forwards of the two branches. Joint is the shared
attention of OpenWAM and FastWAM-Joint and the single DiT of Cosmos Policy.}
\label{tab:latbreak}
\end{table}

\section{Further Analyses}
\label{sec:ablations}
This section extends Section~\ref{sec:ablation}: the full ablation on LIBERO, the
levels on the other WAMs, the token budget and the compute price.

\subsection{Full Ablation Results}
\label{sec:ablfull}
\Cref{tab:ablfull} repeats the ablations of Table~\ref{tab:ablation} on 200
LIBERO test episodes and adds the share of world tokens that the FFN
computes in each setting.

\begin{table}[!htb]
\centering
\footnotesize
\setlength{\tabcolsep}{4pt}
\begin{tabular}{l cc}
\toprule
Setting & Succ. & Keep (\%) \\
\midrule
\rowcolor{gray!12}
DyWAM ($\lambda{=}3$) & 199 & 73.3 \\
\midrule
\multicolumn{3}{l}{\emph{(a) Levels disabled at inference}} \\
\quad w/o SDS & 198 & 73.5 \\
\quad w/o BDS & 195 & 73.8 \\
\quad w/o TDS & 194 & 100 \\
\quad all disabled & 196 & 100 \\
\midrule
\multicolumn{3}{l}{\emph{(b) Token selection, 64\% kept}} \\
\quad learned FFN router & 194 & 64.2 \\
\quad random & 183 & 64.2 \\
\quad fixed positions & 186 & 64.2 \\
\quad layer skip & 156 & 63.3 \\
\midrule
\multicolumn{3}{l}{\emph{(c) Training}} \\
\quad w/o LoRA & 194 & 64.5 \\
\quad staged & 194 & 77.1 \\
\bottomrule
\end{tabular}
\caption{\textbf{Full ablation results on LIBERO.} Succ.\ counts the
successes out of 200 episodes, and Keep is the share of world tokens computed
by the FFN.}
\label{tab:ablfull}
\end{table}

\subsection{Levels on the Other WAMs}
\label{sec:ablx}
\textbf{On the other WAMs, the step and branch levels also save computation.}
\Cref{tab:ablx} repeats the level ablations of Table~\ref{tab:ablation}a with
the deployed models of Table~\ref{tab:main}. One level computes in full at
inference, and the routers choose as deployed. Computing one level in full changes success by less than one point, while the
FLOPs per chunk rise by up to 2.2$\times$ without SDS and by
4.1$\times$ without BDS on FastWAM-Joint.

\begin{table}[!htb]
\centering
\footnotesize
\setlength{\tabcolsep}{5pt}
\begin{tabular}{ll cccc}
\toprule
Backbone & Benchmark & DyWAM & w/o SDS & w/o BDS & w/o TDS \\
\midrule
Cosmos Policy & RoboCasa & 12.24 & 27.44 & 16.59 & 12.48 \\
FastWAM-Joint & LIBERO & 2.68 & 3.33 & 10.99 & 3.22 \\
\bottomrule
\end{tabular}
\caption{\textbf{TF per chunk with one level disabled at inference on the
other WAMs.} A disabled level computes in full.}
\label{tab:ablx}
\end{table}

\subsection{Token Budget}
\label{sec:budget}
\Cref{tab:budget} gives the reduced budgets of Figure~\ref{fig:budget} on
LIBERO with their FLOPs. Under the most used allocation, $k$ of the 360 world
tokens of each layer pass through the FFN, chosen by the learned FFN router
or at random. At equal $k$, the cost per chunk is nearly the same. As fewer tokens are kept, random selection fails more
often, and its failed episodes run longer, so it ends up more expensive per
episode.

\begin{table}[!htb]
\centering
\footnotesize
\setlength{\tabcolsep}{4pt}
\begin{tabular}{ccc cc}
\toprule
$k$ & Keep (\%) & TF / chunk & learned FFN router & random \\
\midrule
231 & 64.2 & 2.70 & 97.0\,(46.6) & 91.5\,(58.9) \\
198 & 55.0 & 2.53 & 96.5\,(47.0) & 55.0\,(98.0) \\
162 & 45.0 & 2.34 & 78.0\,(65.5) & 1.5\,(145.2) \\
\bottomrule
\end{tabular}
\caption{\textbf{Token budget on LIBERO.} Entries give the success (\%) and,
in parentheses, the TF per episode.}
\label{tab:budget}
\end{table}

\textbf{On FastWAM-Joint, the learned FFN router also matters more as fewer
tokens are kept.} \Cref{tab:budgetfw} repeats the budget curve on FastWAM-Joint. The
gap of random
selection to the learned FFN router grows from 4.65 points at 55\% to
25.45 points at 45\%.

\begin{table}[!htb]
\centering
\footnotesize
\setlength{\tabcolsep}{5pt}
\begin{tabular}{c cc}
\toprule
Keep (\%) & learned FFN router & random \\
\midrule
55 & 96.25 (42.1) & 91.60 (46.7) \\
45 & 92.55 (44.3) & 67.10 (67.1) \\
\bottomrule
\end{tabular}
\caption{\textbf{Token budget on FastWAM-Joint (LIBERO)}, given as in
\cref{tab:budget}.}
\label{tab:budgetfw}
\end{table}

\subsection{Compute Price}
\label{sec:lamsweep}
\Cref{tab:lamsweep} lists every $\lambda$ that we trained for OpenWAM on
LIBERO, the data of Figure~\ref{fig:lambda}. A larger $\lambda$ makes each chunk
cheaper, but below some cost the failed episodes run until the time limit and
the cost per episode rises again. $\lambda=3$ has both the highest success
and the lowest FLOPs per episode. \Cref{sec:lambda} gives the rule that
selects $\lambda$ for Table~\ref{tab:main}.

\begin{table}[H]
\centering
\footnotesize
\setlength{\tabcolsep}{4pt}
\begin{tabular}{cccccc}
\toprule
$\lambda$ & SR & TF/ep. & TF/chunk & Chunks & FFN keep \\
\midrule
0 & 97.5 & 113.0 & 6.82 & 16.5 & 96.7 \\
1 & 98.5 & 86.2 & 5.39 & 15.8 & 87.2 \\
\rowcolor{gray!12}
3 & 99.5 & 45.1 & 2.89 & 15.3 & 73.3 \\
6 & 96.0 & 47.5 & 2.72 & 17.2 & 62.0 \\
10 & 93.5 & 47.9 & 2.46 & 19.1 & 49.3 \\
30 & 28.5 & 102.1 & 1.99 & 50.9 & 22.2 \\
\bottomrule
\end{tabular}
\caption{\textbf{Compute price on LIBERO with OpenWAM.} Chunks is the number of
chunks per episode, and FFN keep is the share (\%) of world tokens computed
by the FFN.}
\label{tab:lamsweep}
\end{table}

\begin{figure}[!htb]
\centering
\includegraphics[width=\linewidth]{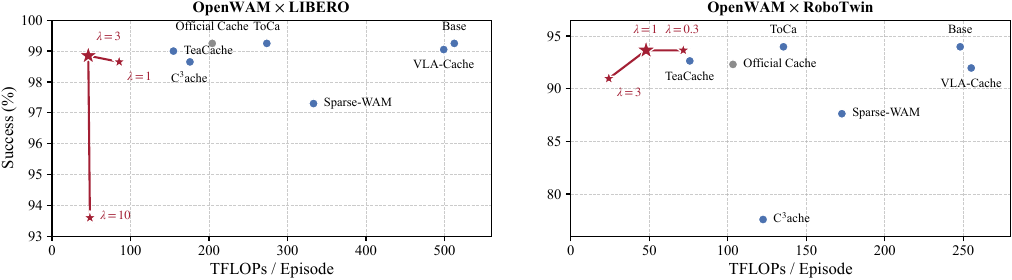}
\caption{\textbf{Success against FLOPs per episode of DyWAM for several
$\lambda$} on the test episodes of OpenWAM. The large star marks the $\lambda$
of Table~\ref{tab:main}, and the dots mark the methods of
Table~\ref{tab:main}.}
\label{fig:appx-lamtest}
\end{figure}

\textbf{On the test episodes, $\lambda$ trades success against FLOPs per
episode in the same way.} \Cref{fig:appx-lamtest} trains DyWAM with
further $\lambda$ for OpenWAM on LIBERO and RoboTwin and runs them on the test
episodes of Table~\ref{tab:main}. On LIBERO, $\lambda=1$ reaches
98.65\% at 85.4 TF per episode. $\lambda=10$ lowers the
FLOPs per chunk from 2.89 to 2.46 TF but reaches
only 93.60\% at 48.2 TF per episode, so $\lambda=3$
remains the cheapest. On RoboTwin, $\lambda=0.3$ succeeds as often as
$\lambda=1$ at 71.6 TF per episode, and $\lambda=3$ halves the
FLOPs per episode of $\lambda=1$ to 24.2 TF at 90.97\%
success.

\section{Method and Implementation Details}
\label{sec:impl}
This section complements Section~\ref{sec:setup} and Section~\ref{sec:method}: the
backbones and allocations, training, FLOPs, evaluation, the selection of
$\lambda$ and the baselines.

\subsection{Backbones and Allocations}
\label{sec:backbones}
\Cref{tab:backbones} summarizes the three backbones of Table~\ref{tab:main}.
Each keeps its released checkpoint, sampler, action horizon and evaluation
client. DyWAM adds the four routers and rank-16 LoRA
adapters~\cite{hu2022lora}, which are merged into the weights for
deployment.

\begin{table}[!htb]
\centering
\small
\begin{tabular}{@{}>{\raggedright}p{2.3cm}>{\raggedright}p{4.0cm}>{\raggedright}p{4.4cm}>{\raggedright\arraybackslash}p{4.0cm}@{}}
\toprule
 & OpenWAM~\cite{wang2026openwam} & Cosmos Policy~\cite{kim2026cosmospolicy} & FastWAM-Joint~\cite{yuan2026fastwam} \\
\midrule
Benchmarks & LIBERO, RoboTwin~2.0, RoboCasa365 & LIBERO, RoboCasa (24 tasks) & LIBERO \\
Denoising steps & 10 (flow matching) & 5 (EDM-style sampler) & 10 (flow matching) \\
World branch & 360 world tokens & visual latent frames & video expert, 294 tokens \\
Action branch & 32 action tokens & action, proprioception and value frames & action expert, 32 tokens \\
Router input & 234-d & 233-d & same construction \\
\bottomrule
\end{tabular}
\caption{\textbf{Backbones of Table~\ref{tab:main}.}}
\label{tab:backbones}
\end{table}

\paragraph{Allocations.}
An allocation $\xi=(\tau,\mathbf{b},r)$ (Section~\ref{sec:training}) consists of
the threshold $\tau$ of SDS, the world mask $\mathbf{b}$ of BDS and the
attention ratio $r$ of TDS. The step router chooses
$\tau\in\{.99,.98,.97,.95\}$, and each threshold also caps the number $S$ of
consecutive skipped steps, at 3, 5, 6 and 8. The world mask computes the
world branch at every computed step, at every second one or at the first one
only, and $r\in\{1,.75,.5,.25\}$. This gives 48 allocations.

\paragraph{Routers and LoRA.}
The step, branch and attention routers read the same input $\phi(o_t)$, which
concatenates an RGB thumbnail of the camera image, the proprioceptive state
and a hashed bag of instruction words. They are two MLPs with one hidden
layer. The first outputs the 12 logits of the joint choice
$(\tau,\mathbf{b})$, so its softmax is the product
$R_{\mathrm{Step}}(\tau\mid o_t)\,R_{\mathrm{Branch}}(\mathbf{b}\mid\tau,o_t)$ of
Eq.~(\ref{eq:alloc}), and the step and branch routers share its weights. The
second is the attention router. It outputs $12{\times}4$ logits, of which the
four of the chosen $(\tau,\mathbf{b})$ give $R^{\mathrm{Attn}}_{\mathrm{Token}}(r\mid\tau,\mathbf{b},o_t)$.
The three routers run once per chunk and together cost 135,168
FLOPs. OpenWAM generates 32 actions per chunk and executes the first
$n=10$, which $\mathcal{L}$ (Eq.~(\ref{eq:chunkloss})) compares with the
demonstration. The FFN router has one small MLP $g_l$ per layer. In sparse
world attention (Eq.~(\ref{eq:sparseattn})), the world tokens of OpenWAM form 12
blocks of 30 tokens. Each query block keeps the top $\lceil r n_i\rceil$ of
the $n_i$ key blocks that the attention mask of the backbone lets it see and
always attends to all action tokens. The coarse term attends from the pooled
query to the pooled keys and values of the visible blocks and is scaled by a
learned per-head scale
$\gamma_i=\tanh(\mathbf{w}_h^{\top}\bar{\mathbf{q}}_i/\sqrt{d}+b_h)$, with
$\mathbf{w}_h$ and $b_h$ initialized to zero so that training starts from the
selected blocks alone. Besides summarizing the skipped blocks, the coarse term
lets the block scores be trained despite the discrete top-$k$. LoRA covers
the attention projections and the FFN of every block in both branches.

\paragraph{Cosmos Policy.}
Cosmos Policy~\cite{kim2026cosmospolicy} fine-tunes a latent video diffusion
model to denoise the camera images, actions, proprioception and values of a
chunk as latent frames of one video. Its world branch consists of the visual
latent frames and its action branch of the others. With five denoising
steps. The router input combines a thumbnail of the two cameras, the proprioception and the hashed
instruction. LoRA covers the attention projections and the MLPs.

\paragraph{FastWAM-Joint.}
FastWAM-Joint~\cite{yuan2026fastwam} pairs a video expert with an action
expert of the same depth in one joint attention, in which the video tokens do
not attend to the action tokens. We use its public LIBERO checkpoint. The
world branch is the video expert, with 294 tokens for three latent frames of
the two camera views, and the action branch is the action expert, with 32
action tokens. When the world branch is skipped (BDS), the action expert
attends to the cached keys and values of the video tokens in every layer.
DyWAM uses the recipe of OpenWAM without changes, with sparse world
attention on blocks of 14 tokens.

\Cref{alg:infer} summarizes how DyWAM generates one chunk at inference,
with the LoRA merged and the text keys and values computed once per
episode.

\begin{algorithm}[!htb]
\caption{DyWAM inference for one action chunk}
\label{alg:infer}
\begin{algorithmic}[1]
\small
\REQUIRE observation $o_t$, routers, merged weights, text keys and values
\STATE $\xi=(\tau,\mathbf{b},r)\gets\arg\max_{\xi}\,p_\psi(\xi\mid o_t)$
  \COMMENT{step, branch and attention routers, once per chunk}
\STATE draw $\mathbf{z}_1$ and $\mathbf{a}_1$ from the noise distribution
\FOR{$k=1,\dots,K$}
  \IF{$\delta_k>\tau$ and fewer than $S$ steps skipped in a row}
    \STATE $(\mathbf{v}^w_k,\mathbf{v}^a_k)\gets(\mathbf{v}^w_{k-1},\mathbf{v}^a_{k-1})$
      \COMMENT{SDS: skip the step}
  \ELSIF{$b_k=1$}
    \STATE $\mathbf{v}^a_k\gets f^a_\theta(\mathbf{a}_k,k;\mathbf{K}^w,\mathbf{V}^w,o_t)$,
      $\ \mathbf{v}^w_k\gets\mathbf{v}^w_{k-1}$
      \COMMENT{BDS: action branch only}
  \ELSE
    \STATE compute the world branch with sparse world attention at ratio $r$
      and, in each layer $l$, the FFN only on the tokens with $g_l(\mathbf{x}_i)>0$
      \COMMENT{TDS}
    \STATE cache $\mathbf{K}^w,\mathbf{V}^w$ of every layer, compute the action
      branch and obtain $(\mathbf{v}^w_k,\mathbf{v}^a_k)$
  \ENDIF
  \STATE $\mathbf{z}_{k+1}\gets\mathbf{z}_k+\Delta_k\mathbf{v}^w_k$,
    $\ \mathbf{a}_{k+1}\gets\mathbf{a}_k+\Delta_k\mathbf{v}^a_k$
\ENDFOR
\STATE execute the first $n$ actions of $\mathbf{a}_{K+1}$
\end{algorithmic}
\end{algorithm}

Here $\delta_k$ is the cosine similarity of the two most recently computed
world flows (Eq.~(\ref{eq:reuse})), so the first two steps are always
computed.

\subsection{Training}
\label{sec:train}
All settings use AdamW with weight decay 0.01, learning rate $10^{-4}$ for
LoRA, FFN-router and sparse-attention parameters and a constant
$2{\times}10^{-4}$ for the step, branch and attention routers, gradient
clipping at norm 1, a global batch of 4 windows, rank-16 LoRA and exploration
$\epsilon=0.2$ (\cref{sec:theory-router-gradient}). Apart from these three routers, the learning rate rises
linearly over 32 updates and then decays with a cosine schedule.
\Cref{tab:train} gives the number of updates of each setting. Every setting
trains on one GPU and deploys its final checkpoint.

OpenWAM trains on 96 windows of the training demonstrations and
holds out 32 further windows for the analyses of \cref{sec:p05}. The
normalizers $D_{\mathrm{norm}}$ and $C_{\mathrm{norm}}$ of
Eq.~(\ref{eq:chunkloss}) and the reference losses of
\cref{sec:theory-router-gradient} are computed once before training on the
training windows. The normalizer $\mathcal{L}_{\mathrm{norm}}$
(Section~\ref{sec:training}) is the mean flow-matching loss of the pre-trained
model on four of them.

\paragraph{Router Gradient.}
The step, branch and attention routers are trained with the grouped estimator
of \cref{sec:theory-router-gradient}. For a sampled threshold and world
mask, it evaluates all four attention ratios on the same window and gives
the same expected gradient as Eq.~(\ref{eq:router}).

\paragraph{Noise Levels.}
The flow-matching loss draws the noise levels of the world and action
branches independently. The action branch thus also learns from world keys
and values at another noise level, like those that BDS caches at an
earlier step.

\paragraph{FFN Router and Sparse Attention.}
The token mask $m_{l,i}=\mathds{1}[g_l(\mathbf{x}_i)>0]$ is used in the forward pass and
the gradient of $\sigma(g_l(\mathbf{x}_i))$ in the backward pass. The inputs of
the FFN router are detached, so token routing does not change the gradients of the backbone.
The block selection of sparse attention is not differentiable. Its scores are
trained through the coarse term, which uses them inside a softmax. The
learned scales $\gamma_i$ receive only the flow-matching loss.

\begin{table}[!htb]
\centering
\footnotesize
\setlength{\tabcolsep}{4pt}
\begin{tabular}{ll ccc}
\toprule
Backbone & Benchmark & $\lambda$ & Updates & GPU h \\
\midrule
\multirow{3}{*}{OpenWAM} & LIBERO & 3  & 128   & 1.4 \\
 & RoboTwin & 1  & 128   & 0.5 \\
 & RoboCasa365 & 1  & 1,024 & 5.0 \\
\midrule
FastWAM-Joint & LIBERO & 3  & 128   & 0.2 \\
\bottomrule
\end{tabular}
\caption{\textbf{Training runs of DyWAM.}}
\label{tab:train}
\end{table}

\begin{figure}[!htb]
\centering
\includegraphics[width=\linewidth]{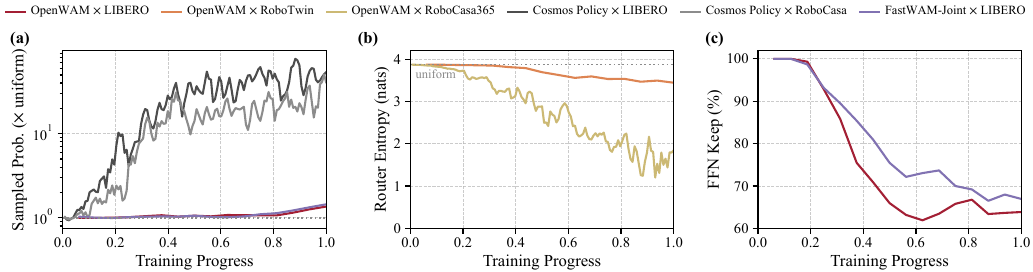}
\caption{\textbf{Training of DyWAM} against the fraction of the updates.
\textbf{(a)} Mean router probability of the sampled allocations relative to a
uniform router. \textbf{(b)} Router entropy. The dotted line marks a uniform
router over the 48 allocations. \textbf{(c)} World tokens kept by the FFN
router. Each panel shows the settings whose training logs record its
quantity.}
\label{fig:appx-training}
\end{figure}

\Cref{fig:appx-training} shows how the routers and the FFN router evolve
during training. The routers start from a uniform distribution over the
allocations and concentrate as training proceeds. For Cosmos Policy, the
probability of the sampled allocations rises to about 70 times that of a
uniform router, and for OpenWAM on RoboCasa365 the router entropy falls from
$\ln 48$ to below 2 nats. The FFN router starts
by keeping every world token and settles at 64--67\% on the training windows
of OpenWAM and FastWAM-Joint after about half of the updates.

\subsection{FLOPs Accounting}
\label{sec:flops}
FLOPs count the matrix multiplications that are executed, at 2 FLOPs per
multiply-accumulate: the linear layers and the attention products
($QK^\top$ and $AV$) of both branches, the four routers and the block
scores of the sparse attention. Skipped steps, branches and tokens are not
executed and not counted. The VAE, the text and vision-language encoders and
non-matrix operations are excluded for every model. Per chunk is the cost of
generating one chunk, and per episode sums all chunks of an episode, including
those of failed episodes. The base model and DyWAM of a backbone follow the
same accounting, so FLOPs are comparable within a backbone.

The cross-attention keys and values of the instruction depend only on the
text. DyWAM computes them once per episode, and every method is charged
the same way.

\Cref{tab:flopsbreak} splits one full denoising step of each backbone by
branch and by operator. Joint attention is charged to the branch of the
query token. On OpenWAM and FastWAM-Joint, the world branch takes nearly all
of the computation, which is why BDS and TDS save most there. On Cosmos
Policy, the visual latent frames of the world take 44\% and the
other non-visual latent frames as much again. BDS and TDS act on the
world frames only, while SDS saves on the whole network.

\begin{table}[H]
\centering
\footnotesize
\begin{tabular}{l cc ccc cc}
\toprule
 & & & \multicolumn{3}{c}{Share by branch (\%)} & \multicolumn{2}{c}{Share by operator (\%)} \\
\cmidrule(lr){4-6}\cmidrule(lr){7-8}
Backbone & Layers & TF / step & World & Action & Other & Attention & FFN \\
\midrule
OpenWAM & 30 & 3.31 & 98.1 & 1.9 & 0.0 & 42.0 & 58.0 \\
Cosmos Policy & 28 & 6.85 & 43.6 & 10.9 & 45.5 & 51.6 & 48.4 \\
FastWAM-Joint & 30 & 2.90 & 94.7 & 3.7 & 1.6 & 45.0 & 55.0 \\
\bottomrule
\end{tabular}
\caption{\textbf{FLOPs of one full denoising step on LIBERO.} Other covers
the remaining latent frames of Cosmos Policy and the layers outside the
transformer blocks of FastWAM-Joint. Attention includes its projections.}
\label{tab:flopsbreak}
\end{table}

\subsection{Evaluation Protocols}
\label{sec:protocols}
Every setting uses the official evaluation client of its benchmark and the
released checkpoint of its backbone (\cref{tab:protocols}), and the base
model and DyWAM of a setting run on the same episodes, paired by initial
state and seed. LIBERO validation
episodes start from the initial states of the first three test
trials and use another policy seed. OpenWAM on RoboTwin uses unseen
instructions. One of its 300
test episodes fails to initialize in the simulator and is removed for every
method.

\begin{table}[!htb]
\centering
\small
\begin{tabular}{@{}ll >{\raggedright}p{5.0cm} >{\raggedright\arraybackslash}p{4.5cm}@{}}
\toprule
Backbone & Benchmark & Test episodes & Validation episodes \\
\midrule
OpenWAM & LIBERO & 4 suites $\times$ 10 tasks $\times$ 50 initial states, seed 42 (2,000) & 4 suites $\times$ 10 tasks $\times$ initial states 0--2, seed 7 (120) \\
 & RoboTwin~2.0 & 50 tasks $\times$ 2 modes $\times$ episodes 0--2 (299) & episode 3 (100) \\
 & RoboCasa365 & 50 tasks $\times$ trials 0--9 (500) & trials 10--11 (100) \\
\midrule
Cosmos Policy & LIBERO & as for OpenWAM (2,000) & as for OpenWAM (120) \\
 & RoboCasa & 24 tasks $\times$ 25 trials, seed 195 (600) & 24 tasks $\times$ 4 trials, seed 196 (96) \\
\midrule
FastWAM-Joint & LIBERO & as for OpenWAM (2,000) & as for OpenWAM (120) \\
\bottomrule
\end{tabular}
\caption{\textbf{Evaluation episodes.} Episode counts are in parentheses.}
\label{tab:protocols}
\end{table}

\subsection{Selection of \texorpdfstring{$\lambda$}{lambda}}
\label{sec:lambda}
Each setting selects $\lambda$ from $\{10,3,1\}$ (OpenWAM on RoboCasa365:
$\{3,1,0.3\}$). It runs the base model and every $\lambda$ on the same
validation episodes, and selects the cheapest $\lambda$ (FLOPs per episode)
whose success is at most 3 points below the base. If none qualifies, it
selects the $\lambda$ with the most successes, and ties go to fewer FLOPs. Only the
selected $\lambda$ is run on the test episodes.

\subsection{Baselines}
\label{sec:baselines}
All baselines run on the same checkpoints and samplers as DyWAM. Baselines with a tunable knob select it on the validation episodes
with the rule of \cref{sec:lambda}.

\paragraph{Official Cache.}
The released deployment of OpenWAM skips a denoising step and reuses the
previous flows when the cosine similarity of consecutive world flows exceeds
$\tau=0.99$, with at most three consecutive skipped steps. The base
model computes all ten steps with the same code.

\paragraph{TeaCache.}
TeaCache~\cite{liu2025teacache} accumulates a rescaled change of the
timestep-modulated input between steps and reuses the residual of the whole
transformer while the accumulated change stays below a threshold, which is
0.2 on OpenWAM and FastWAM-Joint.

\paragraph{ToCa.}
ToCa~\cite{zou2025toca} caches the features of each layer and recomputes a
fraction $R$ of the tokens, chosen by their attention and cache scores, with
a full refresh every $N$ steps. We set $R=0.3$
and select $N$, which gives $N=4$ on OpenWAM and FastWAM-Joint.

\paragraph{C$^3$ache.}
C$^3$ache~\cite{zhao2026c3ache} reuses computation across chunks. We use the
configuration that \cite{xie2026sparsewam} give for a joint WAM with ten
denoising steps. Full chunks and cache-reuse chunks alternate. At the first
five of the ten steps, a reuse chunk adds the transformer residuals that the
preceding full chunk stored at the same step instead of running the
transformer. On OpenWAM, it runs on top of the official cache.

\paragraph{Sparse-WAM.}
Sparse-WAM~\cite{xie2026sparsewam} selects the informative world tokens with
a training-free rule and computes the FFN only for them, at all denoising
steps. On OpenWAM it keeps 59\% of the world tokens. On FastWAM-Joint
we use its configuration for joint WAMs.

\paragraph{VLA-Cache.}
VLA-Cache~\cite{xu2025vlacache} reuses the keys and values of observation
tokens that stay static between consecutive control steps, except the most
task-relevant ones, from a set of layers. We use the configuration released by its
authors. In a WAM, only the observation frame is eligible for reuse.

\paragraph{Fast-WAM Action-Only.}
This is the released Fast-WAM checkpoint that acts without imagining the
future~\cite{yuan2026fastwam}, run without acceleration with the official
LIBERO client.

\section{Extended Related Work}
\label{sec:related-ext}
This section extends Section~\ref{sec:related}. \Cref{tab:taxonomy} places the
accelerators that the main paper discusses along the three levels of
DyWAM and two properties: whether the decision is learned, and whether it
depends on the input.

\begin{table}[!htb]
\centering
\footnotesize
\setlength{\tabcolsep}{5pt}
\begin{tabular}{l l ccccc}
\toprule
Method & Domain & Step & Branch & Token & Learned & Input-dependent \\
\midrule
DeepCache~\cite{ma2024deepcache} & image & \checkmark & -- & -- & -- & -- \\
FORA~\cite{selvaraju2024fora} & image & \checkmark & -- & -- & -- & -- \\
$\Delta$-DiT~\cite{chen2024deltadit} & image & \checkmark & -- & -- & -- & -- \\
FasterCache~\cite{lv2024fastercache} & video & \checkmark & -- & -- & -- & -- \\
TeaCache~\cite{liu2025teacache} & video & \checkmark & -- & -- & -- & \checkmark \\
ToCa~\cite{zou2025toca} & image, video & \checkmark & -- & \checkmark & -- & \checkmark \\
ToMeSD~\cite{bolya2023tomesd} & image & -- & -- & \checkmark & -- & \checkmark \\
Sparse VideoGen~\cite{xi2025sparsevideogen} & video & -- & -- & \checkmark & -- & \checkmark \\
Progressive distillation~\cite{salimans2022progressive} & image & \checkmark & -- & -- & \checkmark & -- \\
DyDiT~\cite{zhao2025dydit} & image & -- & -- & \checkmark & \checkmark & \checkmark \\
\midrule
Official cache~\cite{wang2026openwam,ye2026dreamzero} & WAM & \checkmark & -- & -- & -- & \checkmark \\
C$^3$ache~\cite{zhao2026c3ache} & WAM & \checkmark & -- & -- & -- & -- \\
Flash-WAM~\cite{akbari2026flashwam} & WAM & \checkmark & -- & -- & \checkmark & -- \\
LingBot-VA~\cite{li2026lingbotva} & WAM & -- & \checkmark & -- & -- & -- \\
Fast-WAM~\cite{yuan2026fastwam} & WAM & -- & \checkmark & -- & \checkmark & -- \\
Sparse-WAM~\cite{xie2026sparsewam} & WAM & -- & -- & \checkmark & -- & \checkmark \\
VLA-Cache~\cite{xu2025vlacache} & VLA & -- & -- & \checkmark & -- & \checkmark \\
SpecPrune-VLA~\cite{wang2026specprune} & VLA & -- & -- & \checkmark & -- & \checkmark \\
\midrule
\rowcolor{gray!12}
DyWAM & WAM & \checkmark & \checkmark & \checkmark & \checkmark & \checkmark \\
\bottomrule
\end{tabular}
\caption{\textbf{Accelerators by the computation they skip.} Step, Branch and
Token mark methods that skip or reuse denoising steps, the imagination of the
future while acting, or tokens. Learned marks a trained skip, and
Input-dependent a skip that changes with the input at inference.}
\label{tab:taxonomy}
\end{table}

\paragraph{Caching in Diffusion Models.}
Feature caches exploit the similarity of consecutive denoising steps. DeepCache~\cite{ma2024deepcache},
FORA~\cite{selvaraju2024fora} and $\Delta$-DiT~\cite{chen2024deltadit} reuse
features on a fixed schedule, FasterCache~\cite{lv2024fastercache} also reuses the
unconditional branch of classifier-free guidance, and TeaCache~\cite{liu2025teacache}
decides from the change of the timestep-modulated input when to reuse. These caches
decide at the step level with a rule set by hand. The official cache of
OpenWAM~\cite{wang2026openwam} and DreamZero~\cite{ye2026dreamzero} brings the
same idea to WAMs, with a threshold on the cosine similarity of the predicted
flows. DyWAM learns the threshold per chunk from the action error, and
combines it with the two finer levels.

\paragraph{Fewer Sampling Steps.}
Better solvers~\cite{song2021ddim,lu2022dpmsolver} and
distillation~\cite{salimans2022progressive,song2023consistency,dai2024motionlcm} reduce the
number of denoising steps for every input alike, and Flash-WAM~\cite{akbari2026flashwam}
distills both branches of a WAM to one step. DyWAM keeps the released sampler
and decides per chunk how many of its steps to compute, so it is
complementary to these methods.

\paragraph{Token Reduction.}
Token merging~\cite{bolya2023tomesd}, token-wise caching~\cite{zou2025toca}
and sparse attention~\cite{xi2025sparsevideogen,li2025radial} cut the tokens
of image and video diffusion transformers, and dynamic
networks~\cite{rao2021dynamicvit,yin2022avit,meng2022adavit,raposo2024mod,zhao2025dydit,tang2026efficient}
learn which tokens to compute. For robot policies, VLA-Cache~\cite{xu2025vlacache}
and SpecPrune-VLA~\cite{wang2026specprune} reuse or prune static visual tokens,
and Sparse-WAM~\cite{xie2026sparsewam} selects the informative world tokens of
a WAM without training. DyWAM learns the token selection with the model,
and applies it only at the denoising steps that the coarser levels compute.

\paragraph{Imagination in WAMs.}
WAMs differ in how much of the future they imagine at
deployment. LingBot-VA~\cite{li2026lingbotva,su2026worldguidance} denoises the video only part of
the way, and Fast-WAM~\cite{yuan2026fastwam} trains a model that acts without
imagining at test time. Both fix the amount of imagination once for all
inputs. DyWAM keeps the imagination of the released model and lets the
input decide how much of it to compute: more at the start of a RoboTwin
episode, and more of the world tokens where the scene is about to change
(\cref{sec:learn}).

\paragraph{Outlook.}
The three levels of DyWAM are general: any WAM that denoises a world
branch and an action branch with a multi-step sampler exposes them. Learning
the allocation jointly with distillation, so that the router can also choose
among few-step samplers, and extending the allocation to the vision-language
encoder are natural next steps.

\end{document}